%% file: icml2027.tex
\documentclass{article}

\usepackage[preprint]{icml2027}

\usepackage{url}
\usepackage{latexsym}
\usepackage[T1]{fontenc}
\usepackage[utf8]{inputenc}
\usepackage{microtype}
\usepackage{inconsolata}
\usepackage{graphicx}
\usepackage{array}
\usepackage{booktabs}
\usepackage[para,online,flushleft]{threeparttable}
\usepackage{multirow}
\usepackage{placeins}
\usepackage{subcaption}
\usepackage[svgnames]{xcolor}
\usepackage{etoc}
\usepackage[outline]{contour}
\graphicspath{{figures/}{sections/diagrams/}} 

\usepackage{amsthm}
\usepackage{thmtools}
\usepackage{thm-restate}
\usepackage{amsmath}
\usepackage{amssymb}
\usepackage{mathtools}
\usepackage{dsfont} 
\usepackage{bm}
\usepackage{mathrsfs}
\usepackage{xspace} 

\usepackage[ruled,linesnumbered,algo2e]{algorithm2e}

\usepackage{xparse}
\usepackage{refcount} 

\usepackage[shortlabels,inline]{enumitem}
\setlist[itemize]{nosep,leftmargin=1.5em}
\setlist[enumerate]{nosep,leftmargin=2.0em,font=\normalfont}
\setlist[description]{font=\normalfont,labelindent=0.5em,leftmargin=1.5em}

\usepackage{tikz}
\usetikzlibrary{
    arrows.meta,
    calc,
    positioning,
    fit,
    decorations.pathreplacing,
    shapes.geometric
}

\usepackage{hyperref}
\hypersetup{%
    pdfborder={0 0 0},
    colorlinks=true,
    linkcolor={Red},
    urlcolor={Blue},
    citecolor={Blue},
    linktoc=all,
}
\usepackage[noabbrev,capitalize]{cleveref} 

\theoremstyle{plain}
\newtheorem{theorem}{Theorem}[section] 
\newtheorem{lemma}[theorem]{Lemma} %
\newtheorem{proposition}[theorem]{Proposition} %
\newtheorem{corollary}[theorem]{Corollary} %
\newtheorem{fact}[theorem]{Fact} %
\theoremstyle{definition} %
\newtheorem{definition}{Definition}[section] 
\newtheorem{principle}{Principle}[section] 
\newtheorem{desiderata}{Desiderata}[section] 
\theoremstyle{remark} %
\renewcommand*{\proofname}{\normalfont\bfseries Proof}%
\newcommand{\proofparagraph}[1]{\par\medskip\noindent\textbf{#1}\enspace}

\crefalias{thm}{theorem}
\crefname{equation}{Eq.}{Eqs.}
\crefname{assumption}{Assumption}{Assumptions}
\crefname{fact}{Fact}{Facts}
\crefname{principle}{Principle}{Principles}
\crefname{desiderata}{Desiderata}{Desiderata}
\crefname{algocf}{Algorithm}{Algorithms}
\newcommand{\crefrangeconjunction}{--}

\makeatletter
\renewenvironment{proof}[1][\proofname]{\par
  \pushQED{\qed}%
  \normalfont \topsep6\p@\@plus6\p@\relax
  \trivlist
  \item[\hskip\labelsep
        \normalfont\bfseries 
    #1\@addpunct{.}]\ignorespaces
}{
  \popQED\endtrivlist\@endpefalse
}
\makeatother

\crefalias{enumi}{pureitem} 
\crefalias{enumii}{pureitem}
\crefalias{enumiii}{pureitem}
\crefalias{enumiv}{pureitem}
\crefformat{pureitem}
  {#2\textcolor{black}{#1}#3}
\crefrangeformat{pureitem}
  {#3\textcolor{black}{#1}#4\crefrangeconjunction#5\textcolor{black}{#2}#6}
\crefmultiformat{pureitem}
  {#2\textcolor{black}{#1}#3}%
  { and #2\textcolor{black}{#1}#3}%
  {, #2\textcolor{black}{#1}#3}%
  {, and #2\textcolor{black}{#1}#3}
\crefrangemultiformat{pureitem}
  {#3\textcolor{black}{#1}#4\crefrangeconjunction#5\textcolor{black}{#2}#6}%
  { and #3\textcolor{black}{#1}#4\crefrangeconjunction#5\textcolor{black}{#2}#6}%
  {, #3\textcolor{black}{#1}#4\crefrangeconjunction#5\textcolor{black}{#2}#6}%
  {, and #3\textcolor{black}{#1}#4\crefrangeconjunction#5\textcolor{black}{#2}#6}

\input{sections/math_commands}

\begin{document}

\twocolumn[
    \icmltitle{\muAP: Feature Learning with Standard Attention in the Infinite-Width Limit}



  \icmlsetsymbol{correspond}{†}
    
  \begin{icmlauthorlist}
      \icmlauthor{Tansheng Zhu}{iiis}
      \icmlauthor{Jian Li}{iiis,correspond}
  \end{icmlauthorlist}

  \icmlaffiliation{iiis}{IIIS, Tsinghua University}

  \icmlcorrespondingauthor{Tansheng Zhu}{\mbox{zts25@mails.tsinghua.edu.cn}}
  \icmlcorrespondingauthor{Jian Li}{\mbox{lijian83@mail.tsinghua.edu.cn}}

  \icmlkeywords{Feature Learning, Hyperparameter Transfer, Attention, Transformer, Tensor Program}

  \vskip 0.3in
]



\printAffiliationsAndNotice{† Corresponding author.}  

\begin{abstract}
    \input{sections/abstract}
\end{abstract}

\etocdepthtag.toc{mainmatter}

\input{sections/sec_introduction}

\input{sections/sec_theory}

\input{sections/sec_experiment}
\FloatBarrier
\input{sections/sec_conclusion}
\FloatBarrier
\clearpage
\input{sections/sec_acknowledgements} 
\input{sections/sec_ai_use_statement}
\input{sections/sec_impact_statement}

\bibliography{references}
\bibliographystyle{icml2027}

\clearpage
\appendix
\onecolumn

\etocdepthtag.toc{appendix}
\begingroup
    \hypersetup{linkcolor=black}
    \etocsettagdepth{mainmatter}{none}
    \etocsettagdepth{appendix}{subsection}
    \renewcommand{\contentsname}{Appendix Contents}
    \tableofcontents
\endgroup

\crefalias{section}{appendix}
\crefalias{subsection}{appendix}
\crefalias{subsubsection}{appendix}
\crefname{appendix}{Appendix}{Appendices}



\input{sections/app_classification}
\FloatBarrier
\input{sections/app_experiment}
\FloatBarrier
\input{sections/app_proofs}

\end{document}

%% file: sections/math_commands.tex
\usepackage[mathscr]{eucal} 
\hypersetup{pdfencoding=unicode} 
\usepackage{stackengine} 
\usepackage{xfrac} 
\usepackage{cancel}
\usepackage{extarrows}
\usepackage{pifont} 

\newcommand{\vx}{\bm{x}}
\newcommand{\vy}{\bm{y}}
\newcommand{\vq}{\bm{q}}
\newcommand{\vk}{\bm{k}}
\newcommand{\vv}{\bm{v}}
\newcommand{\vo}{\bm{o}}
\newcommand{\vz}{\bm{z}}

\newcommand{\vw}{\bm{w}}
\newcommand{\vu}{\bm{u}}
\newcommand{\vp}{\bm{p}}
\newcommand{\va}{\bm{a}}
\newcommand{\vb}{\bm{b}}
\newcommand{\vc}{\bm{c}}
\newcommand{\vg}{\bm{g}}
\newcommand{\vh}{\bm{h}}
\newcommand{\vf}{\bm{f}}
\newcommand{\vr}{\bm{r}}
\newcommand{\ve}{\bm{e}}
\newcommand{\vd}{\bm{d}}
\newcommand{\vt}{\bm{t}}
\newcommand{\vl}{\bm{l}}
\newcommand{\vxi}{\bm{\xi}}
\newcommand{\vvarepsilon}{\bm{\varepsilon}}
\newcommand{\vmu}{\bm{\mu}}

\newcommand{\vpi}{\bm{\pi}}

\newcommand{\vtheta}{\bm{\theta}}
\newcommand{\vvartheta}{\bm{\vartheta}}
\newcommand{\vrho}{\bm{\rho}}
\newcommand{\vchi}{\bm{\chi}}

\newcommand{\vomega}{\bm{\omega}}
\newcommand{\vone}{\bm{1}}

\newcommand{\mW}{\bm{W}}
\newcommand{\mO}{\bm{O}}
\newcommand{\mR}{\bm{R}}
\newcommand{\mM}{\bm{M}}
\newcommand{\mI}{\bm{I}}
\newcommand{\mA}{\bm{A}}
\newcommand{\mB}{\bm{B}}
\newcommand{\mC}{\bm{C}}
\newcommand{\mF}{\bm{F}}
\newcommand{\mL}{\bm{L}}
\newcommand{\mD}{\bm{D}}
\newcommand{\mE}{\bm{E}}
\newcommand{\mJ}{\bm{J}}
\newcommand{\mP}{\bm{P}}
\newcommand{\mS}{\bm{S}}

\newcommand{\mZ}{\bm{Z}}

\newcommand{\mGamma}{\bm{\Gamma}}
\newcommand{\mSigma}{\bm{\Sigma}}
\newcommand{\mLambda}{\bm{\Lambda}}

\newcommand{\fH}{\mathcal{H}}

\newcommand{\fG}{\mathcal{G}}

\newcommand{\fN}{\mathcal{N}}

\newcommand{\fP}{\mathcal{P}}

\newcommand{\fW}{\mathcal{W}}

\newcommand{\fT}{\mathcal{T}}
\newcommand{\fL}{\mathcal{L}}
\newcommand{\fO}{\mathcal{O}}

\newcommand{\RR}{\mathbb{R}}

\newcommand{\ii}{\mathrm{i}}

\DeclareMathOperator{\PP}{\mathbb{P}}
\DeclareMathOperator{\EE}{\mathbb{E}}
\DeclareMathOperator{\Var}{\mathrm{Var}}
\DeclareMathOperator{\Cov}{\mathrm{Cov}}

\newcommand{\1}{\mathds{1}}

\DeclareMathOperator{\diag}{diag}
\DeclareMathOperator{\erf}{erf}

\DeclareMathOperator{\Tr}{tr}

\newcommand{\set}[1]{\left\{#1\right\}}

\DeclarePairedDelimiter{\norm}{\lVert}{\rVert}
\DeclarePairedDelimiterXPP{\normop}[1]{}{\lVert}{\rVert}{_{\mathrm{op}}}{#1}
\DeclarePairedDelimiterXPP{\normfro}[1]{}{\lVert}{\rVert}{_{\mathrm{F}}}{#1}
\DeclarePairedDelimiterXPP{\normrms}[1]{}{\lVert}{\rVert}{_{\mathrm{\scalebox{0.45}[0.55]{RMS}}}}{#1}

\newcommand{\transpose}{{\mkern-1.0mu\mathsf{T}}}

\newcommand{\dif}{\mathop{}\!\mathrm{d}}
\newcommand{\bigO}{\fO}
\newcommand{\littleo}{o}

\newcommand{\bigTheta}{\Theta}
\newcommand{\iid}{\mathrel{\overset{\mathrm{iid}}{\sim}}}

\newcommand{\given}{%
    \ifnum\currentgrouptype=16\relax
        \;\middle|\;%
    \else
        \mid
    \fi
}

\makeatletter
\newcommand*\convergeto@gap{0.1ex}
\newcommand*\convergeto@stack[2]{%
    \mathrel{%
        \begingroup
            \stackMath
            \stackon[\convergeto@gap]
                {\textstyle #1}
                {\scriptstyle #2}%
        \endgroup
    }%
}
\newcommand*\xtocommand[3][\longrightarrow]{%
    \newcommand*#2{%
        \convergeto@stack{#1}{#3}%
    }%
}
\makeatother

\xtocommand{\asto}{\mathrm{a.s.}}
\xtocommand{\pto}{\PP}
\xtocommand{\dto}{\mathrm{d}}

\newcommand{\DeclareSansMathOperator}[2]{\DeclareMathOperator{#1}{\mathsf{#2}}}
\DeclareSansMathOperator{\softmax}{Softmax}
\DeclareSansMathOperator{\relu}{ReLU}
\DeclareSansMathOperator{\sign}{Sign}

\ExplSyntaxOn
\prop_new:N \g__inf_base_prop
\NewDocumentCommand{\infcommand}{mm}{
    \newcommand{#1}{\mathring{#2}}
    \prop_gput:Nnn \g__inf_base_prop {#1}{#2}
}
\cs_new_protected:Npn \__inf_ring_accent:Nn #1#2 {
    \mathring{#1{#2}}
}
\cs_new_protected:Npn \__inf_apply_accent:Nn #1#2 {
    \prop_get:NnNTF \g__inf_base_prop {#2} \l_tmpa_tl
        {\exp_args:NNV \__inf_ring_accent:Nn #1 \l_tmpa_tl}
        {#1{#2}}
}
\NewDocumentCommand{\infaccentcommand}{m}{
    \cs_if_exist:cF {__inf_original_\cs_to_str:N #1}{
        \cs_new_eq:cN {__inf_original_\cs_to_str:N #1} #1
        \RenewDocumentCommand #1 {m}{
            \exp_args:Nc \__inf_apply_accent:Nn
                {__inf_original_\cs_to_str:N #1}{##1}
        }
    }
}
\ExplSyntaxOff

\makeatletter
\newcommand{\doubleoverline}[1]{\mathpalette\doubleoverline@{#1}}
\newcommand{\doubleoverline@}[2]{%
    \begingroup
        \setbox0=\hbox{$\m@th#1\overline{#2}$}%
        \ht0=\dimexpr\ht0-0.15ex\relax
        \overline{\box0}\endgroup}
\makeatother

\infaccentcommand{\widehat}
\infaccentcommand{\widetilde}
\infaccentcommand{\overline}
\infaccentcommand{\doubleoverline}

\infcommand{\infp}{p}
\infcommand{\infvp}{\vp}
\infcommand{\infvy}{\vy}
\infcommand{\infpi}{\pi}
\infcommand{\infvpi}{\vpi}
\infcommand{\inftheta}{\theta}
\infcommand{\infvtheta}{\vtheta}
\infcommand{\infvartheta}{\vartheta}
\infcommand{\infvvartheta}{\vvartheta}
\infcommand{\infvx}{\vx}
\infcommand{\infvz}{\vz}
\infcommand{\infvo}{\vo}
\infcommand{\infvg}{\vg}
\infcommand{\infvh}{\vh}
\infcommand{\infvv}{\vv}
\infcommand{\infvu}{\vu}
\infcommand{\infvt}{\vt}
\infcommand{\infvmu}{\vmu}
\infcommand{\infX}{X}
\infcommand{\infO}{O}
\infcommand{\infU}{U}
\infcommand{\infH}{H}
\infcommand{\infT}{T}
\infcommand{\infY}{Y}
\infcommand{\infV}{V}
\infcommand{\infG}{G}
\infcommand{\infZ}{Z}
\infcommand{\infGamma}{\Gamma}
\infcommand{\infR}{R}
\infcommand{\infF}{F}
\infcommand{\infP}{P}
\infcommand{\infA}{A}
\infcommand{\infB}{B}
\infcommand{\infmu}{\mu}
\infcommand{\infd}{d}
\infcommand{\infm}{m}
\infcommand{\infmP}{\mP}
\infcommand{\infmA}{\mA}
\infcommand{\infmO}{\mO}
\infcommand{\infmSigma}{\mSigma}
\infcommand{\infSigma}{\Sigma}
\infcommand{\infvc}{\vc}
\infcommand{\inftau}{\tau}
\infcommand{\infmL}{\mL}
\infcommand{\infvl}{\vl}
\infcommand{\infmGamma}{\mGamma}
\infcommand{\infmF}{\mF}
\infcommand{\inff}{f}
\infcommand{\infS}{S}
\infcommand{\infD}{D}
\infcommand{\infE}{E}

\newcommand{\rolecommand}[2]{\newcommand{#1}{\mathrm{#2}}}
\newcommand{\role}{\bullet}
\rolecommand{\Qrole}{Q}
\rolecommand{\Krole}{K}
\rolecommand{\Vrole}{V}
\rolecommand{\Orole}{O}
\rolecommand{\Urole}{U}
\rolecommand{\Rrole}{R}
\rolecommand{\UProle}{\contour{black}{\scalebox{0.6}{$\uparrow$}}}
\rolecommand{\DOWNrole}{\contour{black}{\scalebox{0.6}{$\downarrow$}}}

\makeatletter
\DeclareRobustCommand{\invrootn}{%
  \texorpdfstring{%
    \if b\expandafter\@car\f@series\@nil
      \ensuremath{\bm{1/\!\sqrt{n}}}%
    \else
      \ensuremath{1/\!\sqrt{n}}%
    \fi
  }{1/\textsurd n}%
}
\DeclareRobustCommand{\invn}{%
  \texorpdfstring{%
    \if b\expandafter\@car\f@series\@nil
      \ensuremath{\bm{1/n}}%
    \else
      \ensuremath{1/n}%
    \fi
  }{1/n}%
}
\makeatother

\newcommand{\tpcommand}[2]{\newcommand{#1}{\text{#2}\xspace}}
\newcommand{\sufTrsp}{\texorpdfstring{\ensuremath{\top}}{T}}
\newcommand{\sufPlus}{\texorpdfstring{\textsuperscript{+}}{⁺}} 

\newcommand{\textsfsc}[1]{{\fontencoding{T1}\fontfamily{XCharter-TLF}\scshape #1}}
\newcommand{\NetsorCore}{\texorpdfstring{\textsfsc{Netsor}}{Netsor}}
\tpcommand{\Netsor}{\NetsorCore}
\tpcommand{\NetsorPlus}{\NetsorCore\sufPlus}
\tpcommand{\NetsorT}{\NetsorCore\sufTrsp}
\tpcommand{\NetsorTPlus}{\NetsorCore\sufTrsp\sufPlus}

\newcommand{\MatMulCore}{\texorpdfstring{\texttt{MatMul}}{MatMul}}
\tpcommand{\MatMul}{\MatMulCore}

\newcommand{\NonlinCore}{\texorpdfstring{\texttt{Nonlin}}{Nonlin}}
\tpcommand{\Nonlin}{\NonlinCore}
\tpcommand{\NonlinPlus}{\NonlinCore\sufPlus}

\newcommand{\MomentCore}{\texorpdfstring{\texttt{Moment}}{Moment}}
\tpcommand{\Moment}{\MomentCore}

\newcommand{\LinCombCore}{\texorpdfstring{\texttt{LinComb}}{LinComb}}
\tpcommand{\LinComb}{\LinCombCore}

\newcommand{\ZInitCore}{\texorpdfstring{\texttt{ZInit}}{ZInit}}
\tpcommand{\ZInit}{\ZInitCore}

\newcommand{\ZMatMulCore}{\texorpdfstring{\texttt{ZMatMul}}{ZMatMul}}
\tpcommand{\ZMatMul}{\ZMatMulCore}

\newcommand{\ZNonlinCore}{\texorpdfstring{\texttt{ZNonlin}}{ZNonlin}}
\tpcommand{\ZNonlin}{\ZNonlinCore}
\tpcommand{\ZNonlinPlus}{\ZNonlinCore\sufPlus}

\newcommand{\ZMomentCore}{\texorpdfstring{\texttt{ZMoment}}{ZMoment}}
\tpcommand{\ZMoment}{\ZMomentCore}

\newcommand{\ZDotCore}{\texorpdfstring{\texttt{ZDot}}{ZDot}}
\tpcommand{\ZDot}{\ZDotCore}

\newcommand{\ZHatCore}{\texorpdfstring{\texttt{ZHat}}{ZHat}}
\tpcommand{\ZHat}{\ZHatCore}

\tpcommand{\Xvar}{\textnormal{X-var}}
\tpcommand{\Gvar}{\textnormal{G-var}}

\makeatletter
\DeclareRobustCommand{\maximalupdate}{%
  \texorpdfstring{%
    \if b\expandafter\@car\f@series\@nil
      \ensuremath{\bm{\mu}}%
    \else
      \ensuremath{\mu}%
    \fi
  }{mu}%
}
\makeatother

\newcommand{\muP}{\maximalupdate \textsfsc{P}\xspace}
\newcommand{\muAP}{\maximalupdate \textsfsc{AP}\xspace}

\newcommand{\colorEmph}{MediumVioletRed}

\newcommand{\colorFeature}{SaddleBrown} 

\newcommand{\exponent}{r} 
\newcommand{\scaling}{\theta} 
\newcommand{\fanin}{\texttt{fan\_in}}
\newcommand{\fanout}{\texttt{fan\_out}}
\newcommand*{\RomanI}{\textrm{I}}
\newcommand*{\RomanII}{\textrm{II}}
\newcommand*{\RomanIII}{\textrm{III}}
\newcommand{\cmark}{\ding{51}}  
\newcommand{\xmark}{\ding{55}}  

%% file: sections/abstract.tex
The maximal update parametrization (\muP) enables hyperparameter transfer from smaller to wider neural networks \citep{yang2021tensor4,yang2021tensor5}.
It scales initial weights and learning rates with width to control signal propagation both at initialization and during training.
In Transformers, however, the original \muP formulation uses the attention multiplier $1/n$---i.e., $\vq^{\transpose}\vk/n$, where $n$ is the head dimension---rather than the standard multiplier $1/\sqrt{n}$ \citep{vaswani2017attention} to keep attention logits bounded.
For single-layer attention trained by SGD, we show that the criteria used to derive \muP uniquely select $1/n$, whereas under the same stability criterion, $1/\sqrt{n}$ scaling forces changes in the input representation to vanish as $n$ grows.
To extend \muP beyond $1/n$ scaling, we propose the generalized \emph{Maximal Feature Learning Principle} (generalized \maximalupdate-Principle), which relaxes the requirements on query and key scales and on the contributions of weight updates to attention logits.
The resulting \maximalupdate-attention parametrization (\muAP) covers all multipliers $n^{-\gamma}$ with $0\le\gamma\le1$ and recovers \muP at $\gamma=1$.
At $\gamma=1/2$, \muAP enables maximal feature learning as in \muP by reducing the scale of queries and keys.
The generalized \maximalupdate-Principle also recovers \muP for deep MLPs and gives sufficient scaling conditions for deep Transformers.
We conduct extensive synthetic experiments to support these theoretical findings.

%% file: sections/sec_introduction.tex
\section{Introduction}\label{sec:introduction}

Tuning hyperparameters directly on large neural networks can be prohibitively expensive.
The maximal update parametrization (\muP) allows practitioners to tune hyperparameters on smaller models and transfer them to wider ones \citep{yang2021tensor4,yang2021tensor5}.
\citet{yang2021tensor4} use \emph{Tensor Programs} to characterize \muP through several criteria, notably stability, feature learning, and maximal update. 
Their stability criterion requires order-one (i.e., $\bigTheta(1)$) pre-activation coordinates at initialization; during training, these coordinates and the network outputs must remain bounded as width grows (i.e., $\bigO(1)$). 
The feature learning criterion requires order-one changes in hidden representations. 
Since a layer's representation can change through its inputs alone, the maximal update criterion further requires that the layer's own weight updates also contribute at order one.

In Transformers with head dimension $n$, standard attention uses $\vq^{\transpose}\vk/\sqrt{n}$ \citep{vaswani2017attention}, whereas the original \muP formulation uses $\vq^{\transpose}\vk/n$ \citep[Definition~4.1]{yang2021tensor5}.
At initialization, asymptotically independent $\vq$ and $\vk$ with order-one coordinates make $\vq^{\transpose}\vk$ scale like $\sqrt{n}$ by the central limit theorem.
During training, $\vq$ and $\vk$ can become correlated, so $\vq^{\transpose}\vk$ can scale like $n$ (as suggested by the law of large numbers), motivating the $1/n$ multiplier.
However, this argument takes the order-one scale of queries and keys as given.
Since their scale depends on the parametrization, we study how to scale the initial weights and learning rates to enable maximal feature learning with standard attention in a suitable sense, as in \muP.

To this end, we consider attention neural networks trained by stochastic gradient descent (SGD).
First, we study the single-layer attention model with trainable input and readout weights (\cref{sec:attention-parametrizations,sec:mup-attention-scaling,sec:single-layer-attention}), then extend it to the multi-layer case (\cref{sec:deep-transformer}).
We summarize the criteria used to derive \muP (\cref{def:mup-criteria}) and apply them to the single-layer attention model.
For attention multipliers $n^{-\gamma}$ (i.e., $\vq^{\transpose}\vk/n^{\gamma}$) with $\gamma\ge0$, these criteria uniquely select $\gamma=1$ together with the original \muP weight scalings (\cref{thm:attention-mup-recovery}).
For the $1/\sqrt{n}$ scaling, the stability conditions in \cref{def:mup-criteria} alone force the change in the input representation to have coordinate scale $\bigO(n^{-1/2})$, thereby preventing feature learning (\cref{thm:standard-attention-feature-decay}).

To overcome this obstruction, we revisit the requirement that $\vq$ and $\vk$ have $\bigTheta(1)$ coordinates at initialization.
With the standard $1/\sqrt{n}$ multiplier, bounded attention logits require $\vq^{\transpose}\vk=\bigO(\sqrt{n})$.
This bound holds even under perfect alignment if the coordinates of $\vq$ and $\vk$ scale like $n^{-1/4}$ throughout training.
At this scale, the coordinates of changes in $\vq$ and $\vk$ are $\bigO(n^{-1/4})$, yet each query and key (Q/K) weight update can still contribute $\bigTheta(1)$ to an attention logit.
We therefore propose the generalized \emph{Maximal Feature Learning Principle} (generalized \maximalupdate-Principle, cf.~\cref{def:maximal-feature-learning-principle}).
We bound changes in representations relative to their initial scale and measure weight updates according to how their outputs are used.
For attention, the input and value representations must still be able to change by order one.

For each $0\le\gamma\le1$, the generalized \maximalupdate-Principle yields a unique \maximalupdate-attention parametrization (\muAP) up to Q/K rescaling (\cref{thm:muap-parametrization}).
At $\gamma=1$, \muAP reduces to the original \muP; at $\gamma=1/2$, it enables maximal feature learning with standard attention scaling.
We also recover \muP uniquely for the deep MLPs under the generalized \maximalupdate-Principle (\cref{thm:mlp-mup-recovery}).
For deep Transformers composed of feedforward and attention blocks, using \muAP in each attention layer and \muP for the remaining weights suffices for maximal feature learning (\cref{tab:muap-scalings,thm:transformer-sufficiency}).

We further characterize the parametrizations of single-layer attention according to \cref{def:maximal-feature-learning-principle} (\cref{sec:attention-classification}).
Our synthetic experiments show that \muAP preserves the scale of changes in logits and hidden representations across widths and enables learning rate transfer (\cref{sec:experiments}).

\subsection{Related work}

\paragraph{Width scaling and \muP.}
At initialization, wide neural networks can converge to Gaussian processes \citep{lee2018deep,yang2019tensor1}.
During training, hidden representations remain close to their initial values in the lazy regime associated with the neural tangent kernel (NTK) \citep{jacot2018neural,lee2019wide,chizat2019lazy}, whereas mean-field limits can capture feature learning \citep{mei2018mean}.
Using Tensor Programs \citep{yang2020tensor2,yang2021tensor2b,yang2020tensor3}, \citet{yang2021tensor4} characterize feature learning in wide MLPs and derive \muP for maximized feature learning.
Experiments demonstrate zero-shot hyperparameter transfer across widths under \muP \citep{yang2021tensor5,lingle2025empirical}.
For linear MLPs under \muP, \citet{hayou2026proof} proves that, under suitable conditions, the optimal learning rate converges to a constant as width grows.
Further studies extend \muP to adaptive optimizers \citep{yang2023tensor4b} and to depth scaling in deep residual networks \citep{yang2024tensor6,bordelon2024depthwise,dey2025completep,wang2026loop}.

\paragraph{Infinite limits of attention.}
With independently initialized Q/K weights and order-one coordinates of $\vq$ and $\vk$, attention logits vanish at initialization under $1/n$ scaling \citep{yang2019tensor1,hron2020infinite}.
Under $1/\sqrt{n}$ scaling, \citet{hron2020infinite} derive Gaussian process and NTK limits as both the number of heads and the head dimension grow.
With finitely many heads, the limiting output of a single attention layer at initialization is generally non-Gaussian but Gaussian conditional on the attention logits \citep{sakai2025infinite}.
Related work studies signal propagation and trainability \citep{dinan2023effective,cowsik2024geometric,noci2022signal} and covariance dynamics in modified attention as depth and width grow together \citep{noci2023shaped}.
Using dynamical mean field theory, \citet{bordelon2024infinite} study feature learning in Transformers under SGD.
With finitely many heads and order-one initial coordinates of $\vq$ and $\vk$, their analysis requires $1/n$ scaling as the head dimension grows.
They also discuss feature learning in terms of changes in attention logits.
We further require an order-one contribution from each Q/K weight update to these logits.
Under $1/\sqrt{n}$ scaling, our Q/K-symmetric solution initializes $\vq$ and $\vk$ at coordinate size $n^{-1/4}$.

%% file: sections/sec_theory.tex
\input{sections/tables/tab_muap}

\section{Attention Parametrizations}
\label{sec:attention-parametrizations}

We study a neural network with a single layer of attention.
For an input sequence $\vxi=(\vxi_1,\ldots,\vxi_s)\in(\RR^{d_{\mathrm{in}}})^s$, with $s\ge2$, and attention multiplier $n^{-\gamma}$, define
\begin{equation}\label{eqn:attention-model}
    \begin{aligned}
        &\begin{aligned}
            \vh_i&=\mW_{\Urole}\vxi_i,
            &\vf_i&=\mW_{\Rrole}\vo_i,
            &\vv_i&=\mW_{\Vrole}\vh_i,\\
            \vq_i&=\mW_{\Qrole}\vh_i,
            &\vk_i&=\mW_{\Krole}\vh_i,
            &\mS_{i,j}&=n^{-\gamma}\vq_i^\transpose\vk_j,\\
        \end{aligned}\\
        &\mA_{i,j}=\frac{\exp(\mS_{i,j})}{\sum_{r=1}^s\exp(\mS_{i,r})},
        \qquad
        \vo_i=\sum_{j=1}^s\mA_{i,j}\vv_j,
    \end{aligned}
\end{equation}
where $\mW_{\Urole}\in\RR^{n\times d_{\mathrm{in}}}$, $\mW_{\Rrole}\in\RR^{d_{\mathrm{out}}\times n}$, and $\mW_{\Qrole}$, $\mW_{\Krole}$, $\mW_{\Vrole}\in\RR^{n\times n}$.
We use $\vh,\vq,\vk,\vv$ to denote the input representation, query, key and value vectors, respectively.
We refer to the entries of $\mS$ before softmax as attention logits and to the coordinates of the predictions $\vf_i$ as output logits.

For $\role\in\set{\Urole,\Qrole,\Krole,\Vrole,\Rrole}$, we initialize the weight matrices independently and specify the initialization and learning-rate exponents by $(b_{\role},c_{\role})\in\RR^2$:\footnote{
    In the abc-parametrization of \citet{yang2021tensor4}, the forward pass uses $\mW=n^{-\widetilde{a}}\widetilde{\mW}$, where the trainable matrix $\widetilde{\mW}$ has initialization exponent $\widetilde{b}$ and SGD learning-rate exponent $\widetilde{c}$.
    Absorbing the multiplier $n^{-\widetilde{a}}$ into the trainable matrix yields our equivalent bc-parametrization with $b=\widetilde{a}+\widetilde{b}$ and $c=2\widetilde{a}+\widetilde{c}$.
}
\begin{equation}\label{eqn:attention-parametrization}
    \begin{aligned}
        (\mW_{\role,0})_{\alpha\beta}
        &\iid\fN(0,n^{-2b_{\role}}),\\
        \mW_{\role,t+1}
        &=\mW_{\role,t}-\eta n^{-c_{\role}}
        \nabla_{\mW_{\role}}\fL_t.
    \end{aligned}
\end{equation}
Here $t$ indexes SGD steps, with $t=0$ denoting initialization, and $\fL_t$ is the batch loss.
The base learning rate $\eta>0$ is independent of width $n$.
\cref{tab:muap-scalings} illustrates how to implement two such parametrizations under $\gamma=1/2$.

\section{Why Does \muP Use \invn{} Attention Scaling?}
\label{sec:mup-attention-scaling}

In this section, we study why the original \muP formulation \citep[Definition~4.1]{yang2021tensor5} uses $1/n$ scaling instead of the standard $1/\sqrt{n}$ scaling.
We first analyze the criteria underlying \muP \citep{yang2021tensor4} and then use them to determine which bc-parametrization in \cref{eqn:attention-parametrization} satisfies these criteria for single-layer attention with $n^{-\gamma}$ scaling.

We call width-$n$ vectors computed by the network \emph{features} and those produced by trainable linear maps \emph{prefeatures}.
We call a scalar $p$ a \emph{logit} if it is a coordinate of the network readout or an input to a softmax in the forward pass.\footnote{
    We exclude statistics used for normalization, such as the mean and variance in LayerNorm and the second moment in RMSNorm.
}
In \cref{eqn:attention-model}, the prefeatures are $\vh,\vq,\vk,\vv$, and the logits are the coordinates of $\vf_i$ and the entries of $\mS$.
Following \citet{yang2021tensor4}, we measure the \emph{coordinate size} of a feature $\vz$ by $\normrms{\vz}\coloneqq\norm{\vz}_2/\sqrt{n}$.
We write $\vz_t(\vxi)$ for its value at SGD step $t$ on input $\vxi$ and $\vz_{t,i}(\vxi)$ to specify token position $i$.

A \emph{training routine} specifies a base learning rate, a finite sequence of bounded training batches, and a loss that is continuously differentiable in the prediction (\cref{def:training-routine}).
We write $\Delta\bullet_t\coloneqq\bullet_t-\bullet_0$ for the lifetime change, with both terms evaluated on the same input. 
Throughout our analysis, probability is taken over the random initialization.
We use $\bigO_{\PP}$ and $\bigTheta_{\PP}$ for asymptotic orders in probability and $\pto$ for convergence in probability (see \cref{app:tools-basics}).

\paragraph{Criteria underlying \muP.}
In deriving \muP for MLPs, \citet{yang2021tensor4} first study how to scale the initial weights and learning rates so that hidden representations remain of order one both at initialization and during training (i.e., are stable).
However, stability alone does not ensure feature learning, since the network output can change even when all hidden representations remain unchanged in the infinite-width limit.
Moreover, a hidden representation can change solely through its inputs even if the corresponding weight matrix barely changes.
This motivates measuring the contribution of each weight update to the change in the representation it produces.
For MLPs, \citet[Theorem~E.5]{yang2021tensor4} show that, up to reparametrization, \muP is the unique stable parametrization in which every weight is maximally updated and the readout is also maximally initialized.
We summarize the main ideas behind their derivation in \cref{def:mup-criteria} and adapt the notation to attention as follows.

\begin{principle}
    \label{def:mup-criteria}
    We require the following:
    \begin{enumerate}[label=\upshape(\roman*)]
        \item\label{it1:def:mup-criteria} \emph{Stability at initialization.}
        For every nonzero input $\vxi$, each prefeature $\vz$ satisfies $\normrms{\vz_0(\vxi)}=\bigTheta_{\PP}(1)$.\footnote{
            In \cref{eqn:attention-model}, this applies at each position $i$ with $\vxi_i\ne0$.
        }
        For every input $\vxi$, each logit $p$ satisfies $|p_0(\vxi)|=\bigO_{\PP}(1)$.

        \item\label{it2:def:mup-criteria} \emph{Stability during training.}
        For any training routine, any step $t\ge1$ and any input $\vxi$, each prefeature $\vz$ satisfies $\normrms{\Delta\vz_t(\vxi)}=\bigO_{\PP}(1)$ and each logit $p$ satisfies $|p_t(\vxi)|=\bigO_{\PP}(1)$.

        \item\label{it3:def:mup-criteria} \emph{Nontriviality.}
        For each operation that computes logits, there exist a training routine, a step $t\ge1$ and an input $\vxi$ such that at least one resulting logit $p$ satisfies $\Delta p_t(\vxi)\not\pto0$.\footnote{
            We treat each readout and each attention head as a separate operation across all token positions.
            In \cref{eqn:attention-model}, we require $(\Delta\vf_{t,i}(\vxi))_\alpha\not\pto0$ for some $t,\vxi,i,\alpha$ and $\Delta\mS_{t,i,j}(\vxi)\not\pto0$ for some $t,\vxi,i,j$, possibly under different training routines (see \cref{des:attention-mup-requirements}).
        }

        \item\label{it4:def:mup-criteria} \emph{Feature learning.}
        For each prefeature $\vz$, there exist a training routine, a step $t\ge1$ and an input $\vxi$ such that $\normrms{\Delta\vz_t(\vxi)}=\bigTheta_{\PP}(1)$.\footnote{
            \citet[Definition~N.9]{yang2021tensor4} require feature learning in at least one hidden layer.
            For stable, nontrivial MLPs as in \cref{sec:deep-mlp}, feature and prefeature learning are equivalent at each layer, and learning in any hidden layer implies learning in the last hidden layer \citep[Theorem~N.12]{yang2021tensor4}.
        }
        
        \item\label{it5:def:mup-criteria} \emph{Maximal update.}
        For each weight matrix $\mW$ that produces a prefeature $\mW\vx$, we measure the update by $\normrms{(\Delta\mW_t)\vx_t(\vxi)}$.
        For each readout $\vf_t=\mR_t\vz_t$, we measure the update contributions using both $\norm{(\Delta\mR_t)\vz_t(\vxi)}$ and $\norm{\mR_0\Delta\vz_t(\vxi)}$.\footnote{
            In \citet[Definition~E.3]{yang2021tensor4}, the readout is called \emph{maximally updated} if $\norm{(\Delta\mR_t)\vz_t(\vxi)}=\bigTheta_{\PP}(1)$ and \emph{maximally initialized} if $\norm{\mR_0\Delta\vz_t(\vxi)}=\bigTheta_{\PP}(1)$.
        }
        Each of these quantities must be of order one for some training routine, step $t\ge1$, and input $\vxi$.
    \end{enumerate}
\end{principle}

We call a parametrization \emph{stable} if it is stable both at initialization and during training.
For attention, nontriviality in \cref{def:mup-criteria}\cref{it3:def:mup-criteria} does not imply feature learning in \cref{it4:def:mup-criteria}: both output and attention logits can change even when $\vh$ does not learn.
Likewise, feature learning does not imply maximal update.
For example, the change in the values decomposes as $\Delta\vv_t=(\Delta\mW_{\Vrole,t})\vh_t+\mW_{\Vrole,0}\Delta\vh_t$.
The values can learn through the second term alone, whereas maximal update in \cref{it5:def:mup-criteria} requires an order-one contribution from the first term.
For the readout, the analogous decomposition is $\Delta\vf_t=(\Delta\mW_{\Rrole,t})\vo_t+\mW_{\Rrole,0}\Delta\vo_t$, and \cref{it5:def:mup-criteria} requires each term to be able to contribute at order one.

\paragraph{\invn-scaled attention.}
Using \cref{def:mup-criteria}, we can characterize the parametrizations of single-layer attention (see \cref{app:attention-mup-classification}) and show that this principle singles out $1/n$.

\begin{theorem}[\muP for single-layer attention]
    \label{thm:attention-mup-recovery}
    For the model in \cref{eqn:attention-model} with $\gamma\ge0$, a parametrization satisfies \cref{def:mup-criteria} if and only if $\gamma=1$ and
    \begin{equation}\label{eqn:mup-exponents}
        (b_{\role},c_{\role})=
        \begin{cases}
            (0,-1),&\role=\Urole,\\
            (\frac{1}{2},0),&\role\in\set{\Qrole,\Krole,\Vrole},\\
            (1,1),&\role=\Rrole.
        \end{cases}
    \end{equation}
\end{theorem}

At initialization, $\vq_{0,i}^{\transpose}\vk_{0,j}=\bigO_{\PP}(\sqrt{n})$, so stability only requires $\gamma\ge\frac{1}{2}$ (\cref{thm:attention-mup-initialization-stability}).
During training, however, the inner product can grow to order $n$ as queries and keys become correlated.
With $\gamma=1$, the attention logits therefore vanish at initialization but can become order one during training.
A larger $\gamma$ would force them to vanish throughout training, violating nontriviality.
For $\frac{1}{2}\le\gamma<1$, stability prevents $\vh$, $\vq$ and $\vk$ from learning (\cref{cor:attention-mup-prefeature-decay}).
Thus, the criteria \cref{it1:def:mup-criteria,it2:def:mup-criteria,it3:def:mup-criteria,it4:def:mup-criteria} already determine $\gamma=1$ (\cref{thm:attention-mup-feature-learning}).
Maximal update determines the remaining exponents (\cref{thm:attention-mup-maximal-update}), recovering the original \muP scalings for Transformers \citep[Definition~4.1]{yang2021tensor5}.

\begin{figure}[!htbp]
    \centering
    \includegraphics[width=\linewidth]{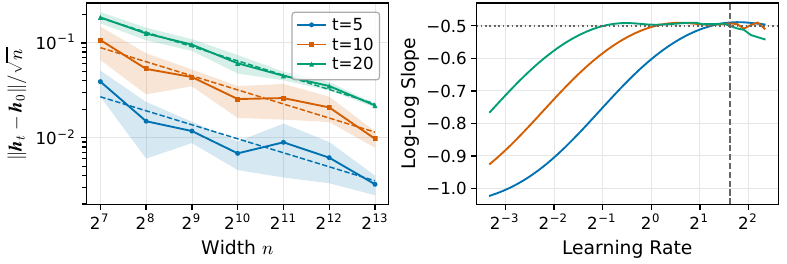}
    \caption{
        \textbf{Vanishing changes in the input representation.}
        We train single-head attention by GD using the stable, nontrivial parametrization in \cref{eqn:attention-stable-nontrivial-example}.
        \textbf{Left:} $\normrms{\Delta\vh_t}$ versus width at a common base learning rate, with dashed lines showing log-log fits at $t=5,10,20$.
        \textbf{Right:} fitted slopes versus the base learning rate.
        The horizontal dotted line shows the reference slope $-1/2$, and the vertical dashed line marks the rate used on the left.
    }
    \label{fig:attention-prefeature-decay}
\end{figure}

\paragraph{\invrootn-scaled attention.}
To see why feature learning fails with the standard $1/\sqrt{n}$ multiplier, write the attention logits as
\[
    \mS_{i,j}
    =\frac{1}{\sqrt{n}}\vh_i^{\transpose}
    \mW_{\Qrole}^{\transpose}\mW_{\Krole}\vh_j.
\]
Gradients backpropagated through the attention logits update $\mW_{\Urole}$ and can thereby induce correlations between queries and keys through their shared input representation $\vh$.
Keeping $\vq_{t,i}^{\transpose}\vk_{t,j}=\bigO_{\PP}(\sqrt{n})$ throughout training therefore restricts how much $\vh$ can change.
In fact, the stability conditions in \cref{def:mup-criteria} alone imply the following bound.

\begin{theorem}[cf.~\cref{cor:attention-mup-prefeature-decay}]
    \label{thm:standard-attention-feature-decay}
    For the model in \cref{eqn:attention-model} with $\gamma=\frac{1}{2}$, any parametrization stable in the sense of \cref{def:mup-criteria} satisfies $\normrms*{\Delta\vh_t}=\bigO_{\PP}(n^{-\frac{1}{2}})$
    at every step of every training routine and for every bounded evaluation sequence.
    In particular, $\vh$ does not learn as the width grows.
\end{theorem}

To illustrate this result, we train single-head attention by GD at widths $n\in\set{2^7,\dots,2^{13}}$ using the experimental setup in \cref{sec:experiments}.
Starting from \cref{eqn:mup-exponents}, we set $\gamma=\frac{1}{2}$ and increase the learning-rate exponents to $c_{\Urole}=0$ and $c_{\Qrole}=c_{\Krole}=1$, leaving all other exponents unchanged.
The resulting parametrization (\cref{eqn:attention-stable-nontrivial-example}) satisfies \cref{def:mup-criteria}\cref{it1:def:mup-criteria,it2:def:mup-criteria,it3:def:mup-criteria}.
Thus both logits can change nontrivially during training.
Nevertheless, \cref{fig:attention-prefeature-decay}~(left) shows that $\normrms{\Delta\vh_t}$ decreases with width at $t=5,10,20$, with fitted log-log slopes close to $-1/2$.
\cref{fig:attention-prefeature-decay}~(right) shows the decay is faster at smaller learning rates and approaches $n^{-1/2}$ as the learning rate increases, consistent with \cref{thm:standard-attention-feature-decay}.

\begin{figure*}[!t]
    \centering
    \includegraphics[width=\linewidth]{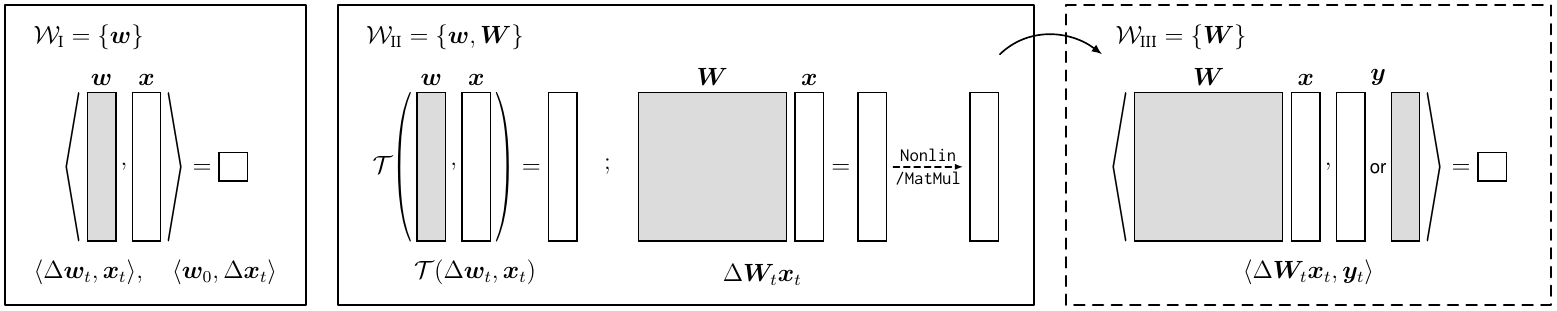}
    \caption{
        \textbf{Where to measure maximal updates.}
        \textcolor{gray}{Gray} boxes denote trainable weights.
        Each example classifies the leftmost weight.
        The terms below each example must be of order one for maximal update to hold.
        In the right panel, $\vy$ absorbs the logit multiplier.
    }
    \label{fig:weight-taxonomy}
\end{figure*}

\section{The Generalized Maximal Feature Learning Principle: Intuition and Examples}
\label{sec:maximal-feature-learning-principle}

To overcome the restriction in \cref{thm:standard-attention-feature-decay}, we revisit the requirement in \cref{def:mup-criteria}\cref{it1:def:mup-criteria} that $\vq$ and $\vk$ have order-one coordinate size at initialization.
For $\gamma=\frac{1}{2}$, Cauchy--Schwarz gives
\[
    |\mS_{t,i,j}|
    \le \sqrt{n}\normrms*{\vq_{t,i}}\normrms*{\vk_{t,j}}.
\]
Hence, coordinate sizes of $\bigO_{\PP}(n^{-1/4})$ for both $\vq$ and $\vk$ suffice to keep the attention logits bounded even under perfect alignment.
We therefore allow prefeatures to start at smaller scales and bound their changes relative to their initial coordinate size (\cref{def:maximal-feature-learning-principle}\cref{it1:def:maximal-feature-learning-principle,it2:def:maximal-feature-learning-principle}).

At this scale, changes in $\vq$ and $\vk$ vanish in coordinate size but can still change an attention logit by order one.
We call features used directly in an inner product to compute a logit \emph{pre-logit features} and no longer require such prefeatures to learn (\cref{def:maximal-feature-learning-principle}\cref{it4:def:maximal-feature-learning-principle}).
Since an attention logit can change through $\vh$ alone, we measure the contribution of each Q/K weight update to the logit itself (\cref{def:maximal-feature-learning-principle}\cref{it5:def:maximal-feature-learning-principle}).
More generally, where we measure a weight update depends on how its output is used; see \cref{def:weight-taxonomy,fig:weight-taxonomy}.

\begin{definition}[Generalized measure of maximal update]
    \label{def:weight-taxonomy}
    We partition the trainable weights $\fW=\fW_{\RomanI}\sqcup\fW_{\RomanII}\sqcup\fW_{\RomanIII}$ according to how their outputs are used.
    For each group, we specify how to measure the contribution of a weight update:
    \begin{itemize}
        \item \emph{Readout weights} ($\fW_{\RomanI}$) map a feature to an output of width-independent dimension.
        We use both readout contributions in \cref{def:mup-criteria}\cref{it5:def:mup-criteria}.

        \item \emph{Vector-output weights} ($\fW_{\RomanII}$) produce a feature that the next operation maps to a width-$n$ vector.
        For matrices, we use the prefeature contribution in \cref{def:mup-criteria}\cref{it5:def:mup-criteria}.
        For a coordinatewise operation $\fT(\vw,\vx)$ linear in $\vw$, we measure the contribution by $\normrms*{\fT(\Delta\vw_t,\vx_t)}$.

        \item \emph{Inner-product weights} ($\fW_{\RomanIII}$) produce a feature used directly in a logit $p_t=\alpha_n(\mW_t\vx_t)^{\transpose}\vy_t$, where $\alpha_n$ is independent of $t$.
        We measure the contribution by $|\alpha_n((\Delta\mW_t)\vx_t)^{\transpose}\vy_t|$.
    \end{itemize}
\end{definition}

For example, in $\vw^{\transpose}\phi(\mW\vx)$ with an activation $\phi$, we have $\vw\in\fW_{\RomanI}$ and $\mW\in\fW_{\RomanII}$.
In $\alpha_n(\mW\vx)^{\transpose}\vy$, however, $\mW\in\fW_{\RomanIII}$.
We now generalize \cref{def:mup-criteria} as follows.

\begin{principle}[Generalized Maximal Feature Learning Principle (generalized \maximalupdate-Principle)]
    \label{def:maximal-feature-learning-principle}
    We require the following:
    \begin{enumerate}[label=\upshape(\roman*)]
        \item\label{it1:def:maximal-feature-learning-principle} \emph{Stability at initialization.}
        For every input $\vxi$, each prefeature $\vz$ satisfies \textcolor{\colorEmph}{$\normrms{\vz_0(\vxi)}=\bigO_{\PP}(1)$} and each logit $p$ satisfies $|p_0(\vxi)|=\bigO_{\PP}(1)$.

        \item\label{it2:def:maximal-feature-learning-principle} \emph{Stability during training.}
        For any training routine and any step $t\ge1$, we require \textcolor{\colorEmph}{$\normrms*{\Delta\vz_t(\vxi)}/\normrms*{\vz_0(\vxi)}=\bigO_{\PP}(1)$} for each prefeature $\vz$ if $\normrms*{\vz_0(\vxi)}\neq0$, and $|p_t(\vxi)|=\bigO_{\PP}(1)$ for every logit $p$ and every input $\vxi$.

        \item\label{it3:def:maximal-feature-learning-principle} \emph{Nontriviality.}
        Same as in \cref{def:mup-criteria}\cref{it3:def:mup-criteria}.

        \item\label{it4:def:maximal-feature-learning-principle} \emph{Feature learning.}
        For each prefeature $\vz$ that is \textcolor{\colorEmph}{not a pre-logit feature}, there exist a training routine, a step $t\ge1$ and an input $\vxi$ such that $\normrms{\Delta\vz_t(\vxi)}=\bigTheta_{\PP}(1)$.

        \item\label{it5:def:maximal-feature-learning-principle} \emph{Maximal update.}
        For each weight, every contribution specified in \textcolor{\colorEmph}{\cref{def:weight-taxonomy}} must be of order one for some training routine, step $t\ge1$, and input $\vxi$.
    \end{enumerate}
\end{principle}

The generalized \maximalupdate-Principle preserves the main idea behind \cref{def:mup-criteria}: each weight update should be able to contribute at order one.
For weights whose outputs enter a logit through an inner product, we measure this contribution at the logit rather than at the pre-logit feature.

\subsection{Single-layer Attention}
\label{sec:single-layer-attention}

In \cref{eqn:attention-model}, $\vq$ and $\vk$ are pre-logit features for the attention logits, and $\vo$ is the pre-logit feature for the output logits.
Of the four prefeatures $\vh,\vq,\vk,\vv$, only $\vh$ and $\vv$ must therefore learn.
We measure relative changes at positions $i$ with $\vxi_i\ne0$.
By \cref{def:weight-taxonomy}, $\fW_{\RomanI}=\set{\mW_{\Rrole}}$, $\fW_{\RomanII}=\set{\mW_{\Urole},\mW_{\Vrole}}$, and $\fW_{\RomanIII}=\set{\mW_{\Qrole},\mW_{\Krole}}$.
Applying \cref{def:maximal-feature-learning-principle} to this model (\cref{des:attention-muap-requirements}) gives the following result.

\begin{theorem}[\maximalupdate-attention parametrization; \muAP]
    \label{thm:muap-parametrization}
    For $\gamma\ge0$, a parametrization satisfying \cref{def:maximal-feature-learning-principle} exists if and only if $\gamma\le1$.
    For each such $\gamma$, the unique Q/K-symmetric parametrization is given by
    \begin{equation}\label{eqn:muap-symmetric-exponents}
        (b_{\role},c_{\role})=
        \begin{cases}
            (0,-1),&\role=\Urole,\\
            (1-\frac{\gamma}{2},1-\gamma),&\role\in\set{\Qrole,\Krole},\\
            (\frac{1}{2},0),&\role=\Vrole,\\
            (1,1),&\role=\Rrole.
        \end{cases}
    \end{equation}
    Given the same initialization up to Q/K rescaling and the same training routine, all solutions yield identical attention logits and predictions at every width and step.
\end{theorem}

At $\gamma=1$, \cref{eqn:muap-symmetric-exponents} recovers \muP in \cref{eqn:mup-exponents}.
For $0\le\gamma\le1$, the symmetric \muAP rescales the initial Q/K weights of \muP by $n^{-(1-\gamma)/2}$ and their SGD learning rates by $n^{-(1-\gamma)}$.
The former preserves the attention logits since $n^{-\gamma}(n^{-(1-\gamma)/2})^2=1/n$.
Since the Q/K gradients scale inversely to the weights, the latter preserves the weight rescaling at every SGD step.
We give the proof in \cref{app:attention-classification-proofs}.

\paragraph{Adam.}
For the Adam optimizer \citep{kingma2015adam}, scaling the gradients and $\epsilon$ together leaves the normalized update unchanged.
Thus, relative to \muP for Adam \citep{yang2023tensor4b}, we scale the Q/K learning rate by the same factor $n^{-(1-\gamma)/2}$ used for the Q/K initialization standard deviation and scale $\epsilon$ by its reciprocal.
See \cref{app:adam-optimizer} for the derivation of the Adam scalings in \cref{tab:muap-scalings}.

\subsection{Deep MLP}
\label{sec:deep-mlp}

Consider an MLP with $L\ge1$ hidden layers of width $n$.
Starting from $\vx^0=\vxi$, we define $\vh^\ell=\mW^\ell\vx^{\ell-1}$ and $\vx^\ell=\phi(\vh^\ell)$ for $1\le\ell\le L$, with readout $\vf=\mW^{L+1}\vx^L$.
We take $\phi$ to be $\tanh$ or the $\sigma$-GELU in \cref{eqn:mlp-sigma-gelu} for sufficiently small $\sigma>0$.
We initialize the layers independently and train by SGD as in \cref{eqn:attention-parametrization}, with layerwise exponents $(b_\ell,c_\ell)$.

The prefeatures are $\vh^1,\dots,\vh^L$, and the logits are the coordinates of $\vf$.
Since the only pre-logit feature is the final activation $\vx^L$, every hidden prefeature must learn.
By \cref{def:weight-taxonomy}, $\fW_{\RomanI}=\set{\mW^{L+1}}$, $\fW_{\RomanII}=\set{\mW^1,\dots,\mW^L}$, and $\fW_{\RomanIII}=\varnothing$.
Applying \cref{def:maximal-feature-learning-principle} to this MLP (\cref{des:mlp-requirements}) gives the following result.

\begin{theorem}[\maximalupdate-MLP parametrization, {cf.~\citet[Theorem~E.5]{yang2021tensor4}}]
    \label{thm:mlp-mup-recovery}
    For this MLP, a layerwise bc-parametrization satisfies \cref{def:maximal-feature-learning-principle} if and only if
    \begin{equation}\label{eqn:mlp-mup-exponents}
        (b_\ell,c_\ell)=
        \begin{cases}
            (0,-1),&\ell=1,\\
            (1/2,0),&2\le\ell\le L,\\
            (1,1),&\ell=L+1.
        \end{cases}
    \end{equation}
\end{theorem}

For this MLP, the generalized \maximalupdate-Principle modifies only the stability requirements of \cref{def:mup-criteria} and still uniquely selects \muP.
We give the proof in \cref{app:mlp-mup-proof}.

\subsection{Deep Transformer}
\label{sec:deep-transformer}

Consider a Transformer with $B\ge1$ blocks of width $n$, input representation $\vh_i^0=\mW_{\Urole}\vxi_i$ and readout $\vf_i=\mW_{\Rrole}\vh_i^B$.
Each block is either a feedforward network (FFN) or an attention layer.
All FFN blocks use the same activation $\phi$ from \cref{sec:deep-mlp} and act tokenwise:
\[
    \vg^\ell_i=\mW^\ell_{\UProle}\vh^{\ell-1}_i,\qquad
    \vx^\ell_i=\phi(\vg^\ell_i),\qquad
    \vh^\ell_i=\mW^\ell_{\DOWNrole}\vx^\ell_i.
\]
An attention block computes $\vq^\ell,\vk^\ell,\vv^\ell$ and $\mS^\ell$ from $\vh^{\ell-1}$ as in \cref{eqn:attention-model}, with multiplier $n^{-\gamma_\ell}$ and output $\vh^\ell=\vo^\ell$.
We initialize all weights independently and train by SGD as in \cref{eqn:attention-parametrization}.
If the network contains attention, we assume $\vxi_i\ne0$ for all $i$ and $\sum_i\vxi_i\ne0$ for every input sequence.

For mathematical convenience, we treat the identity activation following $\vh^0$ and each block output $\vh^\ell$ as a nonlinearity.
The logits are the coordinates of $\vf_i$ and the entries of $\mS^\ell$ at each attention layer.
The corresponding pre-logit features are the final activation supplied to the readout and the queries and keys at each attention layer.
We require feature learning in the hidden representations $\vh^0,\dots,\vh^B$, the FFN prefeatures $\vg^\ell$ and the attention values $\vv^\ell$.
By \cref{def:weight-taxonomy}, the readout belongs to $\fW_{\RomanI}$, the input, FFN and value matrices to $\fW_{\RomanII}$, and the Q/K matrices to $\fW_{\RomanIII}$.

The following theorem shows that combining \muAP for attention with \muP for the remaining weights suffices to satisfy \cref{def:maximal-feature-learning-principle} (\cref{des:transformer-requirements}).
With the standard attention multiplier $1/\sqrt{n}$, this yields the scalings in \cref{tab:muap-scalings}.
The proof is given in \cref{app:transformer-sufficiency}.

\begin{theorem}[\maximalupdate-Transformer parametrization]
    \label{thm:transformer-sufficiency}
    For any sequence of the above blocks, the Transformer satisfies \cref{def:maximal-feature-learning-principle} if: 
    (i) the input and readout matrices have exponents $(0,-1)$ and $(1,1)$, respectively;
    (ii) every FFN matrix has exponents $(1/2,0)$;
    and (iii) each attention block uses the Q/K/V exponents of \muAP (\cref{eqn:muap-symmetric-exponents} or \eqref{eqn:muap-exponent-family}) with $\gamma=\gamma_\ell$.
\end{theorem}

\section{Classification of Attention Parametrizations}
\label{sec:attention-classification}

\begin{figure}[!htbp]
    \centering
    \includegraphics[width=0.9\linewidth]{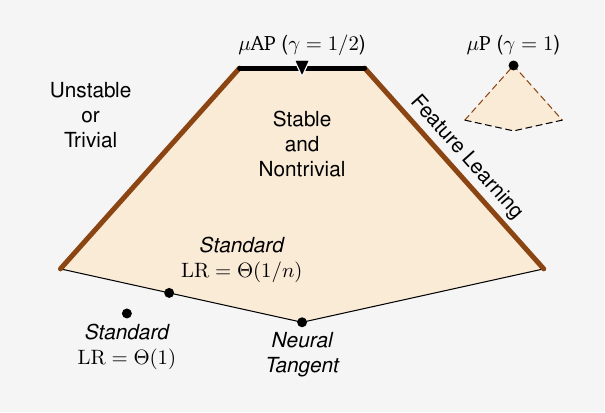}
    \caption{
        \textbf{A caricature of attention parametrizations.}
        At $\gamma=\frac{1}{2}$, the shaded region represents stable, nontrivial parametrizations.
        The \textcolor{\colorFeature}{brown} edges and the \textcolor{black}{black} horizontal segment admit feature learning in \cref{def:maximal-feature-learning-principle}, with the latter corresponding to \muAP.
        The dashed outline shows the corresponding region at $\gamma=1$, with \muP at its top vertex.
        \emph{Standard} denotes the standard parametrization (SP) with learning rate $\eta$ or $\eta/n$, and \emph{Neural Tangent} denotes the neural tangent parametrization (NTP) (see \cref{tab:attention-criteria-comparison} for details).
    }
    \label{fig:attention-phase-diagram-caricature}
\end{figure}

To derive the \muAP family in \cref{thm:muap-parametrization}, we classify the bc-parametrizations of single-layer attention in \cref{eqn:attention-model,eqn:attention-parametrization} according to the five criteria in \cref{def:maximal-feature-learning-principle}, allowing all exponents $(b_{\role},c_{\role})$ and $\gamma\ge0$ to vary.
\cref{fig:attention-phase-diagram-caricature} illustrates the classification.
We give the proofs in \cref{app:attention-classification-proofs}.

\begin{theorem}[Stability at initialization]
    \label{thm:attention-initialization-stability}
    A parametrization is stable at initialization if and only if
    \[
        \begin{aligned}
            &b_{\Urole}\ge0,
            \qquad
            b_{\Urole}+b_{\role}\ge1/2
            \quad(\role\in\set{\Qrole,\Krole,\Vrole}),\\
            &\gamma+2b_{\Urole}+b_{\Qrole}+b_{\Krole}\ge3/2,
            \qquad
            b_{\Urole}+b_{\Vrole}+b_{\Rrole}\ge1.
        \end{aligned}
    \]
\end{theorem}

For $\vxi_i\ne0$, the initial coordinate size of $\vh_i$ is $\bigTheta_{\PP}(n^{-b_{\Urole}})$.
Multiplication by $\mW_{\role,0}$ for $\role\in\set{\Qrole,\Krole,\Vrole}$ introduces a factor of $n^{1/2-b_{\role}}$ in coordinate size.
The first two inequalities in \cref{thm:attention-initialization-stability} therefore keep all prefeatures bounded.
At initialization, inner products on independent ``Gaussian-like'' width-$n$ vectors introduce a factor of $\sqrt{n}$.
Thus $|\mS_{0,i,j}|=\bigO_{\PP}(n^{-\exponent_{\mS_0}})$ and $\norm{\vf_{0,i}}=\bigO_{\PP}(n^{-\exponent_{\vf_0}})$, where 
\[
    \begin{aligned}
        \exponent_{\mS_0}&\coloneqq\gamma+2b_{\Urole}+b_{\Qrole}+b_{\Krole}-3/2,\\
        \exponent_{\vf_0}&\coloneqq b_{\Urole}+b_{\Vrole}+b_{\Rrole}-1.
    \end{aligned}
\]
The last two inequalities in \cref{thm:attention-initialization-stability} therefore require all logits to be bounded.
To study stability during training, we define $\mD_t\coloneqq\mW_{\Rrole,t}\mW_{\Vrole,t}\mW_{\Urole,t}\in\RR^{d_{\mathrm{out}}\times d_{\mathrm{in}}}$.
Under stable training, $\norm{\mD_t}=\bigO_{\PP}(n^{-\exponent_{\mD}})$, where
\[
    \exponent_{\mD}\coloneqq\min\set{\exponent_{\vf_0},
        2\exponent_{\vf_0}+\min_{\role\in\set{\Urole,\Vrole,\Rrole}}(c_{\role}-2b_{\role})}.
\]
The first term accounts for $\mD_0$, and the second for the largest contribution from the U, V and readout updates.

\begin{theorem}[Stability during training]
    \label{thm:attention-training-stability}
    A parametrization stable at initialization is stable during training if and only if $\exponent_{\mD}\ge0$ and
    \[
        \begin{aligned}
            \exponent_{\mD}+\min_{\role\in\set{\Urole,\Vrole}}(c_{\role}-2b_{\role})
            &\ge-1,\\
            \exponent_{\mD}+\min_{\role\in\set{\Urole,\Qrole,\Krole}}(c_{\role}-2b_{\role})
            &\ge\max\set{-\exponent_{\mS_0}-\tfrac{1}{2},-2\exponent_{\mS_0}}.
        \end{aligned}
    \]
\end{theorem}

The condition $\exponent_{\mD}\ge0$ keeps $\mD_t$ bounded.
The U/V inequality controls the relative changes in $\vh$ and $\vv$ due to gradients backpropagated through the values.
In the U/Q/K inequality, the lower bound $-\exponent_{\mS_0}-\tfrac{1}{2}$ controls the relative changes in $\vh,\vq,\vk$, while $-2\exponent_{\mS_0}$ keeps the attention logits bounded.
For example, SP in \cref{tab:muap-scalings} has $\exponent_{\mD}=-1$ and is therefore unstable during training (see \cref{fig:attention-training-dynamics}).

\begin{theorem}[Nontriviality]
    \label{thm:attention-nontriviality}
    A stable parametrization has nontrivial predictions and attention logits if and only if $\exponent_{\mD}=0$ and
    \[
        \min_{\role\in\set{\Urole,\Qrole,\Krole}}(c_{\role}-2b_{\role})=-2\exponent_{\mS_0}.
    \]
\end{theorem}

If $\exponent_{\mD}>0$, the predictions $\vf_{t,i}=\mD_t\sum_j\mA_{t,i,j}\vxi_j$ vanish throughout training, since $\sum_j\mA_{t,i,j}\vxi_j$ is bounded.
When $\exponent_{\mD}=0$, changes in the attention logits vanish whenever the minimum in \cref{thm:attention-nontriviality} exceeds $-2\exponent_{\mS_0}$.
Thus, nontriviality requires both bounds to be tight.
Moreover, \cref{thm:attention-training-stability} gives $-2\exponent_{\mS_0}\ge-\exponent_{\mS_0}-\frac{1}{2}$, so we have $\exponent_{\mS_0}\le\frac{1}{2}$.

\begin{theorem}[Feature learning]
    \label{thm:attention-feature-learning}
    A stable, nontrivial parametrization admits feature learning in $\vh$ and $\vv$ if and only if
    \[
        \begin{aligned}
            &(b_{\Urole},c_{\Urole})=(0,-1),\quad
            b_{\Rrole},c_{\Rrole}\ge1,\quad
            \min(b_{\Rrole},c_{\Rrole})=1.\\
            &b_{\Qrole},b_{\Krole}\ge1/2,\qquad
            b_{\Qrole}+b_{\Krole}=2-\gamma,\qquad
            b_{\Vrole}=1/2,\\
            &c_{\Qrole}\ge2b_{\Qrole}-1,\qquad
            c_{\Krole}\ge2b_{\Krole}-1,\qquad
            c_{\Vrole}\ge0\\
        \end{aligned}
    \]
\end{theorem}

Feature learning imposes a stronger constraint on the initial attention logits.
Since $b_{\Urole}=0$ and $c_{\Urole}=-1$, the U/Q/K inequality in \cref{thm:attention-training-stability} requires $\exponent_{\mS_0}\ge\frac{1}{2}$.
Together with nontriviality, this gives $\exponent_{\mS_0}=\frac{1}{2}$, or equivalently $b_{\Qrole}+b_{\Krole}=2-\gamma$.
Thus, $\mS_0$ have scale $n^{-1/2}$ for every admissible $\gamma$.

\begin{theorem}[Maximal update]
    \label{thm:attention-maximal-update}
    A stable, nontrivial parametrization that learns $\vh$ and $\vv$ satisfies the maximal-update criterion if and only if
    \[
        c_{\Vrole}=0,\quad 
        b_{\Rrole}=c_{\Rrole}=1,\quad
        c_{\role}=2b_{\role}-1\enspace(\role\in\set{\Qrole,\Krole}).
    \]
\end{theorem}

Feature learning alone still leaves the learning rates of Q, K, V, and readout undetermined.
Under \cref{thm:attention-feature-learning}, the V update contributes $\bigO_{\PP}(n^{-c_{\Vrole}})$ to the coordinate size of $\vv$.
For $\role\in\set{\Qrole,\Krole}$, the corresponding weight update contributes $\bigO_{\PP}(n^{-(c_{\role}-2b_{\role}+1)})$ to an attention logit.
Thus any strict inequality among these learning-rate bounds makes the corresponding contribution vanish.
The two readout conditions similarly require $b_{\Rrole}=c_{\Rrole}=1$.

Since $b_{\Qrole},b_{\Krole}\ge\frac{1}{2}$ and $b_{\Qrole}+b_{\Krole}=2-\gamma$, solutions exist precisely when $0\le\gamma\le1$.
Under Q/K symmetry, combining \cref{thm:attention-feature-learning,thm:attention-maximal-update} yields $b_{\Qrole}=b_{\Krole}=1-\gamma/2$ and $c_{\Qrole}=c_{\Krole}=1-\gamma$, as in \cref{thm:muap-parametrization}.

%% file: sections/tables/tab_muap.tex
\begin{table*}[!t]
    \caption{
        \textbf{\muAP and the standard parametrization (SP) for neural networks with $1/\sqrt{n}$ attention scaling.}
        We omit width-independent factors and use \fanin{} and \fanout{} to denote the input and output dimensions.
        The \muAP values are derived from \cref{eqn:muap-symmetric-exponents}, and the SP values are taken from \citet[Table~3]{yang2021tensor5}.
        Where the scalings differ, we show \muAP values in \textcolor{\colorEmph}{purple} and SP in \textcolor{gray}{gray} parentheses.
    }
    \label{tab:muap-scalings}
    \centering
    \newcommand{\spcompare}[2]{\textcolor{\colorEmph}{$#1$}\quad\textcolor{gray}{$(#2)$}}
    \begin{tabular*}{\linewidth}{@{\extracolsep{\fill}}lcccc@{}}
        \toprule[1pt]
        & Input weights & Output weights & Q/K weights & Other hidden weights \\
        \midrule
        Init.\ Var.
        & $1/\fanin$
        & \spcompare{1/\fanin^{2}}{1/\fanin}
        & \spcompare{1/\fanin^{3/2}}{1/\fanin}
        & $1/\fanin$ \\
        SGD LR
        & \spcompare{\fanout}{1}
        & \spcompare{1/\fanin}{1}
        & \spcompare{1/\sqrt{\fanin}}{1}
        & $1$ \\
        Adam LR
        & $1$
        & \spcompare{1/\fanin}{1}
        & \spcompare{1/\fanin^{5/4}}{1}
        & \spcompare{1/\fanin}{1} \\
        Adam $\epsilon$
        & \spcompare{1/\fanout}{1}
        & $1$
        & \spcompare{1/\fanin^{3/4}}{1}
        & \spcompare{1/\fanin}{1} \\
        \bottomrule[1pt]
    \end{tabular*}
\end{table*}

%% file: sections/sec_experiment.tex
\begin{figure}[!htbp]
    \centering
    \includegraphics[width=\linewidth]{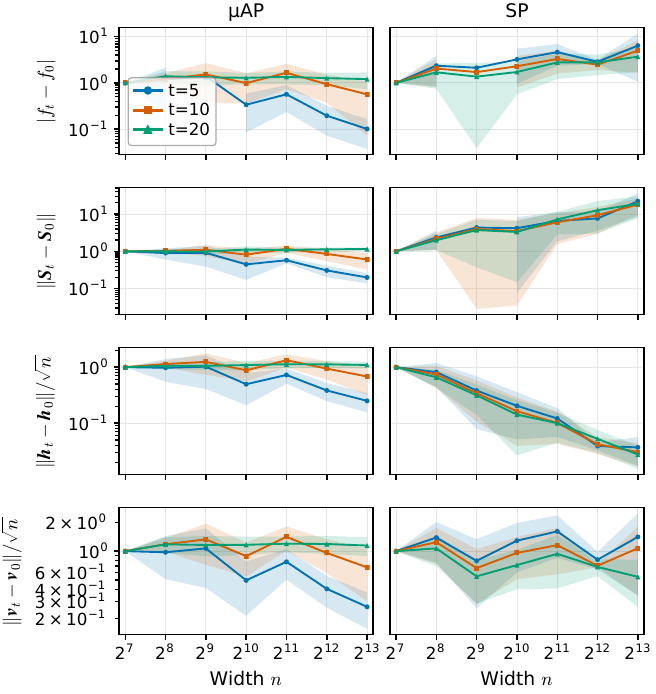}
    \caption{
        \textbf{Training dynamics of single-head attention under GD.}
        We use the same base learning rate across widths for each parametrization (left: \muAP, right: SP).
        Each curve is normalized by its value at $n=128$ before averaging over runs.
    }
    \label{fig:attention-training-dynamics}
\end{figure}

\begin{figure*}[!t]
    \centering
    \includegraphics[width=\linewidth]{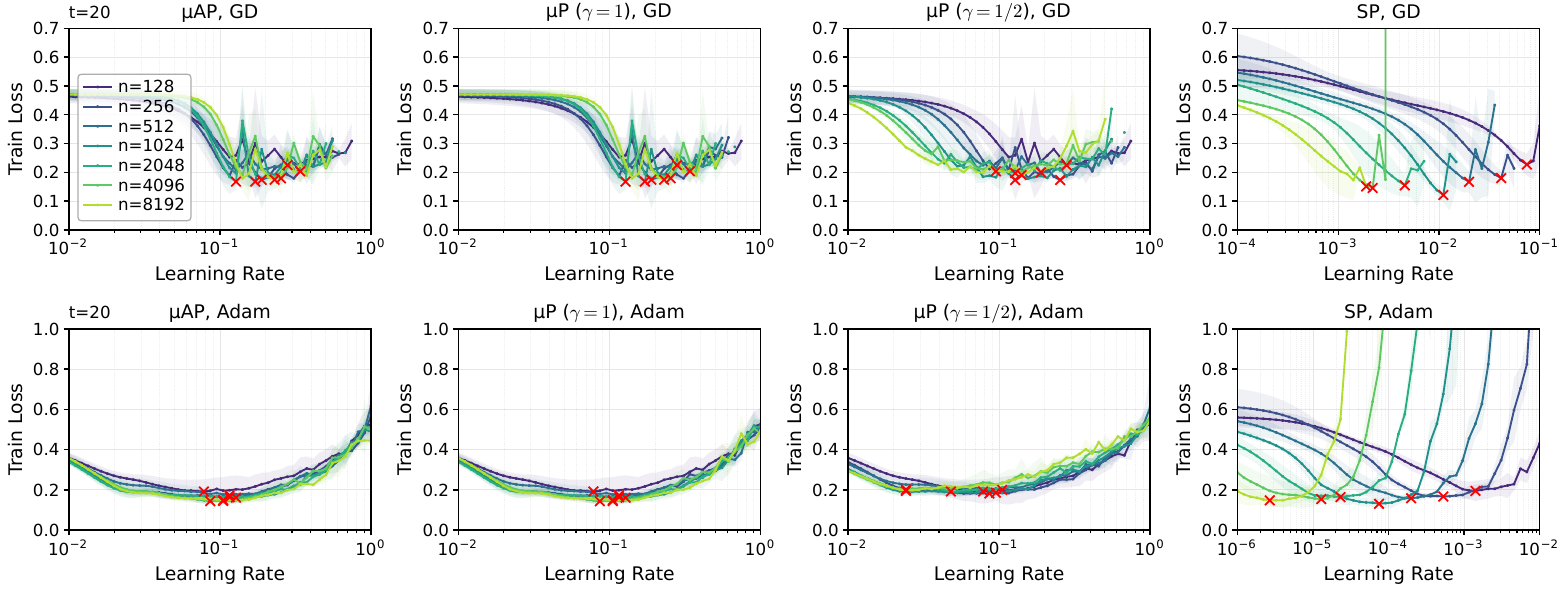}
    \caption{
        \textbf{Learning rate transfer.}
        Mean training loss versus the base learning rate at $t=20$ for two-head attention trained by GD (top) and Adam (bottom).
        \textcolor{red}{Red} crosses mark the optimal learning rate (i.e., the one achieving the minimum mean loss) for each width.
    }
    \label{fig:attention-learning-rate-transfer-linear}
\end{figure*}

\section{Experiments}\label{sec:experiments}

We study training dynamics and learning rate transfer for single-layer attention in synthetic in-context regression.
We use the input construction of \citet{he2025incontext} and adapt the output generating processes of \citet{hayou2026proof}.

\paragraph{Experimental setup.}
We generate $N=1000$ independent sequences of length $s=41$ with input dimension $d=5$.
For each sequence, we sample $\vomega\sim\fN(0,\mI_d/d)$.
For $i=1,\dots,s$, we generate $y_i=\vomega^{\transpose}\vx_i+\epsilon_i$, where $\vx_i\iid\fN(0,\mI_d)$ and $\epsilon_i\iid\fN(0,0.01)$.
Given the first $s-1$ pairs $(\vx_i,y_i)$ and the query $\vx_s$, the network predicts $y_s$.
We minimize half the mean squared error (MSE) on the query predictions and train all five matrices in \cref{eqn:attention-model} by GD or Adam.
We vary the total width $n$ over $\set{2^7,2^8,\dots,2^{13}}$.
Curves show means over three independent runs, with bands spanning one sample standard deviation on either side.
See \cref{app:network-architecture,app:implementation-details} for details.

\paragraph{Training dynamics.}
At $t=20$, changes in logits and representations remain comparable across widths under \muAP (\cref{fig:attention-training-dynamics}).
Under SP, changes in the attention logits grow with width while those in the input representation $\vh$ shrink.

\paragraph{Learning rate transfer.}
Under \muAP, the optimal base learning rate varies little across widths for both GD and Adam (\cref{fig:attention-learning-rate-transfer-linear}).
The loss curves nearly coincide with those of the original \muP ($\gamma=1$), consistent with \cref{thm:muap-parametrization}.
Changing only $\gamma$ from $1$ to $1/2$ in \muP yields an unstable parametrization under SGD (\cref{tab:attention-criteria-comparison}) and a more pronounced decrease in the optimal learning rate under Adam.
Under SP, the optimal learning rate decreases sharply with width for both optimizers.

\begin{figure}[!htbp]
    \centering
    \includegraphics[width=\linewidth]{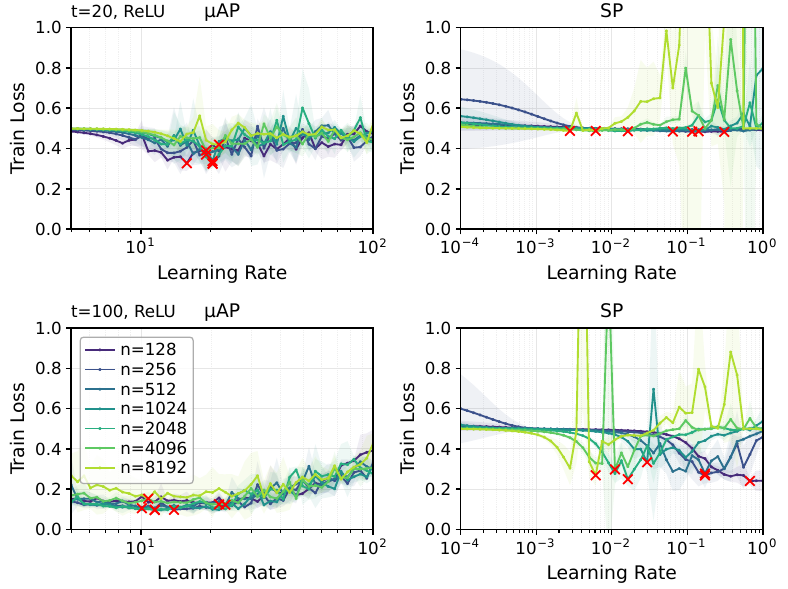}
    \caption{
        \textbf{Training loss with ReLU.}
        Mean training loss versus the base learning rate at GD step $t=20$ (top) or $t=100$ (bottom).
        We apply ReLU before and after the two-head attention block and train only Q, K and V.
    }
    \label{fig:attention-nonlinear-loss}
\end{figure}

\paragraph{Nonlinear data.}
We now set $y_i=\sign(\vomega^{\transpose}\vx_i+\epsilon_i)$ for every input.
We apply ReLU before and after the attention block, keep $\mW_{\Urole}$ and $\mW_{\Rrole}$ fixed at initialization, and train only Q, K and V by GD.
At $t=20$, the minimum loss under SP remains close to the zero predictor's loss of $1/2$, whereas \muAP already achieves a substantially lower loss (\cref{fig:attention-nonlinear-loss}).
At $t=100$, both parametrizations improve, but \muAP still achieves a lower minimum at every width.
The learning rate transfer results also persist under this setup.

\paragraph{Additional experiments.}
In \cref{app:additional-training-dynamics}, we extend the comparison of training dynamics to a broader set of parametrizations from \cref{tab:attention-criteria-comparison}.
We also compare different numbers of attention heads in \cref{app:attention-head-count-experiments}.

%% file: sections/sec_conclusion.tex
\section{Conclusion}

We showed that the criteria underlying \muP uniquely select $1/n$ scaling for single-layer attention trained by SGD, and proposed the generalized \maximalupdate-Principle, which enables maximal feature learning with the standard $1/\sqrt{n}$ attention scaling.
The generalized \maximalupdate-Principle yields \muAP for single-layer attention, uniquely recovers \muP for deep MLPs and gives sufficient conditions for maximal feature learning in deep Transformers.

Our experiments suggest that learning rates transfer across widths under \muAP.
However, establishing when the optimal base learning rate converges to a positive constant as width grows remains an open problem.
For linear MLPs, \citet{hayou2026proof} exploits the polynomial dependence of the training loss on the learning rate, a property that generally fails for softmax attention.
Another natural direction is to extend our classification to settings where the number of attention heads or the sequence length grows with width.

%% file: sections/sec_acknowledgements.tex
\section*{Acknowledgements}
The authors acknowledge support from the National Natural Science Foundation of China Grant 04130200126.

%% file: sections/sec_ai_use_statement.tex
\section*{AI Use Statement}
We used generative AI tools to edit the paper for readability and to write and edit parts of the plotting and analysis code.
We also used these tools to help verify the mathematical proofs.
The authors reviewed all AI-edited text, tested the AI-assisted code, and checked every AI-assisted figure against the underlying experimental data.
We take responsibility for the final content of this work, including text, code, and figures produced with the aid of generative AI.

%% file: sections/sec_impact_statement.tex
\section*{Impact Statement}
This work aims to advance the theoretical understanding of parametrization and feature learning in Transformers.
We do not identify specific societal consequences that require discussion beyond those generally associated with advances in machine learning.

%% file: sections/app_classification.tex
\section{Classification of Attention Parametrizations Under \cref{def:mup-criteria}}
\label{app:attention-mup-classification}

To derive \cref{thm:attention-mup-recovery}, we classify the bc-parametrizations of single-layer attention in \cref{eqn:attention-model,eqn:attention-parametrization} according to \cref{def:mup-criteria}.
As in \cref{sec:attention-classification}, we vary all five pairs $(b_{\role},c_{\role})$ and $\gamma\ge0$.
Here, however, all four prefeatures must start at order-one coordinate size on nonzero tokens and admit feature learning.
We give the proofs in \cref{app:attention-mup-classification-proofs}.

\begin{theorem}[Stability at initialization]
    \label{thm:attention-mup-initialization-stability}
    A parametrization is stable at initialization if and only if
    \[
        b_{\Urole}=0,\qquad
        b_{\Qrole}=b_{\Krole}=b_{\Vrole}=\frac{1}{2},\qquad
        b_{\Rrole}\ge\frac{1}{2},\qquad
        \gamma\ge\frac{1}{2}.
    \]
\end{theorem}

The order-one initial coordinate sizes determine $b_{\Urole}=0$ and $b_{\Qrole}=b_{\Krole}=b_{\Vrole}=1/2$.
The initialization exponents of the attention logits and predictions in \cref{sec:attention-classification} then reduce to
\[
    \exponent_{\mS_0}=\gamma-\frac{1}{2},\qquad
    \exponent_{\vf_0}=b_{\Rrole}-\frac{1}{2}.
\]
Requiring both exponents to be nonnegative gives the lower bounds on $\gamma$ and $b_{\Rrole}$.
For $\vxi_i\ne0$, we have $\normrms{\vz_{0,i}}=\bigTheta_{\PP}(1)$, so bounding the relative change in each prefeature is equivalent to requiring $\normrms{\Delta\vz_{t,i}}=\bigO_{\PP}(1)$.

\begin{theorem}[Stability during training]
    \label{thm:attention-mup-training-stability}
    A parametrization stable at initialization is stable during training if and only if the following two conditions hold.
    \begin{enumerate}[label=\upshape(\roman*)]
        \item\label{it1:thm:attention-mup-training-stability} The value and readout updates satisfy
        \[
            c_{\Rrole}\ge1,\qquad
            \min\set{c_{\Urole},c_{\Vrole}-1}+\min\set{b_{\Rrole},c_{\Rrole}}\ge\max\set{0,1-b_{\Rrole}}.
        \]
        
        \item\label{it2:thm:attention-mup-training-stability} For the prediction coefficient $\mD_t=\mW_{\Rrole,t}\mW_{\Vrole,t}\mW_{\Urole,t}$, the exponent in \cref{sec:attention-classification} reduces to
        \[
            \exponent_{\mD}\coloneqq\min\set{b_{\Rrole}-\frac{1}{2},c_{\Rrole}-1,2b_{\Rrole}+c_{\Urole}-1,2b_{\Rrole}+c_{\Vrole}-2}.
        \]
        The U, Q and K updates satisfy
        \[
            \exponent_{\mD}+\min\set{c_{\Urole},c_{\Qrole}-1,c_{\Krole}-1}\ge\max\set{-\gamma,1-2\gamma}.
        \]
    \end{enumerate}
\end{theorem}

For standard attention, \cref{it2:thm:attention-mup-training-stability} requires
\[
    c_{\Urole}+\exponent_{\mD}\ge0,\qquad
    c_{\Qrole}+\exponent_{\mD}\ge1,\qquad
    c_{\Krole}+\exponent_{\mD}\ge1.
\]
NTP in \cref{tab:attention-criteria-comparison} attains all three bounds with equality: $\exponent_{\mD}=c_{\Urole}=0$ and $c_{\Qrole}=c_{\Krole}=1$.

\begin{theorem}[Nontriviality]
    \label{thm:attention-mup-nontriviality}
    A stable parametrization has nontrivial predictions and attention logits if and only if
    \[
        \exponent_{\mD}=0,\qquad
        \min\{c_{\Urole},c_{\Qrole}-1,c_{\Krole}-1\}=1-2\gamma.
    \]
    These conditions require $\frac{1}{2}\le\gamma\le1$.
\end{theorem}

For nontrivial predictions and attention logits, the minimum in \cref{thm:attention-mup-training-stability}\cref{it2:thm:attention-mup-training-stability} must equal $1-2\gamma$ with $\exponent_{\mD}=0$.
Stability requires $1-2\gamma\ge-\gamma$, hence $\gamma\le1$.
In particular, NTP at $\gamma=\frac{1}{2}$ is both stable and nontrivial.

\begin{theorem}[Feature learning]
    \label{thm:attention-mup-feature-learning}
    A stable, nontrivial parametrization admits feature learning in all four prefeatures if and only if
    \[
        \begin{aligned}
            \gamma&=1,\qquad c_{\Urole}=-1,\qquad c_{\Qrole},c_{\Krole},c_{\Vrole}\ge0,\\
            b_{\Rrole},c_{\Rrole}&\ge1,\qquad \min\set{b_{\Rrole},c_{\Rrole}}=1.
        \end{aligned}
    \]
\end{theorem}

In \cref{thm:attention-feature-learning}, the exponents $b_{\Qrole}$ and $b_{\Krole}$ can increase to compensate for a smaller $\gamma$.
Here \cref{thm:attention-mup-initialization-stability} gives $b_{\Qrole}=b_{\Krole}=\frac{1}{2}$, so $b_{\Qrole}+b_{\Krole}=2-\gamma$ forces $\gamma=1$.
For smaller $\gamma$, stability alone gives a quantitative bound on how much $\vh$, $\vq$ and $\vk$ can change.

\begin{corollary}[Freezing below $\gamma=1$]
    \label{cor:attention-mup-prefeature-decay}
    For the model in \cref{eqn:attention-model} with $\frac{1}{2}\le\gamma<1$, any parametrization stable in the sense of \cref{def:mup-criteria} satisfies
    \begin{equation}\label{eqn:attention-mup-prefeature-decay}
        \normrms*{\Delta\vz_t}
        =\bigO_{\PP}(n^{-(1-\gamma)}),
        \qquad \vz\in\set{\vh,\vq,\vk},
    \end{equation}
    at every step of every training routine and for every bounded evaluation sequence.
    In particular, these three prefeatures cannot learn.
\end{corollary}

At $\gamma=1/2$, \cref{cor:attention-mup-prefeature-decay} recovers \cref{thm:standard-attention-feature-decay} and extends the same bound to $\vq$ and $\vk$.
The values $\vv$, however, can still learn.
For example, consider the parametrization used in \cref{fig:attention-prefeature-decay}:
\begin{equation}\label{eqn:attention-stable-nontrivial-example}
    \begin{aligned}
        (b_{\Urole},c_{\Urole})&=(0,0), &
        (b_{\Qrole},c_{\Qrole})=(b_{\Krole},c_{\Krole})&=\left(\frac{1}{2},1\right),\\
        (b_{\Vrole},c_{\Vrole})&=\left(\frac{1}{2},0\right), &
        (b_{\Rrole},c_{\Rrole})&=(1,1).
    \end{aligned}
\end{equation}
This parametrization satisfies \cref{def:mup-criteria}\cref{it1:def:mup-criteria,it2:def:mup-criteria,it3:def:mup-criteria}, and the V update can produce an order-one change in $\vv$ (\cref{pro:attention-representation-contributions}).

\begin{theorem}[Maximal update]
    \label{thm:attention-mup-maximal-update}
    A stable, nontrivial parametrization that learns all four prefeatures satisfies the maximal-update criterion if and only if
    \[
        c_{\Qrole}=c_{\Krole}=c_{\Vrole}=0,
        \qquad b_{\Rrole}=c_{\Rrole}=1.
    \]
    Consequently, all five requirements hold if and only if
    \[
        \begin{aligned}
            (b_{\Urole},c_{\Urole})&=(0,-1),&
            (b_{\Rrole},c_{\Rrole})&=(1,1),\\
            (b_{\role},c_{\role})&=(\frac{1}{2},0)
            \quad(\role\in\set{\Qrole,\Krole,\Vrole}),&
            \gamma&=1.
        \end{aligned}
    \]
\end{theorem}

Changes in $\vh$ alone can account for learning in $\vq$, $\vk$ and $\vv$.
Requiring the Q, K and V updates themselves to contribute at order one gives $c_{\Qrole}=c_{\Krole}=c_{\Vrole}=0$, while the two readout conditions give $b_{\Rrole}=c_{\Rrole}=1$.
Together, these conditions recover the original \muP in \cref{eqn:mup-exponents}.

%% file: sections/app_experiment.tex
\section{Experimental Details}\label{app:experimental-details}

\subsection{Network architecture}
\label{app:network-architecture}

We use the single-layer attention model in \cref{eqn:attention-model} with $d_{\mathrm{in}}=d+1$ and $d_{\mathrm{out}}=1$.
We write $n$ for the total width and $m_n\coloneqq n/n_0$ for the width multiplier relative to the base width $n_0=128$.
For $H$ attention heads, we split each of $\vq_i$, $\vk_i$ and $\vv_i$ into $H$ vectors of dimension $n/H$.
Only the query at position $s$ attends to the first $s-1$ tokens.
For head $h=1,\dots,H$ and $j<s$, we compute
\[
    \mS_{s,j}^{(h)}=\sqrt{\frac{H}{n_0}}m_n^{-\gamma}(\vq_s^{(h)})^{\transpose}\vk_j^{(h)},
    \qquad
    \mA_{s,j}^{(h)}=\frac{\exp(\mS_{s,j}^{(h)})}{\sum_{r=1}^{s-1}\exp(\mS_{s,r}^{(h)})},
    \qquad
    \vo_s^{(h)}=\sum_{r=1}^{s-1}\mA_{s,r}^{(h)}\vv_r^{(h)}.
\]
We concatenate the head outputs to obtain $\vo_s\in\RR^n$.

For linear data, we train all five matrices and predict $f=\mW_{\Rrole}\vo_s$.
For nonlinear data, we apply ReLU before and after the attention block:
\[
    \vh_i=\relu(\mW_{\Urole}\vxi_i),
    \qquad
    f=\mW_{\Rrole}\relu(\vo_s).
\]
We keep $\mW_{\Urole}$ and $\mW_{\Rrole}$ fixed at initialization and train only Q, K and V.

We initialize the entries of $\mW_{\Urole}$ with standard deviation $1/\sqrt{d+1}$.
For GD, we use the exponents in \cref{tab:attention-criteria-comparison}, except in \cref{fig:attention-prefeature-decay}, where we use \cref{eqn:attention-stable-nontrivial-example}.
We use $\gamma=1$ for the original \muP and $\gamma=\frac{1}{2}$ otherwise.
At each width, we initialize all parametrizations in a run from the same standard Gaussian matrices.
The two attention multipliers agree at $m_n=1$.
The Q/K rescaling in \cref{sec:single-layer-attention} preserves the initial attention logits because
\[
    \sqrt{\frac{H}{n_0}}m_n^{-1/2}\left(m_n^{-1/4}\right)^2
    =\sqrt{\frac{H}{n_0}}m_n^{-1}.
\]
Under \muAP, the Q/K initialization standard deviation $m_n^{-3/4}/\sqrt{n_0}$ and GD learning rate $\eta m_n^{-1/2}$ match SP at $m_n=1$.

\subsection{Implementation details}
\label{app:implementation-details}

We train the networks in PyTorch using single precision on NVIDIA GeForce RTX 4090 D GPUs.

\paragraph{In-context regression.}
We adapt the two output generating processes of \citet{hayou2026proof} to $N=1000$ independent sequences of length $s=41$ with input dimension $d=5$.
For each sequence, we sample a single $\vomega\sim\fN(0,\mI_d/d)$ shared by the context and the query.
For $i=1,\dots,s$, we independently sample $\vx_i\iid\fN(0,\mI_d)$ and $\epsilon_i\iid\fN(0,0.01)$ and set
\[
    y_i=
    \begin{cases}
        \vomega^{\transpose}\vx_i+\epsilon_i,&\text{for linear data},\\
        \sign(\vomega^{\transpose}\vx_i+\epsilon_i),&\text{for nonlinear data},
    \end{cases}
\]
where $\sign(x)=1$ for $x\ge0$ and $-1$ otherwise.
Following \citet{he2025incontext}, we arrange the context examples and the query as columns of the input matrix
\[
    [\vxi_1,\dots,\vxi_s]
    =
    \begin{bmatrix}
        \vx_1 & \cdots & \vx_{s-1} & \vx_s\\
        y_1 & \cdots & y_{s-1} & 0
    \end{bmatrix}
    \in\RR^{(d+1)\times s}.
\]
The final column omits the query response $y_s$, which serves as the training target.
Writing $\vxi^{(m)}$ and $y_s^{(m)}$ for the $m$th sequence and its target, we minimize half the mean squared error
\[
    \fL_t=\frac{1}{2N}\sum_{m=1}^N
    \left(f_t(\vxi^{(m)})-y_s^{(m)}\right)^2.
\]
Within each run, we use all $N$ sequences at every step of gradient descent (GD) or Adam.

\paragraph{Training dynamics.}
In \cref{fig:attention-prefeature-decay}, we train single-head attention on linear data by GD.
At $t=5,10,20$, we measure
\[
    \left(
        \frac{1}{Ns}\sum_{m=1}^N\sum_{i=1}^s
        \normrms*{\Delta\vh_{t,i}(\vxi^{(m)})}^2
    \right)^{1/2}.
\]
We average this quantity over three independent runs and regress the logarithm of the mean on $\log n$ by least squares.
We sweep $48$ logarithmically spaced base learning rates in $[10^{-1},10]$.
To estimate the slopes, we retain rates that give finite, positive measurements at every width and step in all three runs.
For the left panel, we use the largest rate for which the training loss is below that of the zero predictor at every width and step in all three runs.

In \cref{fig:attention-training-dynamics,fig:attention-training-dynamics-comparison}, we use the same single-head setup on linear data and measure changes after $5$, $10$ and $20$ GD steps.
For each sequence, we compute the four squared changes
\[
    |\Delta f_t|^2,\qquad
    \sum_{j=1}^{s-1}|\Delta\mS_{t,s,j}|^2,\qquad
    \sum_{i=1}^s\normrms*{\Delta\vh_{t,i}}^2,\qquad
    \sum_{j=1}^{s-1}\normrms*{\Delta\vv_{t,j}}^2.
\]
We average each quantity over the $N$ sequences and take the square root.
For each run and step, we divide each curve by its value at $n_0=128$ before averaging over runs.

For each parametrization, we use one base learning rate across all widths and steps.
We search the GD grids for linear data in \cref{tab:attention-learning-rate-grids}.
For SP with learning rate $\eta/n$ and NTP, we instead test $48$ logarithmically spaced base learning rates in $[10^{-1},10^2]$ and $[10^{-1},10]$, respectively.
We choose the largest rate for which the training loss is below that of the zero predictor at every width and step in all three runs.
For SP with a width-independent learning rate, no rate satisfies this condition.
We therefore choose the rate for which the loss is below this threshold for the largest number of combinations of width, step and run.

\paragraph{Learning rate sweeps.}
For each $H\in\set{1,2,4}$, we measure training loss after $20$ steps of GD or Adam on linear data and after $20$ and $100$ steps of GD on nonlinear data.
We test $48$ logarithmically spaced base learning rates in each interval in \cref{tab:attention-learning-rate-grids}.
For each width and step count, we choose the rate with the lowest mean training loss among those with finite losses in all three runs.

\begin{table}[H]
    \caption{
        \textbf{Search intervals for the base learning rate.}
        The grids are the same for all head counts and training durations.
        On nonlinear data, we show all four parametrizations with one and four heads (\cref{fig:attention-nonlinear-loss-one-head,fig:attention-nonlinear-loss-four-heads}) and only \muAP and SP with two heads (\cref{fig:attention-nonlinear-loss}).
    }
    \label{tab:attention-learning-rate-grids}
    \centering
    \begin{tabular}{lcccc}
        \toprule[1pt]
        Data (optimizer) & \muAP & \muP ($\gamma=1$) & \muP ($\gamma=\frac{1}{2}$) & SP \\
        \midrule
        Linear (GD) & $[10^{-2},1]$ & $[10^{-2},1]$ & $[10^{-2},1]$ & $[10^{-4},10^{-1}]$ \\
        Linear (Adam) & $[10^{-2},1]$ & $[10^{-2},1]$ & $[10^{-2},1]$ & $[10^{-6},10^{-2}]$ \\
        Nonlinear (GD) & $[5,100]$ & $[5,100]$ & $[2,100]$ & $[10^{-4},1]$ \\
        \bottomrule[1pt]
    \end{tabular}
\end{table}

\subsection{Adam optimizer}
\label{app:adam-optimizer}

For an entry $w_t$ of $\mW_{\role,t}$ with gradient $g_t$, Adam \citep{kingma2015adam} gives the update
\[
    w_{t+1}=w_t-\eta_{\role}\frac{\widehat{m}_t}{\sqrt{\widehat{v}_t}+\epsilon_{\role}},
\]
where $\widehat{m}_t$ and $\widehat{v}_t$ are the bias-corrected exponential moving averages of $g_t$ and $g_t^2$, respectively.
Following \citet[Appendix~D.5]{dey2025completep}, we scale $\epsilon_{\role}$ with $\sqrt{\widehat{v}_t}$ and use $\eta_{\role}$ to set the size of the update.

In our experiments on linear data, we use $(\beta_1,\beta_2)=(0.9,0.95)$, base values $\eta$ and $\epsilon_0=10^{-8}$, and no weight decay.
SP uses these base values for every matrix.

\paragraph{Non-Q/K weights.}
We retain the Adam learning rates of \muP \citep[Table~3]{yang2021tensor5}.
For order-one normalized updates, an order-one learning rate suffices for the input matrix because its input dimension is independent of width.
For value, FFN and readout matrices, the contributions from $n$ input coordinates can add coherently, motivating a learning rate proportional to $1/n$ \citep[Appendix~L.2.1]{yang2021tensor5}.

For \cref{eqn:attention-model}, write $d\vh_i\coloneqq n_0m_n\nabla_{\vh_i}\fL$, $d\vv_i\coloneqq n_0m_n\nabla_{\vv_i}\fL$ and $\vchi_i\coloneqq\nabla_{\vf_i}\fL$.
The chain rule gives
\[
    \nabla_{\mW_{\Urole}}\fL=\frac{1}{n_0m_n}\sum_i d\vh_i\vxi_i^{\transpose},\qquad
    \nabla_{\mW_{\Vrole}}\fL=\frac{1}{n_0m_n}\sum_i d\vv_i\vh_i^{\transpose},\qquad
    \nabla_{\mW_{\Rrole}}\fL=\sum_i\vchi_i\vo_i^{\transpose},
\]
where the sums run over tokens and sequences in the batch.
Taking the forward and rescaled backward vectors to have order-one coordinate size, we use
\[
    \eta_{\Urole}=\eta,\qquad
    \eta_{\Vrole}=\eta_{\Rrole}=\frac{\eta}{n_0}m_n^{-1},\qquad
    \epsilon_{\Urole}=\epsilon_{\Vrole}=\frac{\epsilon_0}{n_0}m_n^{-1},\qquad
    \epsilon_{\Rrole}=\epsilon_0.
\]
The readout gradient has no factor of $(n_0m_n)^{-1}$ because we absorb the readout multiplier into the trainable matrix $\mW_{\Rrole}$.

\paragraph{Q/K weights.}
Under \muP with $\gamma=1$, the Q/K matrices have the same initialization law and Adam learning rate as the value matrix \citep[Table~3]{yang2021tensor5}.
In \cref{eqn:attention-model}, the chain rule gives
\[
    \nabla_{\mW_{\Qrole}}\fL
    =\frac{1}{n}\sum_{i,j}\frac{\partial\fL}{\partial\mS_{i,j}}\vk_j\vh_i^\transpose,
    \qquad
    \nabla_{\mW_{\Krole}}\fL
    =\frac{1}{n}\sum_{i,j}\frac{\partial\fL}{\partial\mS_{i,j}}\vq_i\vh_j^\transpose.
\]
Order-one feature coordinates and loss derivatives with respect to the logits suggest the same $1/n$ gradient scale as for V.
The multiplier in \cref{app:network-architecture} differs from $1/n$ only by a width-independent factor, so we also use $\epsilon_{\Qrole}=\epsilon_{\Krole}=\epsilon_{\Vrole}$.

Changing the exponent from $1$ to $\gamma\in[0,1]$ scales the attention multiplier by $m_n^{1-\gamma}$.
For the symmetric \muAP, we preserve the logits by setting $\mW'_{\role,0}=m_n^{-(1-\gamma)/2}\mW_{\role,0}$ for $\role\in\set{\Qrole,\Krole}$ and keeping all other initial weights unchanged.
Suppose the weights remain related in this way through step $t$.
At each step $k\le t$, the chain rule gives $g'_k=m_n^{(1-\gamma)/2}g_k$.
Starting from zero moments and using the same $\beta_1,\beta_2$, we obtain
\[
    \widehat{m}'_t=m_n^{(1-\gamma)/2}\widehat{m}_t,\qquad
    \widehat{v}'_t=m_n^{1-\gamma}\widehat{v}_t.
\]
Taking $\epsilon'_{\role}=m_n^{(1-\gamma)/2}\epsilon_{\role}$ scales the numerator and denominator equally \citep[Remark~2.2.6]{yang2023tensor4b}.
With $\eta'_{\role}=m_n^{-(1-\gamma)/2}\eta_{\role}$, we obtain
\[
    w'_{t+1}
    =w'_t-\eta'_{\role}\frac{\widehat{m}'_t}{\sqrt{\widehat{v}'_t}+\epsilon'_{\role}}
    =m_n^{-(1-\gamma)/2}
    \left(w_t-\eta_{\role}\frac{\widehat{m}_t}{\sqrt{\widehat{v}_t}+\epsilon_{\role}}\right)
    =m_n^{-(1-\gamma)/2}w_{t+1}.
\]
All other gradients agree, so induction gives identical attention logits and predictions at every step on the same batches.

Starting from the \muP initialization variance $m_n^{-1}/n_0$ and the Adam settings for V, we obtain
\[
    (\mW'_{\role,0})_{\alpha\beta}\iid\fN\left(0,\frac{m_n^{-(2-\gamma)}}{n_0}\right),
    \qquad
    \eta'_{\role}=\frac{\eta}{n_0}m_n^{-(3-\gamma)/2},
    \qquad
    \epsilon'_{\role}=\frac{\epsilon_0}{n_0}m_n^{-(1+\gamma)/2}.
\]
At $\gamma=\frac{1}{2}$, the initialization variance, Adam learning rate and $\epsilon$ scale as $m_n^{-3/2}$, $m_n^{-5/4}$ and $m_n^{-3/4}$, respectively, as in \cref{tab:muap-scalings}.
The \muP baseline with $\gamma=\frac{1}{2}$ changes only the attention multiplier and retains the original initialization and optimizer settings.

\clearpage
\section{Additional Experiments}

\subsection{Analyzing training dynamics}
\label{app:additional-training-dynamics}

\input{sections/tables/tab_criteria}

\begin{figure*}[!htbp]
    \centering
    \includegraphics[width=\linewidth]{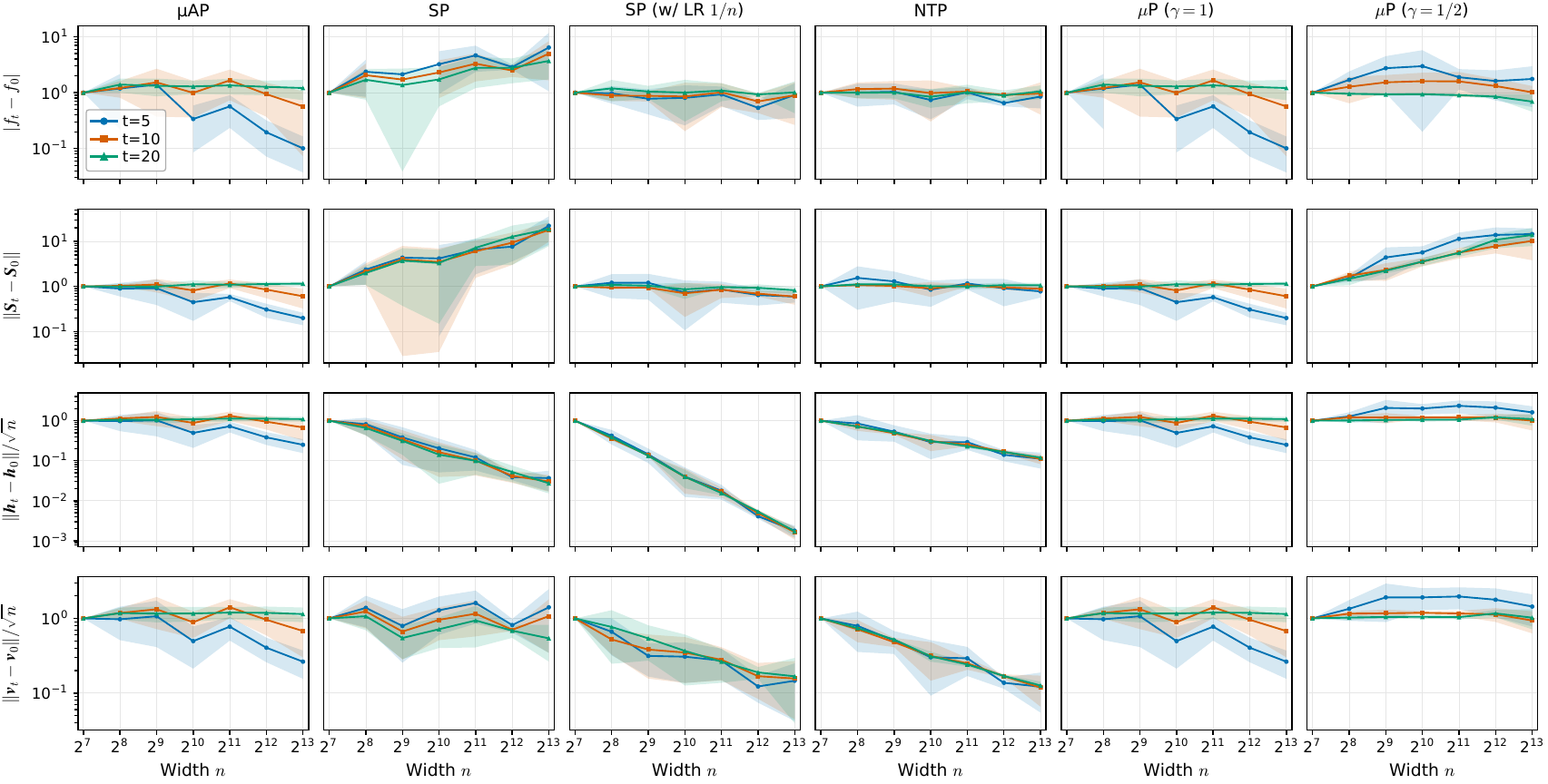}
    \caption{
        \textbf{Training dynamics of single-head attention under GD.}
        Rows show changes in predictions, attention logits, input representations and values at $t=5,10,20$ for the six parametrizations in \cref{tab:attention-criteria-comparison}.
        We use one base learning rate per parametrization across widths and normalize each curve by its value at $n=128$ before averaging over runs (as in \cref{fig:attention-training-dynamics}).
    }
    \label{fig:attention-training-dynamics-comparison}
\end{figure*}

We apply the classification in \cref{sec:attention-classification} to the six parametrizations in \cref{tab:attention-criteria-comparison} and compare their training dynamics in \cref{fig:attention-training-dynamics-comparison}.
Changing only $\gamma$ from $1$ to $1/2$ in \muP preserves stability at initialization but violates the U/Q/K inequality in \cref{thm:attention-training-stability}.
Here $\exponent_{\mD}=\exponent_{\mS_0}=0$, so the right-hand side is $0$, whereas the left-hand side is $-1$.
At $t=20$, changes in the attention logits grow with width for this variant but remain comparable across widths for the original \muP and \muAP.

SP with learning rate $\eta/n$ and NTP are stable and nontrivial, yet neither admits feature learning in $\vh$ or $\vv$.
At $t=20$, changes in predictions and attention logits remain comparable across widths for both parametrizations, whereas changes in $\vh$ and $\vv$ shrink.

\clearpage
\subsection{Varying the number of attention heads}
\label{app:attention-head-count-experiments}

\begin{figure*}[!htbp]
    \centering
    \includegraphics[width=\linewidth]{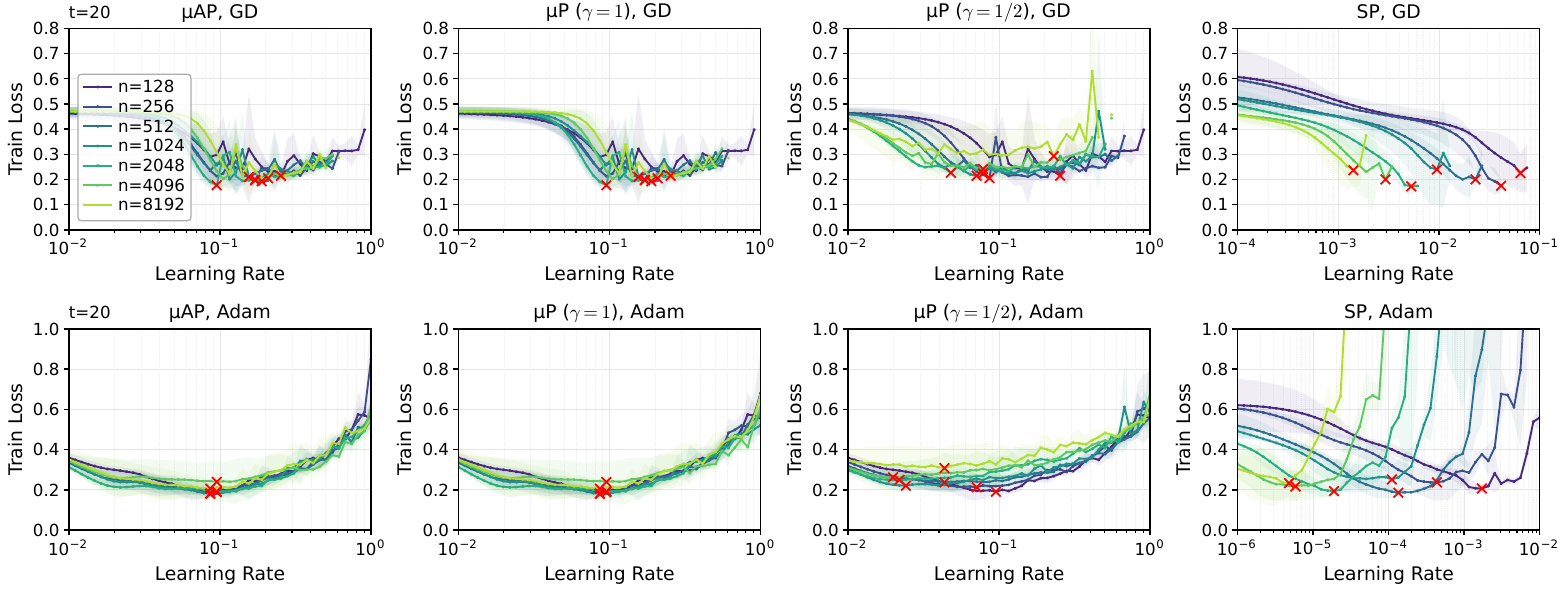}
    \caption{
        \textbf{Learning rate transfer with one attention head.}
        Mean training loss versus the base learning rate at $t=20$ for GD (top) and Adam (bottom).
        \textcolor{red}{Red} crosses mark the learning rate that minimizes the mean loss for each width (as in \cref{fig:attention-learning-rate-transfer-linear}).
    }
    \label{fig:attention-learning-rate-transfer-linear-one-head}
\end{figure*}

\begin{figure*}[!htbp]
    \centering
    \includegraphics[width=\linewidth]{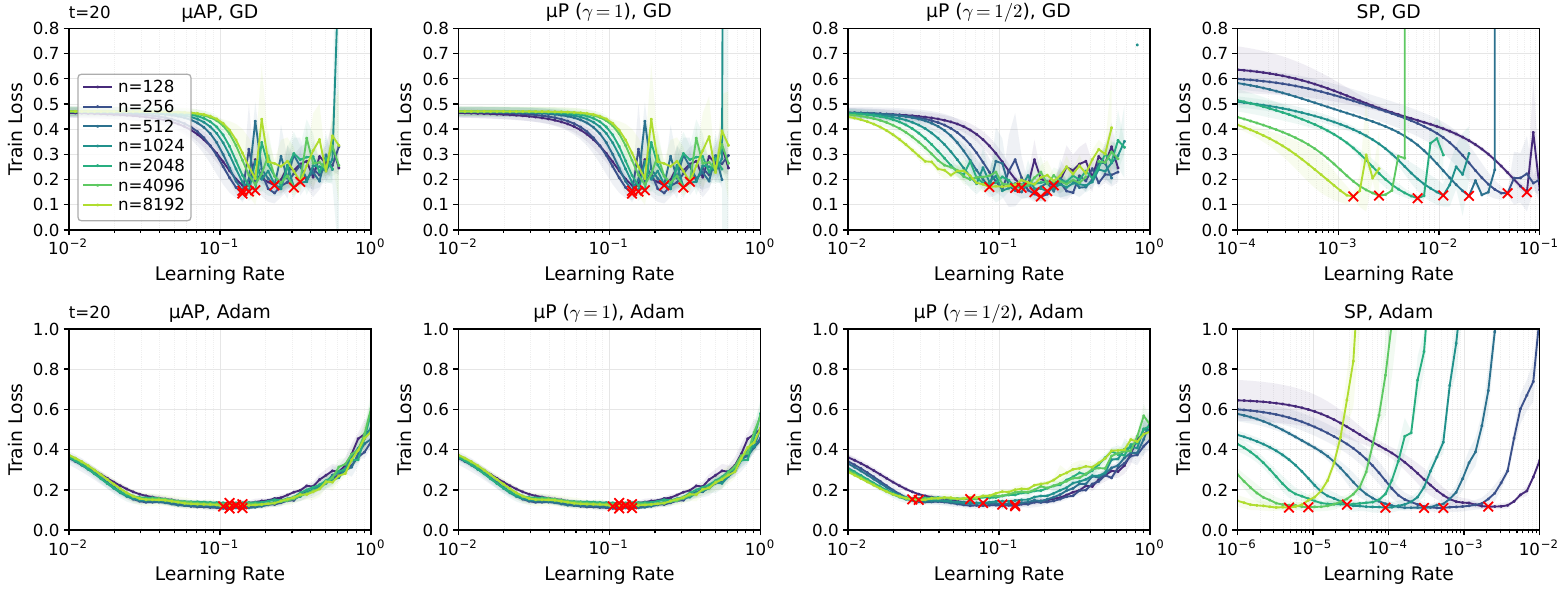}
    \caption{
        \textbf{Learning rate transfer with four attention heads.}
        Mean training loss versus the base learning rate at $t=20$ for GD (top) and Adam (bottom).
        \textcolor{red}{Red} crosses mark the learning rate that minimizes the mean loss for each width (as in \cref{fig:attention-learning-rate-transfer-linear}).
    }
    \label{fig:attention-learning-rate-transfer-linear-four-heads}
\end{figure*}

We repeat the learning rate sweeps in \cref{fig:attention-learning-rate-transfer-linear,fig:attention-nonlinear-loss} with $H=1$ and $H=4$ attention heads.
We use the same total widths $n$, so each head has dimension $n/H$.
On linear data, the optimal base learning rate under \muAP remains comparable across widths for both GD and Adam (\cref{fig:attention-learning-rate-transfer-linear-one-head,fig:attention-learning-rate-transfer-linear-four-heads}).
The loss curves again nearly coincide with those of the original \muP.

\begin{figure*}[!htbp]
    \centering
    \includegraphics[width=\linewidth]{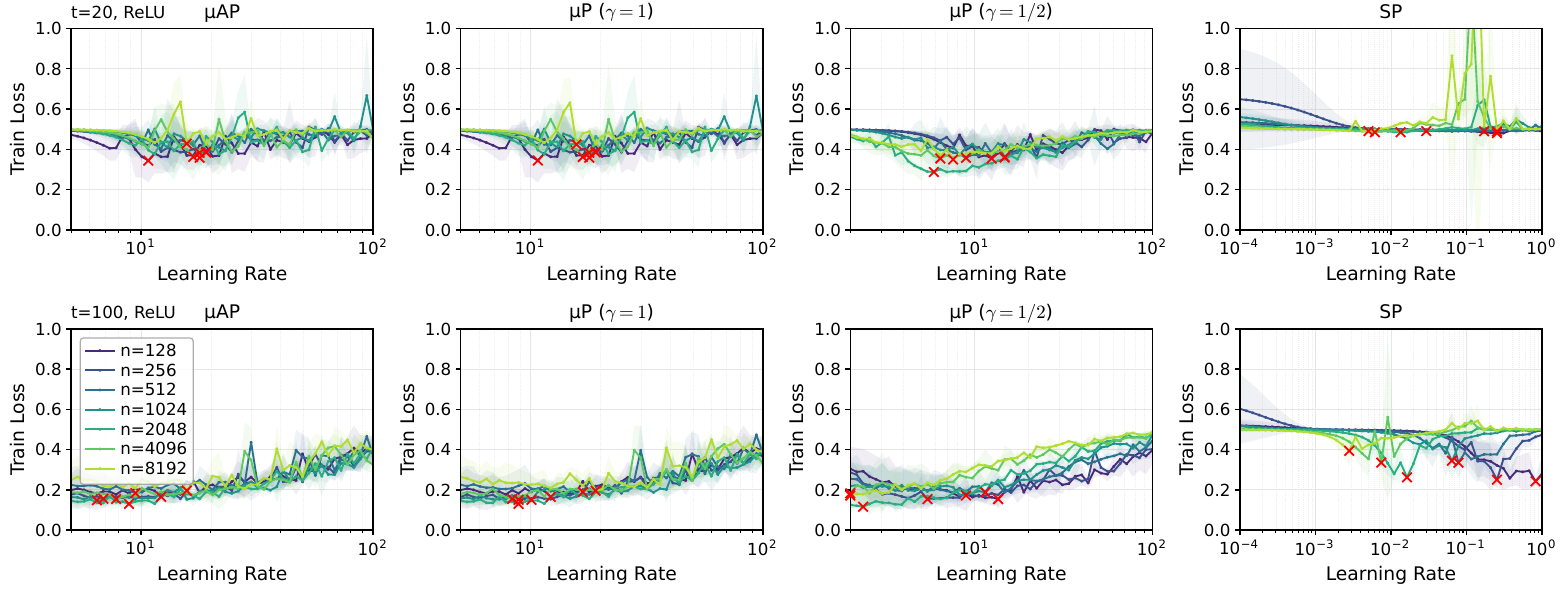}
    \caption{
        \textbf{Training loss with ReLU and one attention head.}
        Mean training loss versus the base learning rate at GD step $t=20$ (top) or $t=100$ (bottom).
        We apply ReLU before and after the attention block and train only Q, K and V (as in \cref{fig:attention-nonlinear-loss}).
        We also compare the original \muP ($\gamma=1$) and its variant with $\gamma=1/2$.
        \textcolor{red}{Red} crosses mark the learning rate that minimizes the mean loss for each width.
    }
    \label{fig:attention-nonlinear-loss-one-head}
\end{figure*}

\begin{figure*}[!htbp]
    \centering
    \includegraphics[width=\linewidth]{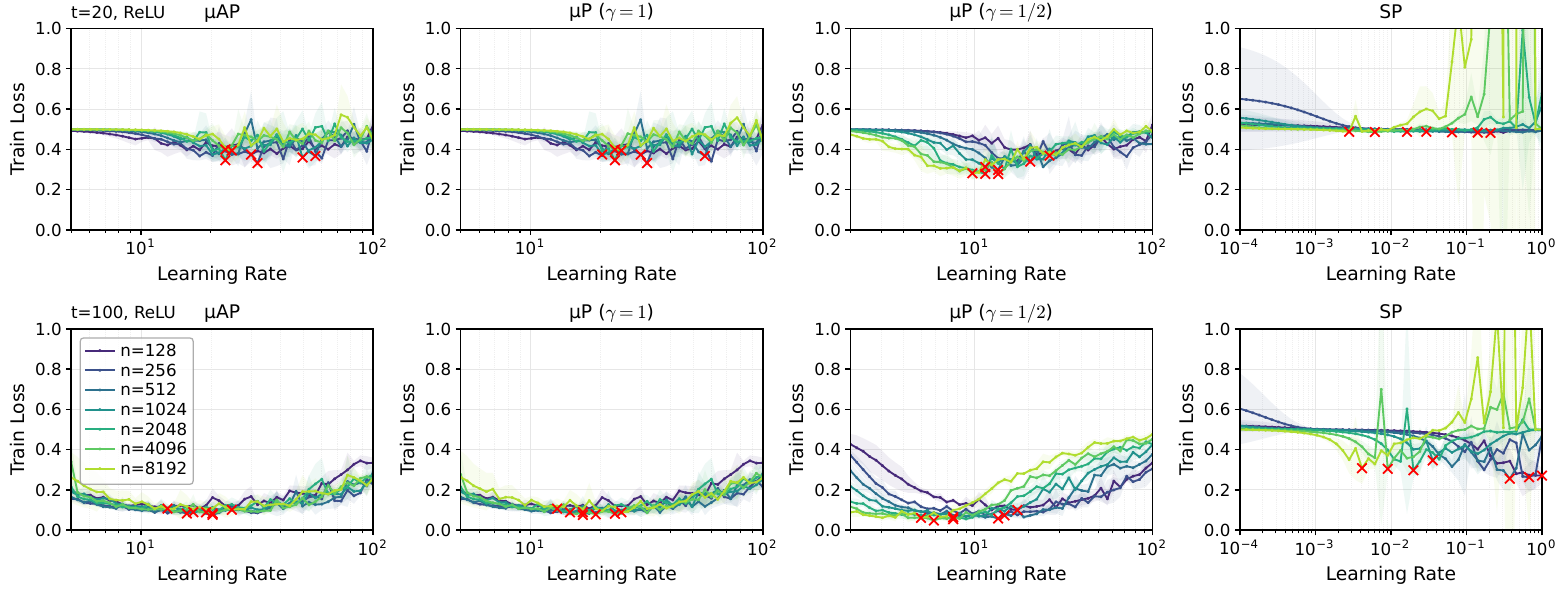}
    \caption{
        \textbf{Training loss with ReLU and four attention heads.}
        Mean training loss versus the base learning rate at GD step $t=20$ (top) or $t=100$ (bottom).
        We apply ReLU before and after the attention block and train only Q, K and V (as in \cref{fig:attention-nonlinear-loss}).
        We also compare the original \muP ($\gamma=1$) and its variant with $\gamma=1/2$.
        \textcolor{red}{Red} crosses mark the learning rate that minimizes the mean loss for each width.
    }
    \label{fig:attention-nonlinear-loss-four-heads}
\end{figure*}

On nonlinear data, \muAP achieves a lower minimum mean training loss than SP at every width after both $20$ and $100$ GD steps (\cref{fig:attention-nonlinear-loss-one-head,fig:attention-nonlinear-loss-four-heads}).

%% file: sections/tables/tab_criteria.tex
\begin{table*}[!htbp]
    \caption{
        \textbf{Weight exponents and the five criteria for single-head attention under SGD.}
        Each pair $(b_{\role},c_{\role})$ specifies the initialization and learning rate in \cref{eqn:attention-parametrization}; Q and K share the same exponents.
        The two \muP columns differ only in the attention multiplier.
        The original \muP uses $\gamma=1$; all other columns use $\gamma=\frac{1}{2}$.
        A checkmark indicates a satisfied criterion in \cref{def:maximal-feature-learning-principle}, a cross marks the first failure, and a dash marks subsequent criteria.
    }
    \label{tab:attention-criteria-comparison}
    \centering
    \begin{tabular*}{\linewidth}{@{\extracolsep{\fill}}lccccccc@{}}
        \toprule[1pt]
        & Parametrization & SP & SP (w/ LR $\frac{1}{n}$) & NTP & \muP ($\gamma=1$) & \muP ($\gamma=\frac{1}{2}$) & \muAP (ours) \\
        \midrule
        \midrule
        Input weights
        & $(b_{\Urole},c_{\Urole})$
        & $(0,0)$ & $(0,1)$ & $(0,0)$ & $(0,-1)$ & $(0,-1)$ & $(0,-1)$ \\
        \multirow{2}{*}{Hidden weights}
        & $(b_{\Qrole},c_{\Qrole})$
        & $(1/2,0)$ & $(1/2,1)$ & $(1/2,1)$
        & $(1/2,0)$ & $(1/2,0)$ & $(3/4,1/2)$ \\
        & $(b_{\Vrole},c_{\Vrole})$
        & $(1/2,0)$ & $(1/2,1)$ & $(1/2,1)$
        & $(1/2,0)$ & $(1/2,0)$ & $(1/2,0)$ \\
        Output weights
        & $(b_{\Rrole},c_{\Rrole})$
        & $(1/2,0)$ & $(1/2,1)$ & $(1/2,1)$
        & $(1,1)$ & $(1,1)$ & $(1,1)$ \\
        \midrule
        \multicolumn{2}{@{}l}{Stability at initialization}
        & \cmark & \cmark & \cmark & \cmark & \cmark & \cmark \\
        \multicolumn{2}{@{}l}{Stability during training}
        & \xmark & \cmark & \cmark & \cmark & \xmark & \cmark \\
        \multicolumn{2}{@{}l}{Nontriviality}
        & - & \cmark & \cmark & \cmark & - & \cmark \\
        \multicolumn{2}{@{}l}{Feature learning}
        & - & \xmark & \xmark & \cmark & - & \cmark \\
        \multicolumn{2}{@{}l}{Maximal update}
        & - & - & - & \cmark & - & \cmark \\
        \bottomrule[1pt]
    \end{tabular*}
\end{table*}

%% file: sections/app_proofs.tex
\section{Mathematical Tools}\label{app:mathematical-tools}

\subsection{Basics}\label{app:tools-basics}

For network quantities, probability is taken over the random initialization.
We write $\pto$, $\dto$ and $\asto$ for convergence in probability, in distribution and almost surely, respectively.
A sequence $(X_n)$ in $\RR^k$ is tight if $\sup_n\PP(\norm{X_n}>M)\to0$ as $M\to\infty$.
For deterministic $a_n>0$, we write $X_n=\bigO_{\PP}(a_n)$ if $X_n/a_n$ is tight and $X_n=\littleo_{\PP}(a_n)$ if $X_n/a_n\pto0$.
For dimensions that vary with $n$, we apply these definitions to the specified norms.
For $Y_n\ge0$, we write $Y_n=\bigTheta_{\PP}(a_n)$ if, for every $\epsilon>0$, there exist $0<c<C<\infty$ such that
\[
    \limsup_{n\to\infty}\PP\!\left(\frac{Y_n}{a_n}\notin[c,C]\right)<\epsilon.
\]
We call $Y_n$ order one when $Y_n=\bigTheta_{\PP}(1)$.

We use the following result to choose a common base learning rate in \cref{lem:attention-common-learning-rate}.
\begin{lemma}[{\citealp{mityagin2020zero}}]
    \label{lem:tools-analytic-zero-set}
    Let $U\subseteq\RR^m$ be connected and open, and let $g:U\to\RR$ be real analytic.
    If $g$ is not identically zero, then $\set{x\in U:g(x)=0}$ has Lebesgue measure zero.
\end{lemma}

\begin{lemma}[Portmanteau lemma {\citep[Lemma~2.2]{vandervaart1998}}]\label{lem:tools-portmanteau}
    If $X_n\dto X$ in $\RR^k$, then for every open set $G$ and closed set $F$ in $\RR^k$,
    \[
        \liminf_{n\to\infty}\PP(X_n\in G)\ge\PP(X\in G),\qquad
        \limsup_{n\to\infty}\PP(X_n\in F)\le\PP(X\in F).
    \]
\end{lemma}

\begin{lemma}[Continuous mapping theorem {\citep[Theorem~2.3]{vandervaart1998}}]\label{lem:tools-continuous-mapping}
    Let $X_n,X$ be random vectors in $\RR^k$.
    Suppose $g:\RR^k\to\RR^m$ is measurable and continuous at every point of a set $C\subseteq\RR^k$ with $\PP(X\in C)=1$.
    \begin{enumerate}[label=\upshape(\roman*)]
        \item If $X_n\dto X$, then $g(X_n)\dto g(X)$.
        \item If $X_n\pto X$, then $g(X_n)\pto g(X)$.
        \item If $X_n\asto X$, then $g(X_n)\asto g(X)$.
    \end{enumerate}
\end{lemma}

\begin{lemma}[Slutsky's theorem {\citep[Lemma~2.8]{vandervaart1998}}]\label{lem:tools-slutsky}
    Let $X_n,X$ be random vectors or variables, and suppose $X_n\dto X$ and $Y_n\pto c$ for a deterministic constant $c$.
    Then, whenever the expressions are defined,
    \begin{enumerate}[label=\upshape(\roman*)]
        \item $X_n+Y_n\dto X+c$;
        \item $Y_nX_n\dto cX$;
        \item $Y_n^{-1}X_n\dto c^{-1}X$, provided $c\ne0$.
    \end{enumerate}
    In the last two statements, $Y_n$ and $c$ are scalar.
\end{lemma}

The following facts are direct consequences of the probability-order definitions and \cref{lem:tools-portmanteau,lem:tools-continuous-mapping,lem:tools-slutsky}.

\begin{fact}\label{fac:tools-tightness}
    A weakly convergent sequence of finite-dimensional random vectors is tight.
    For any $r\ge1$, if each sequence $(X_n^{(j)})_n$, $j=1,\dots,r$, is tight, then so is the joint sequence $(X_n^{(1)},\dots,X_n^{(r)})_n$.
    If $X_n$ is tight and $g:\RR^k\to\RR^m$ is continuous, then $g(X_n)$ is tight.
\end{fact}

\begin{fact}\label{fac:tools-probability-orders}
    Let $a_n,b_n>0$ be deterministic.
    For scalar random variables,
    \[
        \begin{aligned}
            X_n=\bigO_{\PP}(a_n),\quad Y_n=\bigO_{\PP}(b_n)
            &\implies X_nY_n=\bigO_{\PP}(a_nb_n),\\
            X_n=\bigO_{\PP}(a_n),\quad Y_n=\littleo_{\PP}(b_n)
            &\implies X_nY_n=\littleo_{\PP}(a_nb_n).
        \end{aligned}
    \]
    For any $r\ge1$, if $X_n^{(j)}=\bigO_{\PP}(a_n)$ for $j=1,\dots,r$, then $\sum_{j=1}^rX_n^{(j)}=\bigO_{\PP}(a_n)$; the same implication holds with $\littleo_{\PP}$.
    These conclusions do not require independence.
\end{fact}

\begin{fact}\label{fac:tools-continuous-perturbations}
    Let $X_n$ be tight in $\RR^k$, let $R_n\pto0$ in $\RR^k$, and let $g:\RR^k\to\RR^m$ be continuous.
    Then
    \[
        g(X_n+R_n)-g(X_n)\pto0.
    \]
    If also $X_n\dto X$, then $g(X_n+R_n)\dto g(X)$.
\end{fact}

\begin{fact}\label{fac:tools-positive-limit}
    Let $Y_n\ge0$ and suppose $Y_n\dto Y$ with $\PP(0<Y<\infty)=1$.
    Then $Y_n=\bigTheta_{\PP}(1)$.
\end{fact}

\begin{fact}\label{fac:tools-diverging-scales}
    Let $a_n\to\infty$ be deterministic and suppose $X_n/a_n\dto X$ for finite-dimensional random vectors.
    If $\PP(\norm{X}>0)>0$, then $(X_n)$ is not tight.
\end{fact}

\subsection{Limits of normalized inner products}\label{app:normalized-inner-product-limits}

The Tensor Program Master Theorem gives the almost sure limits of normalized inner products of vectors obtained by repeated matrix multiplication.
For the attention logits in \cref{app:attention-classification-proofs}, we also need the joint fluctuations of these inner products about their limits.
We first recall two results for Gaussian random variables.

\begin{lemma}[Gaussian Poincar\'e inequality {\citep[Theorem~3.20]{boucheron2013concentration}}]
    \label{lem:tools-gaussian-poincare}
    Let $X=(X_1,\dots,X_m)$ have independent standard Gaussian coordinates, and let $f:\RR^m\to\RR$ be continuously differentiable.
    Then
    \[
        \Var(f(X))\le\EE\!\left[\norm*{\nabla f(X)}_2^2\right].
    \]
\end{lemma}

\begin{lemma}[Isserlis's theorem {\citep{isserlis1918formula}}]
    \label{lem:tools-isserlis}
    Let $\vx=(x_1,\dots,x_m)$ be a centered Gaussian random vector.
    If $m$ is odd then $\EE[x_1\cdots x_m]=0$.
    If $m=2r$ then
    \[
        \EE[x_1\cdots x_{2r}]
        =\sum_{\pi\in\fP_2(2r)}\prod_{\set{a,b}\in\pi}\EE[x_ax_b],
    \]
    where $\fP_2(2r)$ is the set of pairings of $\set{1,\dots,2r}$.
\end{lemma}

Let $\widehat{\mW}_{\Qrole,0},\widehat{\mW}_{\Krole,0},\widehat{\mW}_{\Vrole,0}$ be independent $n\times n$ matrices with iid $\fN(0,1/n)$ entries.
Independently, let the entries of $\widehat{\mW}_{\Urole,0}\in\RR^{n\times d_{\mathrm{in}}}$ and $\widetilde{\mW}_{\Rrole,0}\coloneqq n^{b_{\Rrole}}\mW_{\Rrole,0}\in\RR^{d_{\mathrm{out}}\times n}$ be iid standard Gaussians.
We start with the columns of $\widehat{\mW}_{\Urole,0}$ and $\widetilde{\mW}_{\Rrole,0}^\transpose$.
Each subsequent vector is obtained by multiplying an earlier vector by one of the three matrices or its transpose.
The dimensions $d_{\mathrm{in}},d_{\mathrm{out}}$ and the sequence of operations do not depend on $n$.
For each vector $\vw$, let $Z^{\vw}$ be the coordinate variable defined jointly with the others by \citet[Definition~G.3]{yang2021tensor4}.

\begin{theorem}[Tensor Program Master Theorem {\citep[Theorem~G.4]{yang2021tensor4}}]
    \label{thm:matrix-product-empirical-limits}
    Let $\vw^1,\dots,\vw^k$ be vectors from this construction.
    For any polynomial $p:\RR^k\to\RR$,
    \[
        \frac{1}{n}\sum_{\alpha=1}^n p(w^1_\alpha,\dots,w^k_\alpha)
        \asto \EE[p(Z^{\vw^1},\dots,Z^{\vw^k})].
    \]
    The convergence holds jointly for any finite collection of such averages.
\end{theorem}

\begin{proof}
    The construction is a \NetsorT program with the prescribed Gaussian initialization.
    Each multiplication by a transpose reuses the corresponding initial matrix.
    Applying \citet[Theorem~2.10]{yang2020tensor3} to each polynomial and intersecting the finitely many probability-one events gives the claim.
\end{proof}

Taking $p(x,y)=xy$ gives the limit of each normalized inner product.
When this limit is zero, multiplying the centered inner product by $\sqrt{n}$ can still give a nontrivial random limit.
We now compute these limits jointly.

\begin{theorem}[Joint limits of centered normalized inner products]
    \label{thm:centered-inner-product-limit}
    Fix $k$ pairs $(\vu^j,\vv^j)$ of vectors from the construction above and set
    \[
        \omega_{n,j}\coloneqq\frac{1}{n}(\vu^j)^\transpose\vv^j,\qquad
        \omega_j\coloneqq\EE[Z^{\vu^j}Z^{\vv^j}]
        \qquad(1\le j\le k).
    \]
    Write $\vomega_n=(\omega_{n,j})_{j=1}^k$ and $\vomega=(\omega_j)_{j=1}^k$.
    There exists a deterministic positive semidefinite matrix $\mSigma$, possibly singular, such that
    \begin{equation}\label{eqn:centered-inner-product-limit}
        \sqrt{n}(\vomega_n-\vomega)\dto\fN(0,\mSigma),\qquad
        \vomega_n-\vomega=\bigO_{\PP}(n^{-\frac{1}{2}}).
    \end{equation}
    For each $p>0$, the $p$th moments of the operator norms of the three initial matrices and of the coordinate sizes of all the vectors are bounded uniformly in $n$.
    We will use the following special cases.
    \begin{enumerate}[label=\upshape(\roman*)]
        \item\label{it1:thm:centered-inner-product-limit} If the two vectors start from distinct initial columns, or if either $\widehat{\mW}_{\Qrole,0}$ or $\widehat{\mW}_{\Krole,0}$ occurs an odd number of times in the pair, counting transposes, then $\EE[\omega_{n,j}]=\omega_j=0$.
        
        \item\label{it2:thm:centered-inner-product-limit} Let $\mP\coloneqq\widehat{\mW}_{\Qrole,0}^\transpose\widehat{\mW}_{\Krole,0}$ and let $\vw,\vw'$ use only $\widehat{\mW}_{\Vrole,0}$ and its transpose after initialization.
        Then
        \begin{equation}\label{eqn:value-qk-inner-product-bound}
            \frac{1}{n}\vw^\transpose\mP\vw'=\bigO_{\PP}(n^{-\frac{1}{2}}).
        \end{equation}
        Moreover, $\frac{1}{n}\vw^\transpose(\mB-a\mI_n)\vw'\asto0$, where
        \[
            a=\begin{cases}
                1,&\mB\in\set{\mP^\transpose\mP,\mP\mP^\transpose,
                    \widehat{\mW}_{\Qrole,0}^\transpose\widehat{\mW}_{\Qrole,0},\widehat{\mW}_{\Krole,0}^\transpose\widehat{\mW}_{\Krole,0}},\\
                0,&\mB\in\set{\mP^2,(\mP^\transpose)^2}.
            \end{cases}
        \]
        
        \item\label{it3:thm:centered-inner-product-limit} For each column $\widehat{\vrho}_0$ of $\widetilde{\mW}_{\Rrole,0}^\transpose$,
        $\frac{1}{n}\widehat{\vrho}_0^\transpose(\widehat{\mW}_{\Vrole,0}\widehat{\mW}_{\Vrole,0}^\transpose)^2\widehat{\vrho}_0\pto2$.
    \end{enumerate}
\end{theorem}

\begin{proof}
    Stack the initial columns in a vector $\vg_0\sim\fN(0,\mI_{dn})$, where $d=d_{\mathrm{in}}+d_{\mathrm{out}}$.
    Conditional on the three square matrices, each vector is a linear function of $\vg_0$.
    Write $\vu^j=\mA_j\vg_0$ and $\vv^j=\mB_j\vg_0$ and set
    \[
        \mF_j\coloneqq\frac{\mA_j^\transpose\mB_j+\mB_j^\transpose\mA_j}{2},
        \qquad \omega_{n,j}=\frac{1}{n}\vg_0^\transpose\mF_j\vg_0.
    \]
    Each block of $\mF_j$ is a finite linear combination of products of the initial matrices and their transposes.
    Writing $\fG$ for the three matrices, we have by \cref{lem:tools-isserlis}
    \[
        \EE[\omega_{n,j}\mid\fG]=\frac{1}{n}\Tr\mF_j,\qquad
        n\Cov(\omega_{n,i},\omega_{n,j}\mid\fG)
        =\frac{2}{n}\Tr(\mF_i\mF_j).
    \]
    We first show that both normalized traces differ from deterministic constants by $\bigO_{\PP}(n^{-1})$.

    For any of the three initial matrices $\widehat{\mW}_{\role,0}$, a $\frac{1}{4}$-net of the unit sphere with at most $9^n$ points gives, for $t>0$,
    \[
        \PP(\normop*{\widehat{\mW}_{\role,0}}>2t)\le 2\cdot9^{2n}\exp(-nt^2/2).
    \]
    Indeed, approximating both unit vectors by net points incurs an error of at most $\normop{\widehat{\mW}_{\role,0}}/2$.
    For each pair of net points $\vu,\vv$, we have $\vu^{\transpose}\widehat{\mW}_{\role,0}\vv\sim\fN(0,1/n)$.
    Integrating the tail above a sufficiently large constant gives uniform moment bounds for $\normop{\widehat{\mW}_{\role,0}}$.
    The same bounds for the coordinate sizes follow from H\"older's inequality and the Gaussian moments of the initial columns.
    Let $T_n=\frac{1}{n}\Tr(\mW_1\cdots\mW_r)$, where each factor is one of the three initial square matrices or its transpose.
    For independent centered Gaussian entries $X_i$ of variances $\sigma_i^2$, rescaling \cref{lem:tools-gaussian-poincare} gives
    \begin{equation}\label{eqn:gaussian-polynomial-variance-bound}
        \Var(F(X))\le\sum_i\sigma_i^2\EE[(\partial_i F(X))^2]
    \end{equation}
    for every polynomial $F$.
    Differentiating the $j$th factor of $T_n$ contributes a matrix of Frobenius norm at most $n^{-\frac{1}{2}}\prod_{i\ne j}\normop{\mW_i}$.
    Summing over the finitely many occurrences of each matrix and using $\sigma_i^2=1/n$ gives $\Var(T_n)=\bigO(n^{-2})$.
    For even $r$, \cref{lem:tools-isserlis} gives
    \[
        \EE T_n=\sum_{\pi}n^{N_\pi-1-r/2},
    \]
    where each pairing matches entries of the same matrix and $N_\pi$ counts the free indices after matching their row and column indices, reversed for transposed factors.
    All terms are nonnegative and $\EE|T_n|\le\EE\prod_i\normop{\mW_i}=\bigO(1)$.
    Thus every exponent is a nonpositive integer.
    For odd $r$ the expectation is zero.
    In either case $T_n$ equals a constant plus $\bigO_{\PP}(n^{-1})$.
    By linearity this estimate applies to the normalized traces of $\mF_j$ and $\mF_i\mF_j$.
    The moment bounds give uniform integrability of $\omega_{n,j}$, so \cref{thm:matrix-product-empirical-limits} identifies the first constant:
    \[
        \frac{1}{n}\Tr\mF_j=\omega_j+\bigO_{\PP}(n^{-1}),\qquad
        \frac{2}{n}\Tr(\mF_i\mF_j)=\Sigma_{ij}+\bigO_{\PP}(n^{-1}).
    \]

    Fix $\vt\in\RR^k$ and let $\lambda_1,\dots,\lambda_{dn}$ be the eigenvalues of $\mF=\sum_j t_j\mF_j$.
    Conditional on $\fG$, the characteristic function of $\sqrt{n}(\vomega_n-\EE[\vomega_n\mid\fG])$ at $\vt$ is
    \[
        \EE\!\left[\exp\!\left(\frac{\ii}{\sqrt{n}}
        (\vg_0^\transpose\mF\vg_0-\Tr\mF)\right)\,\middle|\,\fG\right]
        =\prod_{a=1}^{dn}e^{-\ii\lambda_a/\sqrt{n}}
        \left(1-\frac{2\ii\lambda_a}{\sqrt{n}}\right)^{-1/2}.
    \]
    Since $\max_a|\lambda_a|=\normop{\mF}=\bigO_{\PP}(1)$, the sum of the logarithms of the factors is
    \[
        -\frac{1}{n}\Tr(\mF^2)
        +\bigO_{\PP}(n^{-\frac{1}{2}})
        \pto -\frac{1}{2}\vt^\transpose\mSigma\vt.
    \]
    Indeed, the sum of the cubic remainders is bounded by a constant times $n^{-3/2}\sum_a|\lambda_a|^3$ whenever $2\normop{\mF}/\sqrt{n}\le1/2$.
    The conditional characteristic functions are bounded by one, so their expectations have the same limit.
    L\'evy's continuity theorem gives the joint Gaussian limit about the conditional means.
    Replacing them by $\vomega$ changes the scaled vector by $\bigO_{\PP}(n^{-\frac{1}{2}})$, proving \cref{eqn:centered-inner-product-limit} by \cref{lem:tools-slutsky,fac:tools-tightness}.

    Distinct initial columns are conditionally independent and centered given $\fG$.
    An odd number of occurrences of either Q or K makes the expectation zero by sign symmetry.
    This proves \cref{it1:thm:centered-inner-product-limit} and \cref{eqn:value-qk-inner-product-bound}.
    For \cref{it2:thm:centered-inner-product-limit}, condition on $\vw,\vw'$, which are independent of the initial Q/K matrices.
    By \cref{lem:tools-isserlis},
    \[
        \EE[\mP^\transpose\mP]=\EE[\mP\mP^\transpose]=\EE[\widehat{\mW}_{\role,0}^\transpose\widehat{\mW}_{\role,0}]=\mI_n
        \quad(\role\in\set{\Qrole,\Krole}),\qquad
        \EE[\mP^2]=\EE[(\mP^\transpose)^2]=\frac{\mI_n}{n}.
    \]
    The normalized inner products converge almost surely by \cref{thm:matrix-product-empirical-limits} and are uniformly integrable, so these expectations identify their limits.
    For \cref{it3:thm:centered-inner-product-limit}, denote the rows of $\widehat{\mW}_{\Vrole,0}$ by $\vg_i^\transpose$.
    Averaging first over $\widehat{\vrho}_0$ gives the expected normalized trace
    \[
        \frac{1}{n}\EE\Tr((\widehat{\mW}_{\Vrole,0}\widehat{\mW}_{\Vrole,0}^\transpose)^2)
        =\EE\norm*{\vg_1}_2^4+(n-1)\EE[(\vg_1^\transpose\vg_2)^2]
        =1+\frac{2}{n}+\frac{n-1}{n}\to2.
    \]
    The same convergence and moment bounds give \cref{it3:thm:centered-inner-product-limit}.
\end{proof}

\section{Proofs for \cref{sec:attention-classification}}
\label{app:attention-classification-proofs}

To derive the classification in \cref{sec:attention-classification}, we bound the prefeatures and logits for every training routine and construct routines that attain the relevant scales.
We then combine the five criteria to derive the \muAP family and prove the equivalence in \cref{thm:muap-parametrization}.

\begin{definition}[Training routine]\label{def:training-routine}
    A routine specifies a base learning rate $\eta>0$, a finite sequence of equally sized batches of bounded input/target pairs, and a loss continuously differentiable in the prediction.
    We use the same routine at every width and perform simultaneous SGD, evaluating all gradients before each update.
\end{definition}

We use the probability notation of \cref{app:tools-basics} and suppress evaluation inputs when clear.
We use the same finite set of bounded evaluation inputs at every width.
Initialization bounds hold on any such set, and training bounds hold on it at every step of every routine.
The training routine, step $t\ge1$, evaluation input and token or token pair may differ across requirements.
We call a feature fixed if its lifetime change converges to zero in probability for every such choice.

We measure width-$n$ vectors by $\normrms{\cdot}$, matrices with one width dimension by $\norm{\cdot}_n\coloneqq\normfro{\cdot}/\sqrt{n}$, and normalized square weight matrices by $\normop{\cdot}$.
For vectors and matrices whose dimensions are independent of $n$, we use ordinary norms.

Following \cref{def:weight-taxonomy}, we define the contributions of the Q and K updates to the attention logit $\mS_{t,i,j}$ by
\begin{equation}\label{eqn:attention-qk-contributions}
    \mC^{\Qrole}_{t,i,j}
    \coloneqq n^{-\gamma}\left((\Delta\mW_{\Qrole,t})\vh_{t,i}\right)^{\transpose}\vk_{t,j},
    \qquad
    \mC^{\Krole}_{t,i,j}
    \coloneqq n^{-\gamma}\vq_{t,i}^{\transpose}(\Delta\mW_{\Krole,t})\vh_{t,j}.
\end{equation}

\begin{desiderata}\label{des:attention-muap-requirements}
    For \cref{eqn:attention-model}, \cref{def:maximal-feature-learning-principle} requires:
    \begin{enumerate}[label=\upshape(\roman*)]
        \item \emph{Stability at initialization.} For every position $i$ and each $\vz\in\set{\vh,\vq,\vk,\vv}$, $\normrms{\vz_{0,i}}=\bigO_{\PP}(1)$.
        For all $i,j$, $\norm{\vf_{0,i}}=\bigO_{\PP}(1)$ and $|\mS_{0,i,j}|=\bigO_{\PP}(1)$.
        \item \emph{Stability during training.} For each $i$ with $\vxi_i\ne0$ and each $\vz\in\set{\vh,\vq,\vk,\vv}$,
        \[
            \frac{\normrms*{\Delta\vz_{t,i}}}{\normrms*{\vz_{0,i}}}=\bigO_{\PP}(1).
        \]
        For all $i,j$, $\norm{\vf_{t,i}}=\bigO_{\PP}(1)$ and $|\mS_{t,i,j}|=\bigO_{\PP}(1)$.
        \item \emph{Nontriviality.} For some training routine, step $t\ge1$, input $\vxi$, position $i$ and output coordinate $\alpha$, $(\Delta\vf_{t,i}(\vxi))_\alpha\not\pto0$.
        For some training routine, step $t\ge1$, input $\vxi$ and positions $i,j$, $\Delta\mS_{t,i,j}(\vxi)\not\pto0$.
        \item \emph{Feature learning.} For each $\vz\in\set{\vh,\vv}$, some training routine, step $t\ge1$, input $\vxi$ and position $i$ give $\normrms{\Delta\vz_{t,i}(\vxi)}=\bigTheta_{\PP}(1)$.
        \item \emph{Maximal update.} Each of the two readout terms $(\Delta\mW_{\Rrole,t})\vo_{t,i}$ and $\mW_{\Rrole,0}\Delta\vo_{t,i}$ can attain order one in ordinary norm.
        Each of $(\Delta\mW_{\Urole,t})\vxi_i$ and $(\Delta\mW_{\Vrole,t})\vh_{t,i}$ can attain order-one coordinate size.
        For each $\role\in\set{\Qrole,\Krole}$, some routine, step, input and token pair give $|\mC^{\role}_{t,i,j}|=\bigTheta_{\PP}(1)$.
    \end{enumerate}
\end{desiderata}
Since $(\Delta\mW_{\Urole,t})\vxi_i=\Delta\vh_{t,i}$, maximal updating of U is equivalent to learning in $\vh$.

\subsection{Stability at initialization}
\label{app:attention-initialization-stability}

Throughout this section, we consider attention multipliers $n^{-\gamma}$ with $\gamma\ge0$.
We first separate the dependence on width from the Gaussian initialization.
For each quantity $X$, we write $\scaling_X=n^{-\exponent_X}$ for its width factor.

\begin{definition}[Initialization exponents]\label{def:attention-initialization-exponents}
    We order the exponents as $(b_{\Urole},c_{\Urole},b_{\Qrole},c_{\Qrole},b_{\Krole},c_{\Krole},b_{\Vrole},c_{\Vrole},b_{\Rrole},c_{\Rrole},\gamma)$.
    For $(\role,\vz)\in\set{(\Qrole,\vq),(\Krole,\vk),(\Vrole,\vv)}$, define
    \[
        \begin{aligned}
            \exponent_{\vh_0}&=b_{\Urole},&
            \exponent_{\vz_0}&=b_{\Urole}+b_{\role}-\frac{1}{2},\\
            \exponent_{\mS_0}&=\gamma+\exponent_{\vq_0}+\exponent_{\vk_0}-\frac{1}{2},&
            \exponent_{\vf_0}&=b_{\Rrole}+\exponent_{\vv_0}-\frac{1}{2}.
        \end{aligned}
    \]
\end{definition}

Below, $(\role,\vz)$ denotes one of these three pairs.
We rescale the weight matrices as follows:
\[
    \begin{aligned}
        \widehat{\mW}_{\Urole} &\coloneqq \scaling_{\vh_0}^{-1} \mW_{\Urole},\\
        \widehat{\mW}_{\Qrole} &\coloneqq n^{\exponent_{\vq_0} - \exponent_{\vh_0}} \mW_{\Qrole},\\
        \widehat{\mW}_{\Krole} &\coloneqq n^{\exponent_{\vk_0} - \exponent_{\vh_0}} \mW_{\Krole},\\
        \widehat{\mW}_{\Vrole} &\coloneqq n^{\exponent_{\vv_0} - \exponent_{\vh_0}} \mW_{\Vrole},\\
        \widehat{\mW}_{\Rrole} &\coloneqq n^{\min(b_{\Rrole}, \exponent_{\vv_0} + c_{\Rrole})} \mW_{\Rrole}.
    \end{aligned}
\]
At initialization, $\widehat{\mW}_{\Urole,0}$ has independent standard Gaussian entries, and the three rescaled Q/K/V matrices have independent $\fN(0,1/n)$ entries.
For the readout, we have
\[
    \widehat{\mW}_{\Rrole,0}
    =n^{\min(b_{\Rrole},\exponent_{\vv_0}+c_{\Rrole})-b_{\Rrole}}
    \widetilde{\mW}_{\Rrole,0},
\]
where $\widetilde{\mW}_{\Rrole,0}$ has independent standard Gaussian entries.
The five initial matrices are mutually independent.
The original prefeatures are
\[
    \begin{aligned}
        \vh_i&=\scaling_{\vh_0}\widehat{\mW}_{\Urole}\vxi_i,\\
        \vq_i &= \scaling_{\vq_0} \widehat{\mW}_{\Qrole} \widehat{\mW}_{\Urole} \vxi_i,\\
        \vk_i &= \scaling_{\vk_0} \widehat{\mW}_{\Krole} \widehat{\mW}_{\Urole} \vxi_i,\\
        \vv_i &= \scaling_{\vv_0} \widehat{\mW}_{\Vrole} \widehat{\mW}_{\Urole} \vxi_i.
    \end{aligned}
\]
Let $\vy_i\coloneqq\sum_j\mA_{i,j}\vxi_j\in\RR^{d_{\mathrm{in}}}$.
The predictions and attention logits in \cref{eqn:attention-model} satisfy
\[
    \vf_i=\mD\vy_i,\qquad \mS_{i,j}=\vxi_i^\transpose\mZ\vxi_j,
\]
where the coefficient matrices $\mD\in\RR^{d_{\mathrm{out}}\times d_{\mathrm{in}}}$ and $\mZ\in\RR^{d_{\mathrm{in}}\times d_{\mathrm{in}}}$ are given by
\begin{equation}\label{eqn:attention-coefficient-matrices}
    \begin{aligned}
        \mD &= \mW_{\Rrole}\mW_{\Vrole}\mW_{\Urole}
        = n^{-\exponent_{\vv_0}-\min(b_{\Rrole},\exponent_{\vv_0}+c_{\Rrole})}\widehat{\mW}_{\Rrole}\widehat{\mW}_{\Vrole}\widehat{\mW}_{\Urole},\\
        \mZ &= n^{-\gamma}\mW_{\Urole}^\transpose\mW_{\Qrole}^\transpose\mW_{\Krole}\mW_{\Urole}
        = n^{-\frac{1}{2}-\exponent_{\mS_0}}\widehat{\mW}_{\Urole}^\transpose\widehat{\mW}_{\Qrole}^\transpose\widehat{\mW}_{\Krole}\widehat{\mW}_{\Urole}.
    \end{aligned}
\end{equation}

\begin{lemma}[Initialization scales]\label{lem:attention-initialization-scales}
    An attention parametrization is stable at initialization if and only if
    \begin{equation}\label{eqn:attention-initialization-region}
        \exponent_{\vh_0},\exponent_{\vq_0},\exponent_{\vk_0},\exponent_{\vv_0},\exponent_{\mS_0},\exponent_{\vf_0}\ge0.
    \end{equation}
    For each $i$ with $\vxi_i\ne0$ and each $\vz\in\set{\vh,\vq,\vk,\vv}$, $\scaling_{\vz_0}^{-1}\normrms{\vz_{0,i}}$ converges in probability to a positive constant.
    The scales of $\mZ_0$ and $\mD_0$ are $\scaling_{\mS_0}$ and $\scaling_{\vf_0}$, respectively.
\end{lemma}

\begin{proof}
    Applying the law of large numbers to the squared Gaussian coordinates gives the initial scale of $\vh$ and, conditional on $\vh$, those of $\vq$, $\vk$ and $\vv$.
    Conditional on $\widehat{\mW}_{\Urole,0},\widehat{\mW}_{\Qrole,0},\widehat{\mW}_{\Vrole,0}$, the arrays
    \[
        \frac{1}{\sqrt{n}}(\widehat{\mW}_{\Qrole,0}\widehat{\mW}_{\Urole,0})^\transpose\widehat{\mW}_{\Krole,0}\widehat{\mW}_{\Urole,0},\qquad
        \frac{1}{\sqrt{n}}\widetilde{\mW}_{\Rrole,0}\widehat{\mW}_{\Vrole,0}\widehat{\mW}_{\Urole,0}
    \]
    are independent centered Gaussians since they depend linearly on the independent matrices $\widehat{\mW}_{\Krole,0}$ and $\widetilde{\mW}_{\Rrole,0}$.
    Their conditional covariances are determined by the normalized Gram matrices of $\widehat{\mW}_{\Urole,0}$, $\widehat{\mW}_{\Qrole,0}\widehat{\mW}_{\Urole,0}$ and $\widehat{\mW}_{\Vrole,0}\widehat{\mW}_{\Urole,0}$, each of which converges to the identity by \cref{thm:matrix-product-empirical-limits}.
    Thus the two arrays converge jointly in distribution to independent arrays of iid standard Gaussians.

    These limits give the scales of $\mZ_0$ and $\mD_0$.
    Under the conditions in \cref{eqn:attention-initialization-region}, both coefficient matrices are tight.
    On any finite set of inputs, the attention logits and predictions are continuous functions of these two matrices and hence are tight by \cref{fac:tools-tightness}.

    By convexity of the attention weights, bounded initial values $\vv_{0,j}$ give bounded attention outputs $\vo_{0,i}$.
    Furthermore $\frac{1}{n}\widehat{\mW}_{\Urole,0}^\transpose \widehat{\mW}_{\Vrole,0}^\transpose \widehat{\mW}_{\Vrole,0} \widehat{\mW}_{\Urole,0} \pto \mI$.
    Thus, on any row satisfying the supplementary condition $\norm{\vy_{0,i}}= \bigTheta_{\PP}(1)$,
    \[
        \scaling_{\vv_0}^{-1}\normrms*{\vo_{0,i}} /\norm*{\vy_{0,i}}\ \pto 1
    \]
    in probability, even though $\vy_{0,i}$ is random, since the $d_{\mathrm{in}}\times d_{\mathrm{in}}$ Gram matrix converges in operator norm.
    Conditional on the other initial matrices, the readout is Gaussian.
    Taking any $\vxi_i\ne0$ gives the necessary inequalities for the prefeatures.
    For the bounds on attention logits and predictions, take $\vxi_1=\cdots=\vxi_s\ne0$, so that the attention-weighted input equals $\vxi_1$.
    If either inequality fails, the corresponding logit has a nondegenerate Gaussian limit after division by its diverging scale.
    The nonzero limits at diverging scales imply lack of tightness by \cref{fac:tools-diverging-scales}.
    These arguments prove \cref{eqn:attention-initialization-region}.
\end{proof}

\subsection{Stability during training}\label{app:attention-training-stability}

We first derive the simultaneous SGD updates and use them to bound the prefeatures and logits throughout each training routine.
To prove necessity, we use identical tokens to isolate the value and readout updates, then vary the tokens to test the changes in attention logits.

We use the following exponents for the contributions of the readout and V updates:
\begin{equation}\label{eqn:attention-value-readout-update-exponents}
    \begin{aligned}
        \exponent_{\mW_{\Rrole}} &=-1 + c_{\Rrole} + 2 \exponent_{\vv_0},\\
        \exponent_{\mW_{\Vrole}} &=-1 + c_{\Vrole} + 2 \exponent_{\vh_0} + \min(b_{\Rrole}, \exponent_{\vv_0} + c_{\Rrole}).
    \end{aligned}
\end{equation}
Under the first two inequalities in \cref{eqn:attention-value-readout-stability-conditions}, the exponent $\exponent_{\mD}$ in \cref{sec:attention-classification} can equivalently be written as
\begin{equation}\label{eqn:attention-prediction-coefficient-exponent}
    \begin{aligned}
        \exponent_{\mD} &=\min(\exponent_{\vf_0}, \exponent_{\mW_{\Rrole}}, - \frac{1}{2} + \exponent_{\vf_0} + \min(\exponent_{\mW_{\Vrole}} - \exponent_{\vv_0}, \exponent_{\vv_0} + c_{\Urole} - 2 \exponent_{\vh_0} + \min(b_{\Rrole}, \exponent_{\vv_0} + c_{\Rrole}))).
    \end{aligned}
\end{equation}
For $(\role,\vz)\in\set{(\Qrole,\vq),(\Krole,\vk)}$, the Q/K weight-update terms have exponent
\begin{equation}\label{eqn:attention-qk-update-exponents}
    \begin{aligned}
        \exponent_{\mW_{\role}} &=- \frac{1}{2} + \exponent_{\mD} + \exponent_{\mS_0} + c_{\role} - \exponent_{\vz_0} + 2 \exponent_{\vh_0}.
    \end{aligned}
\end{equation}

\begin{lemma}[Simultaneous SGD updates]\label{lem:attention-sgd-updates}
    Let $\vchi_i\in\RR^{d_{\mathrm{out}}}$ be the loss gradient at prediction $i$, including its batch weight.
    At step $t$, the gradients of the loss with respect to $\mD$ and $\mZ$ are $\mE_t\in\RR^{d_{\mathrm{out}}\times d_{\mathrm{in}}}$ and $\mF_t\in\RR^{d_{\mathrm{in}}\times d_{\mathrm{in}}}$, respectively, where
    \begin{equation}\label{eqn:attention-loss-coefficient-gradients}
        \mE_t\coloneqq\sum_i\vchi_i\vy_i^\transpose,\qquad
        \mF_t\coloneqq\sum_{i,j}\mA_{i,j}
        [\vchi_i^\transpose\mD(\vxi_j-\vy_i)]\,\vxi_i\vxi_j^\transpose.
    \end{equation}
    In particular, $\norm{\mF_t}\le K\norm{\mD}\max_i\norm{\vchi_i}$ for a constant $K$ depending only on the batch inputs and size.
    Writing $\mW_{\role}$ for $\mW_{\role,t}$ and $\mW_{\role}^{+}$ for $\mW_{\role,t+1}$, the exact simultaneous update is
    \begin{equation}\label{eqn:attention-weight-sgd}
        \begin{aligned}
            \mW_{\Rrole}^{+}
            &=\mW_{\Rrole}-\eta n^{-c_{\Rrole}}
            \mE_t(\mW_{\Vrole}\mW_{\Urole})^\transpose,\\
            \mW_{\Vrole}^{+}
            &=\mW_{\Vrole}-\eta n^{-c_{\Vrole}}
            \mW_{\Rrole}^\transpose\mE_t\mW_{\Urole}^\transpose,\\
            \mW_{\Qrole}^{+}
            &=\mW_{\Qrole}-\eta n^{-c_{\Qrole}-\gamma}
            \mW_{\Krole}\mW_{\Urole}\mF_t^\transpose
            \mW_{\Urole}^\transpose,\\
            \mW_{\Krole}^{+}
            &=\mW_{\Krole}-\eta n^{-c_{\Krole}-\gamma}
            \mW_{\Qrole}\mW_{\Urole}\mF_t
            \mW_{\Urole}^\transpose,\\
            \mW_{\Urole}^{+}
            &=\mW_{\Urole}-\eta n^{-c_{\Urole}}\left[
                \mW_{\Vrole}^\transpose\mW_{\Rrole}^\transpose\mE_t
                +n^{-\gamma}\left(
                \mW_{\Qrole}^\transpose\mW_{\Krole}\mW_{\Urole}\mF_t^\transpose
                +\mW_{\Krole}^\transpose\mW_{\Qrole}\mW_{\Urole}\mF_t\right)\right].
        \end{aligned}
    \end{equation}
    The normalized form of \cref{eqn:attention-weight-sgd} is
    \begin{equation}\label{eqn:attention-rescaled-weight-sgd}
        \begin{aligned}
            \widehat{\mW}_{\Rrole}^+ &= \widehat{\mW}_{\Rrole} - \eta n^{-1 + \exponent_{\vv_0} - \exponent_{\mW_{\Rrole}} + \min(b_{\Rrole}, \exponent_{\vv_0} + c_{\Rrole})} \mE_t (\widehat{\mW}_{\Vrole} \widehat{\mW}_{\Urole})^\transpose, \\
            \widehat{\mW}_{\Vrole}^+ &= \widehat{\mW}_{\Vrole} - \eta n^{\exponent_{\vv_0} - \exponent_{\mW_{\Vrole}}} \widehat{\mW}_{\Rrole}^\transpose \mE_t \widehat{\mW}_{\Urole}^\transpose \frac{1}{n}, \\
            \widehat{\mW}_{\Qrole}^+ &= \widehat{\mW}_{\Qrole} - \eta n^{- \frac{1}{2} - \exponent_{\mS_0} - c_{\Qrole} + 2 b_{\Qrole}}
            \widehat{\mW}_{\Krole} \widehat{\mW}_{\Urole}\mF_t^\transpose \widehat{\mW}_{\Urole}^\transpose \frac{1}{n}, \\
            \widehat{\mW}_{\Krole}^+ &= \widehat{\mW}_{\Krole} - \eta n^{- \frac{1}{2} - \exponent_{\mS_0} - c_{\Krole} + 2 b_{\Krole}}
            \widehat{\mW}_{\Qrole} \widehat{\mW}_{\Urole}\mF_t \widehat{\mW}_{\Urole}^\transpose \frac{1}{n}, \\
            \widehat{\mW}_{\Urole}^+ &= \widehat{\mW}_{\Urole} - \eta \set{\begin{aligned}
                &n^{- \exponent_{\vv_0} - c_{\Urole} - \min(b_{\Rrole}, \exponent_{\vv_0} + c_{\Rrole}) + 2 \exponent_{\vh_0}} \widehat{\mW}_{\Vrole}^\transpose \widehat{\mW}_{\Rrole}^\transpose \mE_t\\
                &+n^{- \frac{1}{2} - \exponent_{\mS_0} - c_{\Urole} + 2 \exponent_{\vh_0}} (\widehat{\mW}_{\Qrole}^\transpose \widehat{\mW}_{\Krole} \widehat{\mW}_{\Urole}\mF_t^\transpose + \widehat{\mW}_{\Krole}^\transpose \widehat{\mW}_{\Qrole} \widehat{\mW}_{\Urole}\mF_t)
            \end{aligned}}.
        \end{aligned}
    \end{equation}
\end{lemma}

\begin{proof}
    By \cref{eqn:attention-coefficient-matrices} and the softmax derivative $\partial\mA_{i,j}/\partial\mS_{i,l}=\mA_{i,j}(\delta_{j,l}-\mA_{i,l})$, we have
    \[
        \dif\fL_t
        =\Tr(\mE_t^\transpose\dif\mD)
        +\Tr(\mF_t^\transpose\dif\mZ).
    \]
    Differentiating the two products gives \cref{eqn:attention-weight-sgd}.
    Since $\mW_{\Urole}$ enters both the queries and the keys, differentiating $\mZ$ contributes two terms to its gradient.

    Rescaling the parameters gives the rate powers $n^{- c_{\Urole} + 2 \exponent_{\vh_0}}$ for $\widehat{\mW}_{\Urole}$, $n^{-1 - c_{\role} + 2 b_{\role}}$ for the projection matrices, and $n^{-1 - \exponent_{\mW_{\Rrole}}}$ for $\scaling_{\vv_0}\mW_{\Rrole}$.
    Expressing the last update in $\widehat{\mW}_{\Rrole}$ gives \cref{eqn:attention-rescaled-weight-sgd}.
\end{proof}

The change in each projection has two terms: one from its own weight update and one from the change in $\vh$.
Taking the smaller of their exponents for each projection gives the following exponents for the lifetime bounds:
\begin{equation}\label{eqn:attention-change-exponents}
    \begin{aligned}
        \exponent_{\vh}&=c_{\Urole}-\exponent_{\vh_0}
        +\min(\exponent_{\vf_0}+\frac{1}{2},\exponent_{\mW_{\Rrole}}+1,\exponent_{\mD}+\exponent_{\mS_0}+\frac{1}{2}),\\
        \exponent_{\vv}&=\min(\exponent_{\mW_{\Vrole}},\exponent_{\vv_0}+\exponent_{\vh}-\exponent_{\vh_0}),\\
        \exponent_{\vq}&=\min(\exponent_{\mW_{\Qrole}},\exponent_{\vq_0}+\exponent_{\vh}-\exponent_{\vh_0}),\\
        \exponent_{\vk}&=\min(\exponent_{\mW_{\Krole}},\exponent_{\vk_0}+\exponent_{\vh}-\exponent_{\vh_0}),\\
        \exponent_{\mS}&=\min\left(\begin{aligned}
            &\exponent_{\mS_0}+c_{\Urole}-2\exponent_{\vh_0}
            +\min(\exponent_{\vf_0}+\frac{1}{2},\exponent_{\mW_{\Rrole}}+1),\\
            &c_{\Urole}-2\exponent_{\vh_0}+\exponent_{\mD}+2\exponent_{\mS_0},\\
            &\exponent_{\mS_0}-\frac{1}{2}+\exponent_{\mW_{\Qrole}}-\exponent_{\vq_0},\\
            &\exponent_{\mS_0}-\frac{1}{2}+\exponent_{\mW_{\Krole}}-\exponent_{\vk_0}
        \end{aligned}\right),\\
        \exponent_{\vo}&=\min(\exponent_{\vv},\exponent_{\vv_0}+\exponent_{\mS}).
    \end{aligned}
\end{equation}

\begin{lemma}[Finite-time bounds and limits]\label{lem:attention-finite-time-bounds-and-limits}
    Under the conditions in \cref{eqn:attention-initialization-region}, suppose
    \begin{equation}\label{eqn:attention-value-readout-stability-conditions}
        \begin{aligned}
            c_{\Urole}-2\exponent_{\vh_0}+\min(\exponent_{\vf_0}+\frac{1}{2},\exponent_{\mW_{\Rrole}}+1)&\ge0,\\
            \exponent_{\mW_{\Vrole}}&\ge\exponent_{\vv_0},\\
            \exponent_{\mW_{\Rrole}}&\ge0,\\
            \exponent_{\vf_0}-\frac{1}{2}+\min\left(\begin{aligned}
                &\exponent_{\mW_{\Vrole}}-\exponent_{\vv_0},\\
                &c_{\Urole}-2\exponent_{\vh_0}+\min(\exponent_{\vf_0}+\frac{1}{2},\exponent_{\mW_{\Rrole}}+1)
            \end{aligned}\right)&\ge0.
        \end{aligned}
    \end{equation}
    \begin{equation}\label{eqn:attention-logit-stability-conditions}
        \begin{aligned}
            c_{\Urole}-2\exponent_{\vh_0}+\exponent_{\mD}+\exponent_{\mS_0}+\frac{1}{2}
            &\ge(\frac{1}{2}-\exponent_{\mS_0})_+,\\
            \exponent_{\mW_{\role}}-\exponent_{\vz_0}&\ge(\frac{1}{2}-\exponent_{\mS_0})_+
            \quad((\role,\vz)\in\set{(\Qrole,\vq),(\Krole,\vk)}).
        \end{aligned}
    \end{equation}
    Then the parametrization is stable during training.
    At each step of every routine, the following bounds hold in the norms of \cref{app:attention-classification-proofs}.
    The Q/K bounds apply to $\role\in\set{\Qrole,\Krole}$ and the feature bounds to each evaluation input and token $i$.
    \begin{equation}\label{eqn:attention-finite-time-bounds}
        \begin{aligned}
            \norm*{\Delta\widehat{\mW}_{\Urole,t}}_n
            &=\bigO_{\PP}(n^{\exponent_{\vh_0} - \exponent_{\vh}}),\\
            \normop*{\Delta\widehat{\mW}_{\Vrole,t}}
            &=\bigO_{\PP}(n^{\exponent_{\vv_0} - \exponent_{\mW_{\Vrole}}}),\\
            \normop*{\Delta\widehat{\mW}_{\role,t}}
            &=\bigO_{\PP}(n^{\exponent_{\vz_0} - \exponent_{\mW_{\role}}}),\\
            \norm*{\widehat{\mW}_{\Vrole,t}\widehat{\mW}_{\Urole,t}-\widehat{\mW}_{\Vrole,0}\widehat{\mW}_{\Urole,0}}_n
            &=\bigO_{\PP}(n^{\exponent_{\vv_0} - \exponent_{\vv}}),\\
            \norm*{\widehat{\mW}_{\role,t}\widehat{\mW}_{\Urole,t}-\widehat{\mW}_{\role,0}\widehat{\mW}_{\Urole,0}}_n
            &=\bigO_{\PP}(n^{- \min(\exponent_{\vh} - \exponent_{\vh_0}, \exponent_{\mW_{\role}} - \exponent_{\vz_0})}),\\
            \norm*{\Delta\mZ_t}+\norm*{\Delta\mA_t}
            &=\bigO_{\PP}(\scaling_{\mS}),\\
            \scaling_{\vv_0}^{-1}\normrms*{\Delta\vo_{t,i}}
            &=\bigO_{\PP}(n^{\exponent_{\vv_0} - \exponent_{\vo}}),\\
            \norm*{\mD_t}
            &=\bigO_{\PP}(\scaling_{\mD}),\\
            \norm*{\Delta\mW_{\Rrole,t}\vo_{t,i}}
            &=\bigO_{\PP}(\scaling_{\mW_{\Rrole}}).
        \end{aligned}
    \end{equation}
    For $\role\in\set{\Qrole,\Krole}$, the differences in attention logits $\mC_t^{\role}$ induced by cumulative weight updates and the attention-weight differences obtained by restoring that matrix to initialization at the current state are $\bigO_{\PP} (n^{\frac{1}{2} + \exponent_{\vz_0} - \exponent_{\mS_0} - \exponent_{\mW_{\role}}})$.
    A sufficient refined bound for the term from changes in the values through the initial readout is
    \begin{equation}\label{eqn:attention-initialized-readout-bound}
        \mW_{\Rrole,0}\Delta\vo_t
        = \bigO_{\PP} (n^{\exponent_{\vv_0} - \min(\exponent_{\mW_{\Vrole}} - \exponent_{\vv_0}, \exponent_{\vv_0} + c_{\Urole} - 2 \exponent_{\vh_0} + \min(b_{\Rrole}, \exponent_{\vv_0} + c_{\Rrole})) - 2 \exponent_{\vf_0} + \min(b_{\Rrole}, \exponent_{\vv_0} + c_{\Rrole})})+
        \bigO_{\PP} (n^{\exponent_{\vv_0} - \exponent_{\vf_0} - \exponent_{\vo}}).
    \end{equation}
    For any finite set of inputs, the attention logits, attention weights, outputs and normalized inner products of the rescaled vectors converge jointly in distribution across these inputs and all steps of the routine.
    A finite continuous recursion driven by the joint Gaussian limit in \cref{eqn:centered-inner-product-limit} specifies these limits.
\end{lemma}

\begin{proof}
    Fix a routine and a finite set of evaluation inputs.
    By \cref{eqn:attention-rescaled-weight-sgd}, each trained square matrix is its initial value plus a finite sum of rank-one updates.
    We expand every width vector as a linear combination of the vectors in \cref{app:normalized-inner-product-limits}.
    To see why this representation is preserved under multiplication by a trained matrix or its transpose, observe that
    \begin{equation}\label{eqn:attention-rank-one-actions}
        \begin{aligned}
            \left(\frac{\lambda}{n}\vz\vw^\transpose\right) \vy &= \lambda\vz\left(\frac{1}{n}\vw^\transpose\vy\right), \qquad
            \left(\frac{\lambda}{n}\vz\vw^\transpose\right)^\transpose \vy = \lambda\vw\left(\frac{1}{n}\vz^\transpose\vy\right).
        \end{aligned}
    \end{equation}
    Thus the computation is a finite coefficient recursion in the normalized inner products of these vectors, controlled by \cref{thm:centered-inner-product-limit}.
    By \cref{fac:tools-probability-orders}, a finite sum of tight coefficients times centered normalized inner products is $\bigO_{\PP}(n^{-\frac{1}{2}})$.
    The coefficients may depend on those same inner products.

    \proofparagraph{Readout.}
    Write
    \[
        m\coloneqq\min\set{\exponent_{\vf_0}+\frac{1}{2},1+\exponent_{\mW_{\Rrole}}}
        =\exponent_{\vv_0}+\min\set{b_{\Rrole},\exponent_{\vv_0}+c_{\Rrole}},\qquad
        u\coloneqq\min\set{c_{\Urole}-2\exponent_{\vh_0}+m,\exponent_{\mW_{\Vrole}}-\exponent_{\vv_0}}.
    \]
    In the expansions of $\widehat{\mW}_{\Rrole}^\transpose$ and of $\widehat{\mW}_{\Urole},\widehat{\mW}_{\Vrole}\widehat{\mW}_{\Urole}$, the coefficients of vectors originating from initial readout rows are respectively
    \[
        \bigO_{\PP}(\varepsilon_{\Rrole}),\qquad \bigO_{\PP}(\varepsilon_h),
        \qquad \varepsilon_{\Rrole}\coloneqq n^{m-\exponent_{\vf_0}-\frac{1}{2}},\quad
        \varepsilon_h\coloneqq n^{-u}\varepsilon_{\Rrole}.
    \]
    This holds initially since only $\widehat{\mW}_{\Rrole}^\transpose$ contains such vectors.
    The value contributions to the U and V updates carry factors $n^{-c_{\Urole}+2\exponent_{\vh_0}-m}$ and $n^{\exponent_{\vv_0}-\exponent_{\mW_{\Vrole}}}$, both at most $n^{-u}$.
    Conversely, the readout update copies $\widehat{\mW}_{\Vrole}\widehat{\mW}_{\Urole}$ with factor $n^{m-1-\exponent_{\mW_{\Rrole}}}\le1$.
    Since $u\ge0$ by \cref{eqn:attention-value-readout-stability-conditions}, these operations preserve the bounds.
    The updates from the attention logits combine existing vectors with bounded factors, and transposing a rank-one term merely exchanges its two vectors in \cref{eqn:attention-rank-one-actions}.

    Applying the initial readout to vectors originating from $\widehat{\mW}_{\Urole,0}$ gives centered normalized inner products of order $\bigO_{\PP}(n^{-\frac{1}{2}})$ by \cref{thm:centered-inner-product-limit}\cref{it1:thm:centered-inner-product-limit}.
    For vectors originating from the readout, we instead use the factor $\varepsilon_h$.
    Thus
    \begin{equation}\label{eqn:attention-initial-readout-contractions}
        n^{-\frac{1}{2}-\exponent_{\vf_0}}\widetilde{\mW}_{\Rrole,0}\widehat{\mW}_{\Vrole}\widehat{\mW}_{\Urole}
        =\bigO_{\PP}(\scaling_{\vf_0})+\bigO_{\PP}(n^{m-2\exponent_{\vf_0}-u}).
    \end{equation}
    Each readout update contributes $\bigO_{\PP}(\scaling_{\mW_{\Rrole}})$ by \cref{eqn:attention-rank-one-actions}.
    When $m=\exponent_{\vf_0}+\frac{1}{2}$, the second exponent in \cref{eqn:attention-initial-readout-contractions} is $\frac{1}{2}-\exponent_{\vf_0}-u$.
    Otherwise $\exponent_{\mW_{\Rrole}}=m-1<\exponent_{\vf_0}-\frac{1}{2}$, so the readout update dominates both terms.
    In either case \cref{eqn:attention-prediction-coefficient-exponent} gives
    \begin{equation}\label{eqn:attention-prediction-coefficient-exponent-identity}
        \exponent_{\mD}=\min\set{\exponent_{\vf_0},\exponent_{\mW_{\Rrole}},2\exponent_{\vf_0}+u-m}.
    \end{equation}
    This bounds $\mD_t$ and hence $\widetilde{\mF}_t=\scaling_{\mD}^{-1}\mF_t$.
    For $\widehat{\mW}_{\Vrole}\widehat{\mW}_{\Urole}\vy_t-\widehat{\mW}_{\Vrole,0}\widehat{\mW}_{\Urole,0}\vy_0$, the coefficients of vectors originating from $\widehat{\mW}_{\Urole,0}$ gain the factor $n^{\exponent_{\vv_0}-\exponent_{\vo}}$ from the changes in the values and attention weights.
    The readout coefficients retain their bound, giving \cref{eqn:attention-initialized-readout-bound}.

    \proofparagraph{Attention logits.}
    Consider the terms in $\widehat{\mW}_{\Urole}$ constructed using only $\widehat{\mW}_{\Vrole,0}$ and its transpose.
    Their scalar coefficients may depend on the whole computation.
    The remaining terms, containing an initial Q/K matrix or its transpose, have coefficients $\bigO_{\PP} (n^{- \frac{1}{2} - \exponent_{\mD} - \exponent_{\mS_0} - c_{\Urole} + 2 \exponent_{\vh_0}})$.
    In $\Delta\widehat{\mW}_{\role,t}$ the rank-one terms have coefficient $\bigO_{\PP} (n^{\exponent_{\vz_0} - \exponent_{\mW_{\role}}})$.
    To prove this coefficient bound, the value equations and the expansions of their transposed rank-one terms only use $\widehat{\mW}_{\Vrole,0}$ and its transpose unless a preceding $\widehat{\mW}_{\Urole}$ already contains a Q/K matrix factor; each new Q/K factor in $\widehat{\mW}_{\Urole}$ is introduced by the update from the attention logits with factor $n^{- \frac{1}{2} - \exponent_{\mD} - \exponent_{\mS_0} - c_{\Urole} + 2 \exponent_{\vh_0}}$.
    Induction preserves that factor.
    Thus in $\mZ = n^{\frac{1}{2} - \exponent_{\mS_0}} \frac{1}{n}(\widehat{\mW}_{\Qrole} \widehat{\mW}_{\Urole})^\transpose \widehat{\mW}_{\Krole} \widehat{\mW}_{\Urole}$ the part with initial Q/K and the terms in $\widehat{\mW}_{\Urole}$ using only $\widehat{\mW}_{\Vrole,0}$ and its transpose is a finite sum of centered contractions \cref{eqn:value-qk-inner-product-bound}.
    All other terms have at least one factor $n^{- \frac{1}{2} - \exponent_{\mD} - \exponent_{\mS_0} - c_{\Urole} + 2 \exponent_{\vh_0}}, n^{\exponent_{\vq_0} - \exponent_{\mW_{\Qrole}}}, n^{\exponent_{\vk_0} - \exponent_{\mW_{\Krole}}}$.
    The corresponding width factors are
    \begin{equation}\label{eqn:attention-logit-factors}
        \scaling_{\mS_0}, \quad
        n^{- \exponent_{\mD} - c_{\Urole} - 2 \exponent_{\mS_0} + 2 \exponent_{\vh_0}}, \quad n^{\frac{1}{2} + \exponent_{\vq_0} - \exponent_{\mS_0} - \exponent_{\mW_{\Qrole}}}, \quad
        n^{\frac{1}{2} + \exponent_{\vk_0} - \exponent_{\mS_0} - \exponent_{\mW_{\Krole}}},
    \end{equation}
    all bounded under \cref{eqn:attention-logit-stability-conditions}.
    When subtracting $\mZ_0$, the coefficient changes of the terms in $\widehat{\mW}_{\Urole}$ using only $\widehat{\mW}_{\Vrole,0}$ and its transpose have the additional factor $n^{- \exponent_{\vv_0} - c_{\Urole} - \min(b_{\Rrole}, \exponent_{\vv_0} + c_{\Rrole}) + 2 \exponent_{\vh_0}}$.
    This proves the bound on differences in attention logits in \cref{eqn:attention-finite-time-bounds}.
    Products of two or more correction factors only improve the bounds.
    The bounded derivative of softmax proves its upper bound.

    \proofparagraph{Induction on the training step.}
    By \cref{thm:centered-inner-product-limit}, with probability arbitrarily close to one, a single constant $M$ bounds the initial operator norms, the finitely many normalized inner products used above and their centered deviations multiplied by $\sqrt{n}$.
    On this event the bounds for $\mD,\mZ,\widetilde{\mF}$ give a deterministic bound on the predictions in terms of $M$ and the current coefficients.
    The continuous loss gradient is bounded on the resulting compact ball for each of the finitely many batches.
    Thus a nondecreasing function $\Psi$ bounds the next coefficients in terms of the current bound.
    Enlarging $M$ to cover the initial coefficients, we obtain the bound $\Psi^{\circ t}(M)$ at step $t$.
    In particular the Q/K and $\widehat{\mW}_{\Urole}$ update factors are precisely $n^{\exponent_{\vq_0} - \exponent_{\mW_{\Qrole}}}, n^{\exponent_{\vk_0} - \exponent_{\mW_{\Krole}}}, n^{- \frac{1}{2} - \exponent_{\mD} - \exponent_{\mS_0} - c_{\Urole} + 2 \exponent_{\vh_0}}$ after inserting $\widetilde{\mF}$.
    Summing the updates now proves all remaining vector/operator estimates in \cref{eqn:attention-finite-time-bounds}.
    Convex combinations give the estimate for $\vo$.
    Write $\delta\bullet_{t+1}\coloneqq\bullet_{t+1}-\bullet_t$ for a one-step change.
    The Q-update term in the coefficient matrix $\mZ$ for the step $t\to t+1$, with all other factors held at the old state, is
    \begin{equation}\label{eqn:attention-query-update-contribution}
        \begin{aligned}
            &n^{-\frac{1}{2}-\exponent_{\mS_0}}
            \widehat{\mW}_{\Urole,t}^\transpose(\delta\widehat{\mW}_{\Qrole,t+1})^\transpose
            \widehat{\mW}_{\Krole,t}\widehat{\mW}_{\Urole,t}\\
            &\quad=-\eta n^{\frac{1}{2} + \exponent_{\vq_0} - \exponent_{\mS_0} - \exponent_{\mW_{\Qrole}}}
            \left(\frac{1}{n}\widehat{\mW}_{\Urole}^\transpose \widehat{\mW}_{\Urole}\right) \widetilde{\mF}_t
            \left(\frac{1}{n}(\widehat{\mW}_{\Krole} \widehat{\mW}_{\Urole})^\transpose \widehat{\mW}_{\Krole} \widehat{\mW}_{\Urole}\right).
        \end{aligned}
    \end{equation}
    For the K update, exchange Q and K and reverse the order of the Gram factors around $\widetilde{\mF}_t$.
    To bound the cumulative difference in attention logits, put $\widehat{\vh}_{t,i}=\widehat{\mW}_{\Urole,t}\vxi_i$.
    Its exact normalized expression is
    \[
        \mC^{\Qrole}_{t,i,j}
        =n^{\frac{1}{2}-\exponent_{\mS_0}}\frac{1}{n}
        (\Delta\widehat{\mW}_{\Qrole,t}\widehat{\vh}_{t,i})^\transpose
        \widehat{\mW}_{\Krole,t}\widehat{\vh}_{t,j}.
    \]
    The bound follows by Cauchy--Schwarz from the operator norm estimate for $\Delta\widehat{\mW}_{\Qrole,t}$ in \cref{eqn:attention-finite-time-bounds} and the bounded coordinate sizes of $\widehat{\vh}_{t,i}$ and $\widehat{\mW}_{\Krole,t}\widehat{\vh}_{t,j}$.
    The same argument applies to K.
    The bounded softmax derivative gives the same upper bound for the difference between $\softmax(\mS_t)$ and $\softmax(\mS_t-\mC_t^{\role})$.
    For $\vxi_i\ne0$, the relative bound follows since $\normrms{\vz_{0,i}}/\scaling_{\vz_0}$ converges in probability to a positive constant by \cref{lem:attention-initialization-scales}.
    The nonnegative exponents before normalization then give the absolute hidden bounds.
    \cref{eqn:attention-initial-readout-contractions,eqn:attention-prediction-coefficient-exponent-identity,eqn:attention-logit-factors} bound the attention logits and predictions on every input sequence.

    The same estimates also give the supplementary attention-output and readout bounds.
    On a row with $\norm{\vy_{0,i}}=\bigTheta_{\PP}(1)$, the initialization Gram limit bounds $\normrms{\Delta\vo_t}/\normrms{\vo_0}$.
    In \cref{eqn:attention-initialized-readout-bound}, the first power of $n$ has nonpositive exponent when $b_{\Rrole}\le\exponent_{\vv_0}+c_{\Rrole}$ by \cref{eqn:attention-value-readout-stability-conditions}, and strictly negative exponent otherwise.
    The second exponent is nonpositive since $\exponent_{\vo}\ge\exponent_{\vv_0}$ and $\exponent_{\vf_0}\ge0$.
    Hence both readout contributions are $\bigO_{\PP}(1)$.

    It remains to identify the joint limit.
    In the finite recursion, each remaining factor $n^{-p}$ with $p\ge0$ converges to $\1_{\{p=0\}}$.
    By \cref{thm:centered-inner-product-limit,lem:tools-slutsky}, these factors, the normalized inner products and their scaled fluctuations converge jointly.
    The recursion is continuous in these quantities, so \cref{lem:tools-continuous-mapping,fac:tools-continuous-perturbations} gives the joint limits of the coefficients, attention logits and predictions.
\end{proof}

We next prove that the conditions in \cref{eqn:attention-value-readout-stability-conditions} are necessary.
For a sequence of identical tokens, the attention output is independent of the attention logits, so the first SGD step leaves Q and K unchanged.

\begin{lemma}[Necessary conditions from identical tokens]\label{lem:attention-value-readout-stability-necessity}
    Under \cref{eqn:attention-initialization-region}, stability during training implies \cref{eqn:attention-value-readout-stability-conditions}.
    Under these two sets of conditions, there is a sequence of identical tokens and a negative linear loss such that, after one SGD step, an entry $d_{1,n}$ of $\mD_1$ satisfies
    \begin{equation}\label{eqn:attention-normalized-coefficient-limit}
        \scaling_{\mD}^{-1}d_{1,n}\dto Z,\qquad \PP(Z=0)=0.
    \end{equation}
    Here $Z$ is a nonzero constant or a Gaussian with positive variance.
    The normalized U/V/R vectors in this step are independent of the initial Q/K matrices, have bounded coordinate sizes in probability and have deterministic limiting normalized inner products.
    The normalized input representation has a strictly positive limiting coordinate size.
\end{lemma}

\begin{proof}
    Fix unit coordinate vectors $\ve_{\mathrm{in}}\in\RR^{d_{\mathrm{in}}}$ and $\ve_{\mathrm{out}}\in\RR^{d_{\mathrm{out}}}$.
    We use the sequence $\vxi=(\ve_{\mathrm{in}},\dots,\ve_{\mathrm{in}})$ and the loss $\fL(\vf)=-\ve_{\mathrm{out}}^\transpose\vf_1$.
    Since each row of $\mA_t$ sums to one, \cref{eqn:attention-coefficient-matrices} gives
    \[
        f_t\coloneqq\ve_{\mathrm{out}}^\transpose\vf_{t,1}(\vxi)
        =\ve_{\mathrm{out}}^\transpose\mD_t\ve_{\mathrm{in}}\eqqcolon d_{t,n}.
    \]
    Write
    \[
        \begin{aligned}
            \widehat{\vh}_t&=\widehat{\mW}_{\Urole,t}\ve_{\mathrm{in}},&
            \vu_0&=\widehat{\vh}_0,\\
            \vrho_t&=\widehat{\mW}_{\Rrole,t}^\transpose\ve_{\mathrm{out}},&
            \widehat{\vrho}_0&=(\widetilde{\mW}_{\Rrole,0})^\transpose\ve_{\mathrm{out}}.
        \end{aligned}
    \]
    The input prefeature before normalization is $\scaling_{\vh_0}\widehat{\vh}_t$.
    Attention is uniform, and the loss gradient with respect to $\mS$ vanishes.
    The first simultaneous update is
    \begin{equation}\label{eqn:attention-equal-token-updates}
        \begin{aligned}
            \widehat{\vh}_1 &= \vu_0 + \eta n^{- \frac{1}{2} - \exponent_{\vf_0} - c_{\Urole} + 2 \exponent_{\vh_0}} \widehat{\mW}_{\Vrole,0}^\transpose \widehat{\vrho}_0,\\
            \widehat{\mW}_{\Vrole,1} &= \widehat{\mW}_{\Vrole,0} + \eta n^{- \frac{1}{2} - \exponent_{\vf_0} - c_{\Vrole} + 2 b_{\Vrole}} \frac{1}{n}\widehat{\vrho}_0 \vu_0^\transpose,\\
            \scaling_{\vv_0}\ve_{\mathrm{out}}^\transpose\mW_{\Rrole,1} &= n^{- \frac{1}{2} - \exponent_{\vf_0}}(\widehat{\vrho}_0)^\transpose
            +\eta n^{-1 - \exponent_{\mW_{\Rrole}}}(\widehat{\mW}_{\Vrole,0}\vu_0)^\transpose.
        \end{aligned}
    \end{equation}
    If $\frac{1}{2} + \exponent_{\vf_0} + c_{\Urole} - 2 \exponent_{\vh_0} < 0$, the ratio $\normrms{\Delta\vh_1}/\normrms{\vh_0}$ diverges in probability, contradicting stability.
    If $\frac{1}{2}+\exponent_{\vf_0}+c_{\Urole}-2\exponent_{\vh_0}\ge0$, then $\frac{1}{n}\vu_0^\transpose\widehat{\vh}_1\pto1$.
    If also $\frac{1}{2}+\exponent_{\vf_0}+c_{\Vrole}-2b_{\Vrole}<0$, the rank-one update in $\widehat{\mW}_{\Vrole,1}\widehat{\vh}_1$ violates the relative bound on $\vv$.
    Suppose both exponents are nonnegative.
    To test stability of the prediction, we expand the total change on the repeated-token sequence:
    \begin{equation}\label{eqn:attention-equal-token-output-change}
        \begin{aligned}
            \Delta f_1 = {}&\eta \scaling_{\mW_{\Rrole}} \frac{1}{n}(\widehat{\mW}_{\Vrole,0}\vu_0)^\transpose \widehat{\mW}_{\Vrole,1} \widehat{\vh}_1 \\
            &+\eta n^{- c_{\Urole} - 2 \exponent_{\vf_0} + 2 \exponent_{\vh_0}}
            \frac{1}{n}(\widehat{\vrho}_0)^\transpose \widehat{\mW}_{\Vrole,0} \widehat{\mW}_{\Vrole,0}^\transpose \widehat{\vrho}_0 \\
            &+\eta n^{- c_{\Vrole} - 2 \exponent_{\vf_0} + 2 b_{\Vrole}}\normrms*{\widehat{\vrho}_0}^2
            \frac{1}{n}\vu_0^\transpose \widehat{\vh}_1.
        \end{aligned}
    \end{equation}
    Each of the three displayed normalized coefficients tends to one in probability.
    For the first, expand
    \[
        \begin{aligned}
            \frac{1}{n}(\widehat{\mW}_{\Vrole,0}\vu_0)^\transpose \widehat{\mW}_{\Vrole,1} \widehat{\vh}_1 = {}&\normrms*{\widehat{\mW}_{\Vrole,0}\vu_0}^2\\
            &+\eta n^{- \frac{1}{2} - \exponent_{\vf_0} - c_{\Urole} + 2 \exponent_{\vh_0}} \frac{1}{n}(\widehat{\mW}_{\Vrole,0}\vu_0)^\transpose \widehat{\mW}_{\Vrole,0} \widehat{\mW}_{\Vrole,0}^\transpose \widehat{\vrho}_0 \\
            &+\eta n^{- \frac{1}{2} - \exponent_{\vf_0} - c_{\Vrole} + 2 b_{\Vrole}} \frac{1}{n}(\widehat{\mW}_{\Vrole,0}\vu_0)^\transpose \widehat{\vrho}_0
            \frac{1}{n}\vu_0^\transpose \widehat{\vh}_1.
        \end{aligned}
    \]
    Both normalized inner products between vectors from independent input and readout initialization are $\bigO_{\PP} (n^{-\frac{1}{2}})$, $\frac{1}{n}\vu_0^\transpose \widehat{\vh}_1 \pto 1$, and $\frac{1}{2} + \exponent_{\vf_0} + c_{\Urole} - 2 \exponent_{\vh_0}, \frac{1}{2} + \exponent_{\vf_0} + c_{\Vrole} - 2 b_{\Vrole} \ge 0$.
    The other two coefficient limits follow directly from \cref{thm:centered-inner-product-limit}.
    Normalizing by the largest of these three powers gives
    \begin{equation}\label{eqn:attention-equal-token-output-limit}
        n^{\min(\exponent_{\mW_{\Rrole}},\,c_{\Urole}-2\exponent_{\vh_0}+2\exponent_{\vf_0},\,c_{\Vrole}-2b_{\Vrole}+2\exponent_{\vf_0})}\Delta f_1
        \ \pto\eta N,\qquad N\in\set{1,2,3},
    \end{equation}
    where $N$ counts the terms attaining the minimum.
    Since $N\ge1$ and $f_0$ is tight, \cref{fac:tools-diverging-scales} rules out a negative minimum.
    Thus
    \[
        \exponent_{\mW_{\Rrole}}\ge0,\qquad
        2\exponent_{\vf_0}+\min\set{c_{\Urole}-2\exponent_{\vh_0},c_{\Vrole}-2b_{\Vrole}}\ge0.
    \]
    If $b_{\Rrole}\le\exponent_{\vv_0}+c_{\Rrole}$, then $\exponent_{\vv_0}+\min\set{b_{\Rrole},\exponent_{\vv_0}+c_{\Rrole}}=\exponent_{\vf_0}+\frac{1}{2}$.
    Substituting this equality and the two nonnegative first-step exponents into \cref{eqn:attention-value-readout-stability-conditions} proves all four inequalities in this case.
    To isolate the change through the initial readout, put
    \[
        m\coloneqq\min\set{\exponent_{\vf_0}+\frac{1}{2},1+\exponent_{\mW_{\Rrole}}},\qquad
        u_{\Urole}\coloneqq c_{\Urole}-2\exponent_{\vh_0}+m,\qquad
        u_{\Vrole}\coloneqq\exponent_{\mW_{\Vrole}}-\exponent_{\vv_0}.
    \]
    In this case $m=\exponent_{\vf_0}+\frac{1}{2}$, and the last two terms of \cref{eqn:attention-equal-token-output-change} sum to
    \begin{equation}\label{eqn:attention-equal-token-initialized-readout-action}
        \eta n^{\frac{1}{2}-\exponent_{\vf_0}}\left(
        n^{-u_{\Urole}}\normrms*{\widehat{\mW}_{\Vrole,0}^\transpose\widehat{\vrho}_0}^2
        +n^{-u_{\Vrole}}\normrms*{\widehat{\vrho}_0}^2
        \frac{1}{n}\vu_0^\transpose\widehat{\vh}_1\right).
    \end{equation}

    Now suppose $m=1+\exponent_{\mW_{\Rrole}}<\frac{1}{2}+\exponent_{\vf_0}$.
    The first readout update dominates the initialization, so we repeat the equal-token step.
    The leading term in $\delta\widehat{\vh}_2$ is
    \[
        \eta^2 n^{-u_{\Urole}}\widehat{\mW}_{\Vrole,1}^\transpose\widehat{\mW}_{\Vrole,0}\vu_0.
    \]
    Its vector factor has coordinate size bounded away from zero in probability, since $\frac{1}{n}(\widehat{\mW}_{\Vrole,1}\vu_0)^\transpose\widehat{\mW}_{\Vrole,0}\vu_0\pto1$ and $\normrms{\vu_0}\pto1$.
    The initial readout contributes a factor $n^{m-\frac{1}{2}-\exponent_{\vf_0}}\to0$ relative to this scale.
    Thus stability requires $u_{\Urole}\ge0$.
    For a sufficiently small $\eta>0$, the normalized inner product of $\widehat{\vh}_1$ and $\widehat{\vh}_2$ then has a positive limit.
    The second V update acting on $\widehat{\vh}_2$ has leading direction $\widehat{\mW}_{\Vrole,0}\vu_0$ with a coefficient of order $n^{-u_{\Vrole}}$, forcing $u_{\Vrole}\ge0$ as well.
    Since $m\ge1$, we also have $\exponent_{\vf_0}>\frac{1}{2}$, proving the last inequality in \cref{eqn:attention-value-readout-stability-conditions}.

    It remains to prove \cref{eqn:attention-normalized-coefficient-limit}.
    Under the value and readout conditions just established, we return to the first step on identical tokens and expand $d_{1,n}$ using \cref{eqn:attention-equal-token-updates}:
    \begin{equation}\label{eqn:attention-coefficient-expansion}
        \begin{aligned}
            d_{1,n}&=\scaling_{\vf_0} Z_n\\
            &+\eta \scaling_{\mW_{\Rrole}}(1 + \littleo_{\PP}(1))\\
            &+\eta n^{- c_{\Urole} - 2 \exponent_{\vf_0} + 2 \exponent_{\vh_0}}(1 + \littleo_{\PP}(1))\\
            &+\eta n^{- c_{\Vrole} - 2 \exponent_{\vf_0} + 2 b_{\Vrole}}(1 + \littleo_{\PP}(1)),
        \end{aligned}
    \end{equation}
    where $Z_n\coloneqq (\widehat{\vrho}_0)^\transpose\widehat{\mW}_{\Vrole,0}\vu_0/\sqrt{n}\dto\fN(0,1)$.
    The remainders here are relative to their indicated term or to the largest displayed scale.
    To check this, the mixed rank-value term uses $\frac{1}{n}\vu_0^\transpose \widehat{\mW}_{\Vrole,0}^\transpose \widehat{\vrho}_0 = \bigO_{\PP} (n^{-\frac{1}{2}})$; the new-readout contractions with first-step changes are also centered or contain this extra factor.
    As shown above, the first-step update exponents for U and V are both nonnegative.
    The largest scale in \cref{eqn:attention-coefficient-expansion} is $\scaling_{\mD}$, by \cref{eqn:attention-prediction-coefficient-exponent-identity}.
    If the random term survives it has variance one; otherwise at least one strictly positive constant survives.
    This proves \cref{eqn:attention-normalized-coefficient-limit}.
    Also $\normrms{\widehat{\vh}_1}^2 \pto 1 + \eta^2 \1_{\frac{1}{2} + \exponent_{\vf_0} + c_{\Urole} - 2 \exponent_{\vh_0}=0} > 0$.
    The equal-token update depends only on U, V and the readout, so the resulting state of these matrices is independent of the initial Q/K matrices.
\end{proof}

The first step gives a nonvanishing coefficient at scale $\scaling_{\mD}$ while preserving the independence of the initial Q/K matrices from the updated U, V and readout matrices.
We next use this coefficient to derive the necessary conditions for stability of the attention logits.
\begin{lemma}[Necessary conditions for bounded attention logits]\label{lem:attention-logit-stability-necessity}
    Under the conditions in \cref{eqn:attention-initialization-region,eqn:attention-value-readout-stability-conditions}, stability during training requires \cref{eqn:attention-logit-stability-conditions}.
\end{lemma}

\begin{proof}
    Starting from the first equal-token state in \cref{eqn:attention-equal-token-updates}, we use the sequence $(\ve_{\mathrm{in}},0,\dots,0)$ and the same negative linear loss, multiplied by a factor $\epsilon>0$.
    Write $\widehat{\vh}\coloneqq\widehat{\vh}_1$, $\mP\coloneqq\widehat{\mW}_{\Qrole,0}^\transpose \widehat{\mW}_{\Krole,0}$, $\mM\coloneqq\mP + \mP^\transpose$, and
    \[
        \begin{aligned}
            c_n &\coloneqq n^{\frac{1}{2} - \exponent_{\mS_0}} \frac{1}{n}\widehat{\vh}^\transpose \mP \widehat{\vh},\\
            \varphi(c) &\coloneqq \frac{e^{c}}{e^{c} + s - 1},\\
            \zeta_n &\coloneqq \epsilon \scaling_{\mD}^{-1} d_{1,n} \varphi'(c_n).
        \end{aligned}
    \]
    Since $\frac{1}{2} + \exponent_{\mS_0}\ge\frac{1}{2}$, joint convergence of the scaled inner products gives a finite joint limit $(c_n,\scaling_{\mD}^{-1} d_{1,n})\dto(c,Z)$.
    By \cref{lem:tools-continuous-mapping}, $\zeta_n\dto\zeta=\epsilon Z\varphi'(c)$, with $\PP(\zeta=0)=0$.
    At $\frac{1}{2} + \exponent_{\mS_0}=\frac{1}{2}$, the limiting attention logit $c$ can be random; the conclusion follows from $\varphi'(c)>0$ for every finite $c$ and $\PP(Z=0)=0$.

    We evaluate every gradient at this same first-step state.
    The resulting simultaneous updates are
    \begin{equation}\label{eqn:attention-logit-test-input-update}
        \begin{aligned}
            \widehat{\vh}_2 &= \vc_n + \eta n^{- \frac{1}{2} - \exponent_{\mD} - \exponent_{\mS_0} - c_{\Urole} + 2 \exponent_{\vh_0}} \zeta_n \mM \widehat{\vh},\\
            \vc_n &= \widehat{\vh} + \eta \epsilon n^{- \exponent_{\vv_0} - c_{\Urole} - \min(b_{\Rrole}, \exponent_{\vv_0} + c_{\Rrole}) + 2 \exponent_{\vh_0}} \varphi(c_n) \widehat{\mW}_{\Vrole,1}^\transpose \vrho_1,
        \end{aligned}
    \end{equation}
    \begin{equation}\label{eqn:attention-logit-test-qk-updates}
        \begin{aligned}
            \widehat{\mW}_{\Qrole,2} &= \widehat{\mW}_{\Qrole,0} + \eta n^{\exponent_{\vq_0} - \exponent_{\mW_{\Qrole}}} \frac{1}{n}\zeta_n(\widehat{\mW}_{\Krole,0} \widehat{\vh}) \widehat{\vh}^\transpose,\\
            \widehat{\mW}_{\Krole,2} &= \widehat{\mW}_{\Krole,0} + \eta n^{\exponent_{\vk_0} - \exponent_{\mW_{\Krole}}} \frac{1}{n}\zeta_n(\widehat{\mW}_{\Qrole,0} \widehat{\vh}) \widehat{\vh}^\transpose.
        \end{aligned}
    \end{equation}
    By \cref{lem:attention-value-readout-stability-necessity}, $\normrms{\widehat{\vh}}^2\pto H_\star$ for some deterministic $H_\star>0$.
    The value term $\vc_n$ has bounded coordinate size and $\normrms{\mM\widehat{\vh}}^2\pto2H_\star$.
    Applying the stability bound for $\vh$ to \cref{eqn:attention-logit-test-input-update} therefore gives
    \[
        \alpha\coloneqq\frac{1}{2}+\exponent_{\mD}+\exponent_{\mS_0}+c_{\Urole}-2\exponent_{\vh_0}\ge0.
    \]
    To bound the Q/K updates from below, we need a positive limit for the overlap of the old and new inputs:
    \[
        \frac{1}{n}\widehat{\vh}^\transpose\widehat{\vh}_2
        =\frac{1}{n}\widehat{\vh}^\transpose\vc_n
        +2\eta n^{-\alpha}\zeta_n\frac{1}{n}\widehat{\vh}^\transpose\mP\widehat{\vh}.
    \]
    The second term vanishes by \cref{eqn:value-qk-inner-product-bound}.
    The first differs from $\normrms{\widehat{\vh}}^2$ by $\eta\epsilon\varphi(c_n)n^{-1-c_{\Urole}+2\exponent_{\vh_0}}d_{1,n}$.
    With $m,u_{\Urole}$ as in the proof of \cref{lem:attention-value-readout-stability-necessity}, we have $\exponent_{\mD}\ge m-1$ by \cref{eqn:attention-prediction-coefficient-exponent}, so this difference vanishes when $u_{\Urole}>0$.
    If $u_{\Urole}=0$, the value conditions give $\exponent_{\vf_0}\ge\frac{1}{2}$ and $\exponent_{\mD}=m-1$.
    Hence $\alpha=\exponent_{\mS_0}-\frac{1}{2}\ge0$ and $c_n\pto0$.
    Since $m\le\exponent_{\vf_0}+\frac{1}{2}$, the initial Gaussian term in \cref{eqn:attention-coefficient-expansion} vanishes after rescaling, leaving a positive constant.
    In either case the overlap converges in probability to a deterministic $q_\star\ge H_\star>0$.
    If $\exponent_{\mW_{\Qrole}} - \exponent_{\vq_0} < 0$, the direct part $\eta n^{\exponent_{\vq_0} - \exponent_{\mW_{\Qrole}}} \zeta_n \widehat{\mW}_{\Krole,0} \widehat{\vh} \frac{1}{n}\widehat{\vh}^\transpose \widehat{\vh}_2$ of $\widehat{\mW}_{\Qrole,2} \widehat{\vh}_2 - \widehat{\mW}_{\Qrole,0} \vu_0$ diverges, whereas the inherited part is bounded.
    This violates the relative bound on $\vq$.
    The key argument is identical.
    We have therefore proved that all three exponents in the following minimum are nonnegative.
    It remains to control the attention logit itself when $0\le\exponent_{\mS_0}<\frac{1}{2}$.
    For this two-step routine set
    \[
        \exponent_{\mS_2}\coloneqq\exponent_{\mS_0}-\frac{1}{2}
        +\min\set{\alpha,\exponent_{\mW_{\Qrole}}-\exponent_{\vq_0},\exponent_{\mW_{\Krole}}-\exponent_{\vk_0}}.
    \]
    Suppose $\exponent_{\mS_2}<0$ and expand the scalar attention logit exactly:
    \begin{equation}\label{eqn:attention-logit-expansion-after-update}
        \begin{aligned}
            n^{\exponent_{\mS_0}-\frac{1}{2}}\mS_{2,1,1} = {}&\frac{1}{n}\widehat{\vh}_2^\transpose \mP \widehat{\vh}_2 \\
            &+\eta n^{\exponent_{\vq_0} - \exponent_{\mW_{\Qrole}}} \zeta_n \frac{1}{n}\widehat{\vh}^\transpose \widehat{\vh}_2
            \frac{1}{n}(\widehat{\mW}_{\Krole,0}\widehat{\vh})^\transpose \widehat{\mW}_{\Krole,0}\widehat{\vh}_2 \\
            &+\eta n^{\exponent_{\vk_0} - \exponent_{\mW_{\Krole}}} \zeta_n \frac{1}{n}\widehat{\vh}^\transpose \widehat{\vh}_2
            \frac{1}{n}(\widehat{\mW}_{\Qrole,0}\widehat{\vh}_2)^\transpose \widehat{\mW}_{\Qrole,0}\widehat{\vh} \\
            &+\eta^2 n^{\exponent_{\vk_0} + \exponent_{\vq_0} - \exponent_{\mW_{\Krole}} - \exponent_{\mW_{\Qrole}}} \zeta_n^2
            \left(\frac{1}{n}\widehat{\vh}^\transpose \widehat{\vh}_2\right)^2 \frac{1}{n}(\widehat{\mW}_{\Krole,0}\widehat{\vh})^\transpose \widehat{\mW}_{\Qrole,0}\widehat{\vh}.
        \end{aligned}
    \end{equation}
    Substituting \cref{eqn:attention-logit-test-input-update} into \cref{eqn:attention-logit-expansion-after-update}, we use the following inner products:
    \begin{equation}\label{eqn:attention-logit-contraction-limits}
        \begin{aligned}
            \frac{1}{n}\vc_n^\transpose\mP\mM\widehat{\vh}&\pto q_\star,&
            \frac{1}{n}(\mM\widehat{\vh})^\transpose\mP\vc_n&\pto q_\star,\\
            \frac{1}{n}(\widehat{\mW}_{\Krole,0}\widehat{\vh})^\transpose\widehat{\mW}_{\Krole,0}\vc_n&\pto q_\star,&
            \frac{1}{n}(\widehat{\mW}_{\Qrole,0}\vc_n)^\transpose\widehat{\mW}_{\Qrole,0}\widehat{\vh}&\pto q_\star,\\
            \frac{1}{n}\vc_n^\transpose\mP\vc_n&=\bigO_{\PP}(n^{-\frac{1}{2}}),&
            \frac{1}{n}(\mM\widehat{\vh})^\transpose\mP\mM\widehat{\vh}&=\bigO_{\PP}(n^{-\frac{1}{2}}),\\
            \frac{1}{n}(\widehat{\mW}_{\Krole,0}\widehat{\vh})^\transpose\widehat{\mW}_{\Krole,0}\mM\widehat{\vh}&=\bigO_{\PP}(n^{-\frac{1}{2}}),&
            \frac{1}{n}(\widehat{\mW}_{\Qrole,0}\mM\widehat{\vh})^\transpose\widehat{\mW}_{\Qrole,0}\widehat{\vh}&=\bigO_{\PP}(n^{-\frac{1}{2}}),\\
            \frac{1}{n}(\widehat{\mW}_{\Krole,0}\widehat{\vh})^\transpose\widehat{\mW}_{\Qrole,0}\widehat{\vh}&=\bigO_{\PP}(n^{-\frac{1}{2}}).
        \end{aligned}
    \end{equation}
    Expand $\vc_n$ and $\widehat{\vh}$ in vectors obtained from the initial columns using only $\widehat{\mW}_{\Vrole,0}$ and its transpose.
    The coefficients are tight.
    By \cref{thm:centered-inner-product-limit}\cref{it2:thm:centered-inner-product-limit}, the terms with $\mP\mP^\transpose$, $\mP^\transpose\mP$ or a Q/K Gram matrix have the same limit as the input overlap, whereas the terms with $\mP^2$ or $(\mP^\transpose)^2$ vanish.
    The remaining centered inner products contain an odd number of Q or K factors and are $\bigO_{\PP}(n^{-\frac{1}{2}})$ by \cref{it1:thm:centered-inner-product-limit} and \cref{fac:tools-probability-orders}.
    The normalized attention logit $n^{\exponent_{\mS_2}}\mS_{2,1,1}$ converges in distribution to
    \begin{equation}\label{eqn:attention-logit-limit-after-update}
        \begin{aligned}
            \zeta\{&2\eta q_\star\,\1_{c_{\Urole}-2\exponent_{\vh_0}+\exponent_{\mD}+2\exponent_{\mS_0}=\exponent_{\mS_2}}\\
            &+\eta q_\star^2\1_{\exponent_{\mW_{\Qrole}}-\exponent_{\vq_0}+\exponent_{\mS_0}-\frac{1}{2}=\exponent_{\mS_2}}\\
            &+\eta q_\star^2\1_{\exponent_{\mW_{\Krole}}-\exponent_{\vk_0}+\exponent_{\mS_0}-\frac{1}{2}=\exponent_{\mS_2}}\}.
        \end{aligned}
    \end{equation}
    The factor in braces is strictly positive: at least one indicator equals one, the common learning rate is positive, and $q_\star>0$.
    Since $\PP(\zeta=0)=0$, the displayed limit is nonzero almost surely, including when several exponents tie.

    All omitted centered terms after rescaling are $\bigO_{\PP}(n^{\exponent_{\mS_2}-\exponent_{\mS_0}})=\littleo_{\PP}(1)$, since $\exponent_{\mS_2}<0\le\exponent_{\mS_0}$.
    The random coefficients in $\vc_n$ remain tight and multiply the same finite collection of normalized inner products, as controlled by \cref{fac:tools-probability-orders}.
    The nonzero limit with $\exponent_{\mS_2}<0$ makes the attention logit non-tight by \cref{fac:tools-diverging-scales}.
    Excluding this case, together with the previously proved nonnegative relative update exponents, gives \cref{eqn:attention-logit-stability-conditions}.
\end{proof}

\begin{proposition}[Stability during training]\label{pro:attention-training-stability}
    Under \cref{eqn:attention-initialization-region}, the parametrization is stable during training if and only if \cref{eqn:attention-value-readout-stability-conditions,eqn:attention-logit-stability-conditions} hold, equivalently:
    \begin{equation}\label{eqn:attention-training-region}
        \begin{aligned}
            &\exponent_{\vv_0} + c_{\Urole} - 2 \exponent_{\vh_0} + \min(b_{\Rrole}, \exponent_{\vv_0} + c_{\Rrole}),\exponent_{\mW_{\Vrole}} - \exponent_{\vv_0}\ge0,\ 1 + \exponent_{\mW_{\Rrole}}\ge1,\\
            &\frac{1}{2} + \exponent_{\vf_0} + \min(\exponent_{\mW_{\Vrole}} - \exponent_{\vv_0}, \exponent_{\vv_0} + c_{\Urole} - 2 \exponent_{\vh_0} + \min(b_{\Rrole}, \exponent_{\vv_0} + c_{\Rrole}))\ge1,\\
            &\frac{1}{2} + \exponent_{\mD} + \exponent_{\mS_0} + c_{\Urole} - 2 \exponent_{\vh_0},\exponent_{\mW_{\Qrole}} - \exponent_{\vq_0},\exponent_{\mW_{\Krole}} - \exponent_{\vk_0}\ge\max(0, \frac{1}{2} - \exponent_{\mS_0})
        \end{aligned}
    \end{equation}
\end{proposition}

\begin{proof}
    Sufficiency follows from \cref{lem:attention-finite-time-bounds-and-limits}.
    For necessity, equal tokens give the value and readout conditions by \cref{lem:attention-value-readout-stability-necessity}: the leading terms in the total prediction change have the same sign by \cref{eqn:attention-equal-token-output-limit}.
    Starting from this state, \cref{lem:attention-logit-stability-necessity} uses $(\ve_{\mathrm{in}},0,\dots,0)$ to obtain the U, Q and K constraints.
\end{proof}

\subsection{Dynamics of stable parametrizations}
\label{app:attention-stable-dynamics}

For stable parametrizations, we now determine when the bounds in \cref{lem:attention-finite-time-bounds-and-limits} allow order-one changes in features, their inner products and logits.
We distinguish changes inherited from the input to each matrix from those due to its own update.

\begin{definition}[Feature kernel evolution]\label{def:attention-feature-kernel}
    For $\vz\in\set{\vh,\vq,\vk,\vv,\vo}$, the \emph{feature kernel} and its \emph{diagonal} are\footnote{
        Unlike the MLP kernel in \citet[Definition~N.10]{yang2021tensor4}, our kernel also depends on the token positions $i$ and $j$.
    }
    \[
        K_t^{\vz}(\vxi,i;\vxi',j)\coloneqq
        \frac{1}{n}\vz_{t,i}(\vxi)^\transpose\vz_{t,j}(\vxi'),
        \qquad
        K_t^{\vz}(\vxi,i;\vxi,i)=\normrms*{\vz_{t,i}(\vxi)}^2.
    \]
    The kernel \emph{evolves} if $\Delta K_t^{\vz}(\vxi,i;\vxi',j)\not\pto0$ for some training routine, step $t\ge1$ and pairs $(\vxi,i)$ and $(\vxi',j)$.
    Dividing $\vz$ by $\scaling_{\vz_0}$ divides its kernel by $\scaling_{\vz_0}^2$; for $\vo$ we use $\scaling_{\vv_0}$.
\end{definition}

For $\vz=\mW_{\role}\vh$ with $\role\in\set{\Qrole,\Krole,\Vrole}$, we separate the weight update from the change in its input:
\[
    \Delta\vz_t=(\Delta\mW_{\role,t})\vh_t+\mW_{\role,0}\Delta\vh_t.
\]
For Q and K, we also measure changes relative to $\scaling_{\vz_0}$.
For either matrix, the first term contributes $\mC_t^{\role}$ to the attention logits (\cref{eqn:attention-qk-contributions}).
Restoring only that matrix to initialization gives the attention-weight difference $\softmax(\mS_t)-\softmax(\mS_t-\mC_t^{\role})$, with rowwise softmax.

\begin{lemma}[A common base learning rate]\label{lem:attention-common-learning-rate}
    For the one- and two-step routines below, let $g(\eta,Z)$ be a limiting squared norm, kernel change or scalar update contribution, where $Z$ is the joint Gaussian limit in \cref{eqn:centered-inner-product-limit}.
    If $g$ is real analytic and not identically zero on $(0,\infty)$ times the linear support of $Z$, then $\PP(g(\eta,Z)\ne0)=1$ for almost every $\eta>0$.
    For any finite collection of such functions, the conclusion holds simultaneously for almost every $\eta>0$.
\end{lemma}

\begin{proof}
    By \cref{lem:tools-analytic-zero-set}, the zero set of $g$ has Lebesgue measure zero on $(0,\infty)$ times the linear support of $Z$.
    Since $Z$ has a density on its support, Fubini's theorem gives the claim, also for a finite union of such zero sets.
\end{proof}

For the linear losses below, the limiting recursions are analytic in $\eta$ and $Z$ since they use only polynomials, exponentials and division by positive softmax denominators.
A nonzero Taylor coefficient at $\eta=0$ thus suffices to establish the required $\bigTheta_{\PP}(1)$ bound by \cref{lem:attention-common-learning-rate,fac:tools-positive-limit}.

\begin{proposition}[Prefeatures, attention logits and weight updates]
    \label{pro:attention-representation-contributions}
    Suppose the parametrization is stable.
    For the change propagated from $\vh$ in role $\role\in\set{\Qrole,\Krole,\Vrole}$, we use $\mW_{\role,0}\Delta\vh_t$, multiplied by $\scaling_{\vz_0}^{-1}$ when normalized.
    \begin{enumerate}[label=\upshape(\roman*)]
        \item Order-one changes in $\vh,\vv,\vo$ are possible precisely when $\exponent_{\vh}=0$, $\exponent_{\vv}=0$, and $\exponent_{\vo}=0$, respectively.
        \item For $(\role,\vz)\in\set{(\Qrole,\vq),(\Krole,\vk)}$, an order-one normalized change is possible if and only if $\exponent_{\vz}=\exponent_{\vz_0}$; an order-one change before normalization is possible if and only if $\exponent_{\vz}=0$.
        \item Attention logits and attention weights admit order-one changes from initialization if and only if $\exponent_{\mS}=0$.
        Each Q/K matrix is updated maximally as measured at the attention logits if and only if $\exponent_{\mS_0}-\frac{1}{2}+\exponent_{\mW_{\role}}-\exponent_{\vz_0}=0$.
        The same condition determines whether the corresponding attention-weight difference can be of order one.
        \item For Q/K/V, an order-one normalized change propagated from $\vh$ is possible if and only if $\exponent_{\vh}=\exponent_{\vh_0}$.
        An order-one propagated change before normalization additionally requires $\exponent_{\vz_0}=0$.
        The matrix's own update term before normalization can be of order one if and only if $\exponent_{\mW_{\role}}=0$.
    \end{enumerate}
    For $\vh,\vv,\vo$ and the original and normalized queries and keys, the feature kernel evolves if and only if the feature can change by order one (\cref{def:attention-feature-kernel}).
    If a condition fails, the corresponding change converges to zero in probability at every step of every training routine and for every choice of evaluation inputs.
\end{proposition}

\begin{proof}
    We first simplify the exponents in \cref{eqn:attention-change-exponents} and determine when the bounds force the changes to vanish.
    As in the proof of \cref{lem:attention-value-readout-stability-necessity}, write
    \[
        m\coloneqq\min\set{\exponent_{\vf_0}+\frac{1}{2},\exponent_{\mW_{\Rrole}}+1},\qquad
        u_{\Urole}\coloneqq c_{\Urole}-2\exponent_{\vh_0}+m,\qquad
        u_{\Vrole}\coloneqq\exponent_{\mW_{\Vrole}}-\exponent_{\vv_0}.
    \]
    Both $u_{\Urole}$ and $u_{\Vrole}$ are nonnegative by \cref{eqn:attention-value-readout-stability-conditions}.
    Substituting in \cref{eqn:attention-prediction-coefficient-exponent} gives
    \begin{equation}\label{eqn:attention-update-exponent-inequalities}
        \exponent_{\mD}\ge m-1,\qquad
        \alpha\coloneqq c_{\Urole}-2\exponent_{\vh_0}+\exponent_{\mD}+\exponent_{\mS_0}+\frac{1}{2}
        \ge u_{\Urole}+\exponent_{\mS_0}-\frac{1}{2}.
    \end{equation}
    The exponent of the relative change in $\vh$ is $\min\set{u_{\Urole},\alpha}$.
    If $u_{\Urole}=0$, then $\exponent_{\vf_0}\ge\frac{1}{2}$ and \cref{eqn:attention-prediction-coefficient-exponent} gives $\exponent_{\mD}=m-1$.
    Hence $\alpha=\exponent_{\mS_0}-\frac{1}{2}\ge0$.
    Conversely, $\alpha=0$ forces $\exponent_{\mS_0}\ge\frac{1}{2}$ by \cref{eqn:attention-logit-stability-conditions}, so the bound on $\alpha$ gives $u_{\Urole}=0$.
    Thus
    \[
        \exponent_{\vh}=\exponent_{\vh_0}\iff u_{\Urole}=0,\qquad
        \exponent_{\vv}=\exponent_{\vv_0}\iff\min\set{u_{\Urole},u_{\Vrole}}=0.
    \]
    In particular, $\exponent_{\mS_0}+u_{\Urole}>0$: when $u_{\Urole}=0$ we just proved $\exponent_{\mS_0}\ge\frac{1}{2}$.
    Removing this strictly positive term from the test for $\exponent_{\mS}=0$ in \cref{eqn:attention-change-exponents} gives
    \[
        \exponent_{\mS}=0
        \iff \exponent_{\mD}+2\exponent_{\mS_0}
        +\min_{\role\in\set{\Urole,\Qrole,\Krole}}(c_{\role}-2b_{\role})=0.
    \]
    By \cref{eqn:attention-finite-time-bounds,eqn:attention-initialized-readout-bound}, each change in \cref{pro:attention-representation-contributions} vanishes in probability when its condition fails.
    This includes changes propagated from $\vh$ and contributions from the weight updates themselves.
    Let $\vz_t$ and $\vw_t$ denote the same feature evaluated at $(\vxi,i)$ and $(\vxi',j)$, respectively.
    Expanding $\Delta K_t^{\vz}(\vxi,i;\vxi',j)$ gives
    \begin{equation}\label{eqn:attention-kernel-change-decomposition}
        \begin{aligned}
            \Delta K_t^{\vz}(\vxi,i;\vxi',j)
            ={}&\frac{1}{n}(\Delta\vz_t)^\transpose\vw_0
            +\frac{1}{n}\vz_0^\transpose(\Delta\vw_t)\\
            &+\frac{1}{n}(\Delta\vz_t)^\transpose(\Delta\vw_t).
        \end{aligned}
    \end{equation}
    Since the initial coordinate sizes are bounded in probability, Cauchy--Schwarz gives $\Delta K_t^{\vz}(\vxi,i;\vxi',j)\pto0$ whenever $\normrms{\Delta\vz_t}\pto0$ and $\normrms{\Delta\vw_t}\pto0$.
    The same argument applies to the normalized queries and keys.

    \proofparagraph{Identical tokens.}
    We use the input and loss of \cref{lem:attention-value-readout-stability-necessity}.
    Since the Q/K gradients vanish, the queries and keys can change only through $\vh$.
    Put $a=\1_{\{u_{\Urole}=0\}}$ and $b=\1_{\{u_{\Vrole}=0\}}$.
    When $m=\exponent_{\vf_0}+\frac{1}{2}$, the change in $\widehat{\vh}$ equals $\eta a\widehat{\mW}_{\Vrole,0}^\transpose\widehat{\vrho}_0$ up to a term of vanishing coordinate size.
    The change in the kernel diagonal of $\widehat{\vh}$ converges to $\eta^2 a$.
    To compute the limiting squared norm and normalized inner product with the initial value $\widehat{\mW}_{\Vrole,0}\vu_0$, we may replace the normalized value change by $\eta(a\widehat{\mW}_{\Vrole,0}\widehat{\mW}_{\Vrole,0}^\transpose+b\mI)\widehat{\vrho}_0$.
    The inner product vanishes in the limit, so the squared RMS norm of the change and the change in the kernel diagonal both converge to
    \[
        \eta^2(2a+b+2ab).
    \]
    Thus the simultaneous U and V updates cannot cancel when $a+b>0$.
    The V-update term itself has limiting norm $\eta$ when $b=1$, since its current-input factor $\frac{1}{n}\vu_0^\transpose\widehat{\vh}_1\pto1$.

    When $m=1+\exponent_{\mW_{\Rrole}}<\frac{1}{2}+\exponent_{\vf_0}$, the first step generates the normalized readout $\eta\widehat{\mW}_{\Vrole,0}\vu_0$, while its hidden changes vanish in the width limit.
    The second-step direction for $\widehat{\vh}$ is $\eta^2 a\widehat{\mW}_{\Vrole,0}^\transpose\widehat{\mW}_{\Vrole,0}\vu_0$.
    The change in the kernel diagonal of $\widehat{\vh}$ has leading term $2a\eta^2$ as $\eta\to0$.
    The normalized value change has leading term $\eta^2(a\widehat{\mW}_{\Vrole,0}\widehat{\mW}_{\Vrole,0}^\transpose+b\mI)\widehat{\mW}_{\Vrole,0}\vu_0$, so the corresponding kernel diagonal changes by $(4a+2b)\eta^2+\bigO(\eta^4)$.
    Its V-update term has nonzero leading norm of order $\eta^2$ when $b=1$.
    These moment expansions follow from \cref{thm:centered-inner-product-limit,eqn:attention-rescaled-weight-sgd}.
    For sufficiently small $\eta>0$, each nonzero leading term gives a nonvanishing change in both the feature and its kernel diagonal.
    The independent initial Q/K projections preserve the limiting Gram matrices of $\widehat{\vh}$, giving the corresponding changes in normalized queries, keys and their kernels when $u_{\Urole}=0$.
    On identical tokens $\vo_{t,i}=\vv_{t,i}$, so the same calculation applies to the attention output.

    \proofparagraph{Changes in attention logits.}
    After the first step on identical tokens, we take the step in \cref{eqn:attention-logit-test-input-update,eqn:attention-logit-test-qk-updates}.
    Let $H_\star>0$ and $q_\star>0$ be the limiting squared coordinate size and input overlap from the proof of \cref{lem:attention-logit-stability-necessity}.
    Since the first step leaves Q/K unchanged, $\Delta\widehat{\mW}_{\role,2}=\delta\widehat{\mW}_{\role,2}$.
    We evaluate these cumulative updates on $\widehat{\vh}_2$ with the other matrix at step $2$.
    For Q, the exact attention logit difference is the second term plus the mixed last term on the right of \cref{eqn:attention-logit-expansion-after-update}, with the displayed normalization undone; for K it is the third term plus that mixed term.
    The contractions in \cref{eqn:attention-logit-contraction-limits} therefore give
    \[
        n^{\exponent_{\mS_0}-\frac{1}{2}+\exponent_{\mW_{\role}}-\exponent_{\vz_0}}
        \mC^{\role}_{2,1,1}\dto\eta\zeta q_\star^2,
        \qquad (\role,\vz)\in\set{(\Qrole,\vq),(\Krole,\vk)}.
    \]
    The normalized inner product of the two inputs converges to $q_\star>0$, as does the corresponding inner product after applying the same initial projection to both inputs.
    The mixed Q/K term vanishes because it is the product of a centered normalized inner product of order $\bigO_{\PP}(n^{-1/2})$ and a factor bounded in probability.
    The same bounds show that the change in the input due to the loss gradient with respect to $\mS$ contributes a vanishing term to the projected inner product.
    Since $\PP(\zeta=0)=0$, the cumulative weight update induces an order-one attention logit difference exactly at $-\frac{1}{2}+\exponent_{\mS_0}+\exponent_{\mW_{\role}}-\exponent_{\vz_0}=0$.
    On the chosen row only the first attention logit is affected by restoring Q or K.
    When equality holds, let $(u,v)$ denote the joint limit in distribution of $(\mS_{2,1,1},\mC^{\role}_{2,1,1})$.
    The corresponding difference in attention weights converges in distribution to $\varphi(u)-\varphi(u-v)$.
    It is nonzero almost surely because $v\ne0$ and $\varphi$ is strictly increasing.
    The upper bounds and \cref{fac:tools-positive-limit} therefore give order-one differences in both the attention logit and the attention weight.
    For $\exponent_{\mW_{\Qrole}} - \exponent_{\vq_0} = 0$, the normalized direct vector has limit norm $\eta|\zeta|q_\star \sqrt{H_\star} > 0$.
    If $u_{\Urole}=0$, the calculation for identical tokens already proves that the normalized query kernel evolves.
    Otherwise $\alpha>0$, so both contributions to the change in $\widehat{\vh}$ vanish.
    When $\exponent_{\mW_{\Qrole}}=\exponent_{\vq_0}$, stability gives $\exponent_{\mS_0}\ge\frac{1}{2}$.
    The normalized query then changes through the Q update alone in the limit.
    Its cross term with the initial query vanishes by \cref{eqn:value-qk-inner-product-bound}, while its squared coordinate size has positive limit $\eta^2\zeta^2q_\star^2H_\star$.
    The same argument applies to K.

    For $\exponent_{\mS_0}>\frac{1}{2}$, the bounds above force both the attention logits and the attention weights to change by $\littleo_{\PP}(1)$.
    Now suppose $\exponent_{\mS}=0$, which requires $\exponent_{\mS_0}\le\frac{1}{2}$.
    To compute the total change, subtract the initial logit in \cref{eqn:attention-logit-expansion-after-update}.
    The centered initial term cancels, and the contribution from the value update alone is $\bigO_{\PP}(n^{-\exponent_{\mS_0}-u_{\Urole}})=\littleo_{\PP}(1)$.
    By \cref{eqn:attention-logit-contraction-limits}, the U, Q and K terms attaining the minimum have respective coefficients
    \[
        2\eta\zeta q_\star,\qquad \eta\zeta q_\star^2,\qquad \eta\zeta q_\star^2.
    \]
    If $\exponent_{\mS_0}<\frac{1}{2}$, all three exponents for relative updates from the attention logits are positive.
    Higher-order corrections vanish and the surviving terms have the same sign almost surely.
    If $\exponent_{\mS_0}=\frac{1}{2}$, we use the full expansion and take $\eta\downarrow0$ after the width limit.
    Then $H_\star,q_\star\to1$ and the limit $Z$ in \cref{eqn:attention-normalized-coefficient-limit} is a nondegenerate Gaussian plus $\bigO(\eta)$ or a positive multiple of $\eta$.
    The displayed terms have the same sign, and products of update factors have higher order in $\eta$.
    Thus \cref{lem:attention-common-learning-rate} gives a common $\eta>0$ for which the limiting change in the attention logit is nonzero almost surely.
    Since $\varphi$ is strictly increasing, the corresponding attention weight also changes by order one.

    If the attention output changes only through the attention logits, the normalized value prefeature is fixed.
    For $\vxi=(\ve_{\mathrm{in}},0,\dots,0)$, write $c$ and $c+\delta$ for the joint limits of $\mS_{0,1,1}$ and $\mS_{2,1,1}$.
    At the first token, $\vo_{t,1}=\varphi(\mS_{t,1,1})\vv_{t,1}$.
    Since $\normrms{\widehat{\mW}_{\Vrole,0}\widehat{\mW}_{\Urole,0}\ve_{\mathrm{in}}}^2\pto1$ by the proof of \cref{lem:attention-initialization-scales}, we obtain
    \[
        \scaling_{\vv_0}^{-2}\Delta K_2^{\vo}(\vxi,1;\vxi,1)
        \dto \varphi(c+\delta)^2-\varphi(c)^2.
    \]
    This limit is nonzero almost surely because $\delta\ne0$ almost surely and $\varphi$ is positive and strictly increasing.
    Thus the normalized attention output changes by order one and its kernel evolves.

    Restoring the scales in \cref{def:attention-feature-kernel} gives the corresponding results for the original features and their kernels.
    Together with the universal bounds, this proves each stated equivalence.
\end{proof}

\cref{pro:attention-representation-contributions} characterizes nontriviality of the attention logits.
For predictions, we must also account for the change transmitted through the initial readout.
\begin{proposition}[Nontriviality and readout contributions]
    \label{pro:attention-nontriviality-and-readout}
    For a stable parametrization, set
    \[
        a\coloneqq\exponent_{\vf_0}-\frac{1}{2}
        +\min\set{\exponent_{\mW_{\Vrole}}-\exponent_{\vv_0},
            c_{\Urole}-2\exponent_{\vh_0}+\min\set{\exponent_{\vf_0}+\frac{1}{2},\exponent_{\mW_{\Rrole}}+1}}.
    \]
    Then
    \begin{equation}\label{eqn:attention-logit-nontriviality-components}
        \begin{aligned}
            \text{attention logits are nontrivial}&\iff\exponent_{\mS}=0,\\
            \text{predictions are nontrivial}&\iff
            \exponent_{\mW_{\Rrole}}=0\quad\text{or}\quad a=0
            \quad\text{or}\quad(\exponent_{\vf_0}=\exponent_{\mS}=0).
        \end{aligned}
    \end{equation}
    Both conditions hold, possibly for different training routines, if and only if
    \begin{equation}\label{eqn:attention-joint-logit-nontriviality}
        \exponent_{\mS}=\exponent_{\mD}=0.
    \end{equation}
    The update of the readout is maximal if and only if $\exponent_{\mW_{\Rrole}}=0$.
    The term $\mW_{\Rrole,0}\Delta\vo_t$ can be of order one if and only if
    \begin{equation}\label{eqn:attention-initialized-readout-maximality}
        a=0\qquad\text{or}\qquad(\exponent_{\vf_0}=\exponent_{\mS}=0).
    \end{equation}
\end{proposition}

\begin{proof}
    By \cref{pro:attention-representation-contributions}, every attention logit change vanishes in probability if $\exponent_{\mS}>0$, whereas $\exponent_{\mS}=0$ allows an order-one change.
    For the predictions, write
    \[
        \Delta\vf_t=\Delta\mW_{\Rrole,t}\vo_t
        +\mW_{\Rrole,0}\Delta\vo_t.
    \]
    The first term vanishes if $\exponent_{\mW_{\Rrole}}>0$ by \cref{eqn:attention-finite-time-bounds}.
    For the second, assume $a>0$ and either $\exponent_{\vf_0}>0$ or $\exponent_{\mS}>0$.
    In \cref{eqn:attention-initialized-readout-bound}, the first exponent is at most $-a$, since $\min\set{b_{\Rrole},\exponent_{\vv_0}+c_{\Rrole}}\le b_{\Rrole}$.
    The second is
    \[
        -\exponent_{\vf_0}-\min\set{\exponent_{\vv}-\exponent_{\vv_0},\exponent_{\mS}}.
    \]
    It is negative if $\exponent_{\vf_0}>0$.
    Otherwise $\exponent_{\mS}>0$, and $a>0$ makes both relative value-update exponents strictly positive.
    The proof of \cref{pro:attention-representation-contributions} then gives $\exponent_{\vv}>\exponent_{\vv_0}$.
    Hence the contribution through the initial readout vanishes in either case.

    We next determine when each readout term can be of order one and when their sum can fail to converge to zero.
    If $\exponent_{\mW_{\Rrole}}=0$, \cref{eqn:attention-equal-token-updates} gives a readout-update term tending to $\eta>0$.
    If the first condition in \cref{eqn:attention-initialized-readout-maximality} holds, initialization dominates the readout scale: otherwise the trained readout would dominate, and the term through the initial readout would vanish by \cref{eqn:attention-initialized-readout-bound}.
    The rescaled contribution through the initial readout in \cref{eqn:attention-equal-token-initialized-readout-action} then has limit $\eta$ or $2\eta$, according to whether one or both of the U and V exponents attain the minimum.
    On equal-token sequences these are also positive coefficients in the total output change, so they cannot cancel.
    It remains to consider $\exponent_{\vf_0}=\exponent_{\mS}=0$ when the first condition of \cref{eqn:attention-initialized-readout-maximality} fails, allowing any $\exponent_{\mW_{\Rrole}}\ge0$.
    We use the single-nonzero-token sequence $(\ve_{\mathrm{in}},0,\dots,0)$ and the negative linear loss on its first output coordinate, starting directly from initialization.
    Here the initial readout dominates, $\exponent_{\mD}=0$, and the vanishing term from changes in the values through the initial readout forces $c_{\Urole}-2\exponent_{\vh_0}>0$ and $\exponent_{\mW_{\Vrole}}-\exponent_{\vv_0}>\frac{1}{2}$.
    The relative contributions of the U and V updates to the values therefore decay faster than $n^{-\frac{1}{2}}$, and the exponent for the change in $\vh$ due to the loss gradient with respect to $\mS$ exceeds $\exponent_{\mS_0}+\frac{1}{2}$.
    Thus $\norm{\Delta\widehat{\mW}_{\Urole,1}}_n\pto0$ and $\normop{\Delta\widehat{\mW}_{\Vrole,1}}\pto0$, so Q or K must attain $\exponent_{\mS}=0$.
    Let $c$ and $\infd$ denote the joint limits of the initial attention logit and scalar value/readout coefficient, respectively; $\infd$ is a nondegenerate Gaussian.
    Put $N\coloneqq\1_{- \frac{1}{2} + \exponent_{\mS_0} + \exponent_{\mW_{\Qrole}} - \exponent_{\vq_0}=0}+\1_{- \frac{1}{2} + \exponent_{\mS_0} + \exponent_{\mW_{\Krole}} - \exponent_{\vk_0}=0}>0$.
    The initial Gram limits and the common-old-state updates give
    \[
        \Delta\mS_{1,1,1}\dto
        \delta=\eta N \infd\varphi'(c).
    \]
    The mixed Q/K update term vanishes by the centered Q/K contraction, including at $\frac{1}{2} + \exponent_{\mS_0}=1$.
    Since the contribution from changes in the values vanishes, only the change in the attention weights contributes through the initial readout in the limit.
    At the first token, we therefore have
    \[
        (\mW_{\Rrole,0}\Delta\vo_{1,1})_1
        \dto \infd[\varphi(c+\delta)-\varphi(c)].
    \]
    This limit is strictly positive almost surely for every $\eta>0$ because $\delta$ has the sign of $\infd\ne0$ and $\varphi$ is strictly increasing.
    If $\exponent_{\mW_{\Rrole}}>0$, the readout update contributes a vanishing term, so the prediction change is nontrivial.
    If $\exponent_{\mW_{\Rrole}}=0$, the readout update on identical tokens already gives a nontrivial prediction change.
    The universal bounds, these positive limiting absolute values, and \cref{fac:tools-positive-limit} prove \cref{eqn:attention-initialized-readout-maximality} in the $\bigTheta_{\PP}(1)$ sense.
    By \cref{eqn:attention-prediction-coefficient-exponent}, $\exponent_{\mD}=\min\set{\exponent_{\vf_0},\exponent_{\mW_{\Rrole}},a}$.
    All three entries are nonnegative under stability.
    When $\exponent_{\mS}=0$, the prediction condition in \cref{eqn:attention-logit-nontriviality-components} therefore reduces to $\exponent_{\mD}=0$, proving \cref{eqn:attention-joint-logit-nontriviality}.
\end{proof}

The two nontriviality conditions in \cref{eqn:attention-logit-nontriviality-components} do not imply one another.
In the exponent order of \cref{def:attention-initialization-exponents}, the point
\[
    \vtheta=\left(0,-1,\frac{1}{2},0,\frac{1}{2},0,\frac{1}{2},0,1,1,2\right)
\]
has order-one initial prefeatures, $\exponent_{\vf_0}=\frac{1}{2}$, $\exponent_{\mW_{\Rrole}}=\exponent_{\mD}=\exponent_{\vh}=\exponent_{\vv}=0$, and $\exponent_{\mS}=\frac{3}{2}$.
It satisfies \cref{eqn:attention-initialization-region,eqn:attention-training-region}.
The readout update gives nontrivial predictions, whereas \cref{eqn:attention-finite-time-bounds} forces every attention logit change to vanish.
Both $\vh$ and $\vv$ can nevertheless be learned by \cref{pro:attention-representation-contributions}.

Conversely, the point
\[
    \vtheta=\left(0,0,\frac{1}{2},\frac{1}{2},\frac{1}{2},\frac{1}{2},
    \frac{1}{2},1,1,2,\frac{1}{2}\right)
\]
has order-one initial prefeatures, $\exponent_{\vf_0}=\exponent_{\mD}=\frac{1}{2}$, $\exponent_{\mS}=0$, and $\exponent_{\vh}=\exponent_{\vv}=1$.
It also satisfies \cref{eqn:attention-initialization-region,eqn:attention-training-region}.
On $(\ve_{\mathrm{in}},0,\dots,0)$, the construction in the proof of \cref{pro:attention-representation-contributions} gives an order-one change in an attention logit.
For every routine, \cref{eqn:attention-finite-time-bounds} gives $\mD_t=\bigO_{\PP}(n^{-\frac{1}{2}})$; since $\vy_{t,i}$ is a convex combination of bounded tokens, both $\vf_t$ and $\vf_0$ converge to zero in probability.

We now combine the two nontriviality conditions with learning in $\vh$ and $\vv$.
\begin{proposition}[Feature learning and maximal update]
    \label{pro:attention-feature-learning-and-maximal-update}
    A stable, nontrivial attention parametrization learns $\vh,\vv$ if and only if
    \begin{equation}\label{eqn:attention-feature-learning-conditions}
        \exponent_{\vh}=\exponent_{\vv}=0,
        \qquad \exponent_{\mS_0}=\frac{1}{2},
        \qquad\min(\exponent_{\vf_0}+\frac{1}{2},\exponent_{\mW_{\Rrole}}+1)=1.
    \end{equation}
    Under stability and nontriviality, we can equivalently impose
    \[
        \exponent_{\vh_0}=\exponent_{\vv_0}=0,\qquad
        c_{\Urole}+\min\set{b_{\Rrole},c_{\Rrole}}=0.
    \]
    On this region maximality is exactly
    \begin{equation}\label{eqn:attention-maximal-update-conditions}
        \begin{aligned}
            \exponent_{\mW_{\Vrole}}&=\exponent_{\mW_{\Rrole}}=0,\\
            \exponent_{\mW_{\Qrole}}&=\exponent_{\vq_0},\qquad
            \exponent_{\mW_{\Krole}}=\exponent_{\vk_0},\\
            \exponent_{\vf_0}&=\frac{1}{2}.
        \end{aligned}
    \end{equation}
    On the full stable region, the V/Q/K/readout maximality conditions together imply nontrivial predictions, learning in $\vv$ and order-one changes in both attention logits and attention weights.
    They do not in general imply learning in $\vh$.
    Learning in $\vh$, equivalently maximal updating of U, remains independent of those conditions.
\end{proposition}

\begin{proof}
    Feature learning in $\vh$ gives $\exponent_{\vh_0}=0$ and $c_{\Urole}+\min(\exponent_{\vf_0}+\frac{1}{2},\exponent_{\mW_{\Rrole}}+1)=0$ by \cref{pro:attention-representation-contributions,eqn:attention-update-exponent-inequalities}.
    The value/readout inequalities then imply $\exponent_{\vf_0}\ge\frac{1}{2}$ and
    \[
        \exponent_{\mD}=\min(\exponent_{\vf_0}+\frac{1}{2},\exponent_{\mW_{\Rrole}}+1)-1.
    \]
    The exponent for the relative change in $\vh$ due to the loss gradient with respect to $\mS$ reduces to $\exponent_{\mS_0}-\frac{1}{2}$, so stability requires $\exponent_{\mS_0}\ge\frac{1}{2}$.
    If the inequality were strict, \cref{eqn:attention-logit-stability-conditions,eqn:attention-change-exponents} would give $\exponent_{\mS}>0$, contradicting nontriviality of the attention logits.
    Hence $\exponent_{\mS_0}=\frac{1}{2}$.
    With $\exponent_{\vh}=\exponent_{\vh_0}=0$, the definition of the value change and the bound on the weight-update term give $\exponent_{\vv}=\exponent_{\vv_0}$, so value feature learning requires $\exponent_{\vv_0}=0$.
    On identical tokens, the same order-one change in $\vv$ occurs in $\vo$.
    The initialized-readout exponent now reduces to $\exponent_{\vf_0}-\frac{1}{2}$.
    Output nontriviality therefore requires $\exponent_{\vf_0}=\frac{1}{2}$ or $\exponent_{\mW_{\Rrole}}=0$, equivalently $\min(\exponent_{\vf_0}+\frac{1}{2},\exponent_{\mW_{\Rrole}}+1)=1$.
    Conversely, if $\exponent_{\vh_0}=\exponent_{\vv_0}=0$ and $c_{\Urole}+\min\set{b_{\Rrole},c_{\Rrole}}=0$, then both relative change exponents vanish by the proof of \cref{pro:attention-representation-contributions}.
    The same proposition gives order-one changes in both prefeatures, proving \cref{eqn:attention-feature-learning-conditions}.

    On this learning region, V maximality is $\exponent_{\mW_{\Vrole}}=0$.
    Since $\exponent_{\mS_0}=\frac{1}{2}$, Q/K are updated maximally as measured at the attention logits exactly when $\exponent_{\mW_{\Qrole}}=\exponent_{\vq_0}$ and $\exponent_{\mW_{\Krole}}=\exponent_{\vk_0}$.
    Maximal updating and maximal initialization of the readout require $\exponent_{\mW_{\Rrole}}=0$ and $\exponent_{\vf_0}=\frac{1}{2}$, respectively.
    These are exactly \cref{eqn:attention-maximal-update-conditions}; the U update accounts for the change in $\vh$.

    On the full stable region, V maximality implies $\exponent_{\vv}=0$, and updated-readout maximality supplies nontrivial predictions.
    By \cref{pro:attention-representation-contributions}, a maximal Q/K update, measured at the attention logits, forces the corresponding exponent to vanish.
    When equality holds, the single-nonzero-token construction in the proof of the same proposition gives a nonzero difference between attention logits and an attention-weight change.
    Thus the V/Q/K/readout maximality conditions imply joint nontriviality and value learning, but need not imply learning in $\vh$.
    Start from \muP at $\gamma=1$ and change only $c_{\Urole}$ from $-1$ to $0$.
    The resulting parametrization is stable, with
    \[
        \exponent_{\vf_0}=\exponent_{\mS_0}=\frac{1}{2},\qquad
        \exponent_{\mW_{\Qrole}}=\exponent_{\mW_{\Krole}}=\exponent_{\mW_{\Vrole}}
        =\exponent_{\mW_{\Rrole}}=\exponent_{\mD}=\exponent_{\mS}=0.
    \]
    Thus the other four matrices still satisfy their maximality conditions, but $\exponent_{\vh}=1$ gives $\normrms{\Delta\vh_t}=\bigO_{\PP}(n^{-1})$ at each step of every routine.
\end{proof}

\subsection{Putting everything together}

We first express the stability, nontriviality, feature learning and maximal update conditions in terms of $(b_{\role},c_{\role})$ and $\gamma$.
We then derive the full \muAP family and show how Q/K rescaling relates its members.

\begin{proof}[Proof of \cref{thm:attention-initialization-stability}]
    Substituting the exponents in \cref{def:attention-initialization-exponents} into \cref{eqn:attention-initialization-region} gives the stated inequalities.
\end{proof}

\begin{proof}[Proof of \cref{thm:attention-training-stability}]
    By \cref{pro:attention-training-stability}, it suffices to simplify \cref{eqn:attention-value-readout-stability-conditions,eqn:attention-logit-stability-conditions}.
    Write $u\coloneqq\min_{\role\in\set{\Urole,\Vrole}}(c_{\role}-2b_{\role})$ and $m\coloneqq\min\set{\exponent_{\vf_0}+\frac{1}{2},\exponent_{\mW_{\Rrole}}+1}$.
    Since $\exponent_{\mW_{\Vrole}}-\exponent_{\vv_0}=c_{\Vrole}-2b_{\Vrole}+m$, the first two inequalities in \cref{eqn:attention-value-readout-stability-conditions} reduce to $u+m\ge0$.
    Using $\exponent_{\mW_{\Rrole}}=2\exponent_{\vf_0}+c_{\Rrole}-2b_{\Rrole}$ in the definition of $\exponent_{\mD}$ in \cref{sec:attention-classification} gives
    \[
        \begin{aligned}
            \exponent_{\mD}&=\min\set{\exponent_{\vf_0},\exponent_{\mW_{\Rrole}},2\exponent_{\vf_0}+u},\\
            \exponent_{\mD}+u+1&=\min\set{\exponent_{\vf_0}+u+1,\exponent_{\mW_{\Rrole}}+u+1,2\exponent_{\vf_0}+2u+1}.
        \end{aligned}
    \]
    The last term is nonnegative exactly when $\exponent_{\vf_0}+u+\frac{1}{2}\ge0$, which also makes the first term nonnegative.
    Thus $\exponent_{\mD}+u\ge-1$ is equivalent to $u+m\ge0$.
    Under this condition, expanding the minimum in \cref{eqn:attention-prediction-coefficient-exponent} gives the same three terms as in $\exponent_{\mD}$ and one additional term $\exponent_{\mW_{\Rrole}}+\exponent_{\vf_0}+u+\frac{1}{2}\ge\exponent_{\mW_{\Rrole}}$.
    Since $\exponent_{\vf_0}\ge0$ at initialization, the remaining two inequalities in \cref{eqn:attention-value-readout-stability-conditions} are therefore equivalent to $\exponent_{\mD}\ge0$.

    Finally, the three bounds in \cref{eqn:attention-logit-stability-conditions} combine into
    \[
        \exponent_{\mD}+\min_{\role\in\set{\Urole,\Qrole,\Krole}}(c_{\role}-2b_{\role})
        \ge\left(\frac{1}{2}-\exponent_{\mS_0}\right)_+-\exponent_{\mS_0}-\frac{1}{2}.
    \]
    The right side equals $\max\set{-\exponent_{\mS_0}-\frac{1}{2},-2\exponent_{\mS_0}}$, giving the bound on attention logits.
\end{proof}

\begin{proof}[Proof of \cref{thm:attention-nontriviality}]
    By \cref{pro:attention-nontriviality-and-readout}, both logit requirements hold if and only if $\exponent_{\mD}=\exponent_{\mS}=0$.
    For $\exponent_{\mD}=0$, the characterization of $\exponent_{\mS}=0$ in the proof of \cref{pro:attention-representation-contributions} gives the stated equality.
\end{proof}

\begin{proof}[Proof of \cref{thm:attention-feature-learning}]
    If a stable, nontrivial parametrization learns $\vh,\vv$, \cref{pro:attention-feature-learning-and-maximal-update} forces $b_{\Urole}=0$, $b_{\Vrole}=\frac{1}{2}$, $\gamma+b_{\Qrole}+b_{\Krole}=2$, $\min(b_{\Rrole},c_{\Rrole})=1$ and $c_{\Urole}=-1$.
    The remaining initialization and stability inequalities reduce to $b_{\Qrole},b_{\Krole}\ge\frac{1}{2}$, $c_{\Vrole}\ge0$ and $c_{\role}\ge2b_{\role}-1$ for $\role\in\set{\Qrole,\Krole}$.
    Conversely, these conditions give $\exponent_{\vh}=\exponent_{\vv}=\exponent_{\mS}=\exponent_{\mD}=0$ and satisfy the initialization and stability bounds.
    Thus \cref{pro:attention-representation-contributions} gives learning in both $\vh$ and $\vv$.
\end{proof}

\begin{proof}[Proof of \cref{thm:attention-maximal-update}]
    On the region in \cref{thm:attention-feature-learning}, we have
    \[
        \exponent_{\mW_{\Vrole}}=c_{\Vrole},\qquad
        \exponent_{\mW_{\Rrole}}=c_{\Rrole}-1,\qquad
        \exponent_{\vf_0}=b_{\Rrole}-\frac{1}{2}.
    \]
    For $(\role,\vz)\in\set{(\Qrole,\vq),(\Krole,\vk)}$, $\exponent_{\mW_{\role}}-\exponent_{\vz_0}=c_{\role}-2b_{\role}+1$.
    Thus \cref{eqn:attention-maximal-update-conditions} is equivalent to $c_{\Vrole}=0$, $b_{\Rrole}=c_{\Rrole}=1$ and $c_{\role}=2b_{\role}-1$ for $\role\in\set{\Qrole,\Krole}$.
\end{proof}

Combining \cref{thm:attention-feature-learning,thm:attention-maximal-update} gives the full \muAP family:
\begin{equation}\label{eqn:muap-exponent-family}
    \begin{aligned}
        (b_{\Urole},c_{\Urole})&=(0,-1),&
        (b_{\Vrole},c_{\Vrole})&=(\tfrac{1}{2},0),&
        (b_{\Rrole},c_{\Rrole})&=(1,1),\\
        b_{\Qrole},b_{\Krole}&\ge\frac{1}{2},&
        b_{\Qrole}+b_{\Krole}&=2-\gamma,&
        c_{\role}&=2b_{\role}-1\quad(\role\in\set{\Qrole,\Krole}).
    \end{aligned}
\end{equation}

\begin{figure}[!htbp]
    \centering
    \includegraphics[width=0.4\linewidth]{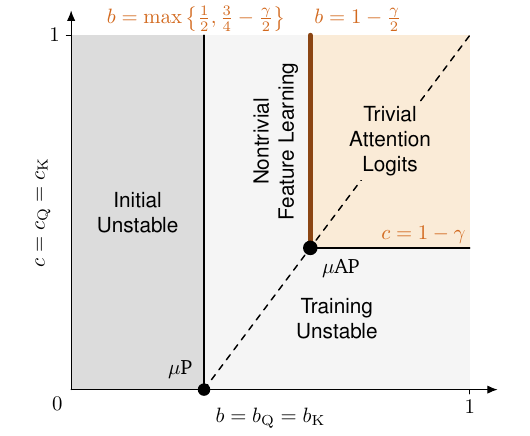}
    \caption{
        \textbf{A schematic Q/K-symmetric slice of the attention phase diagram.}
        We fix the U, V and readout exponents as in \cref{eqn:muap-exponent-family} and vary the common Q/K exponents $(b,c)$ with $b=b_{\Qrole}=b_{\Krole}$ and $c=c_{\Qrole}=c_{\Krole}$.
        The shaded regions illustrate the case $\gamma=\frac{1}{2}$, with boundaries labeled for general $\gamma$.
        The vertical edge admits feature learning, and its lower endpoint is the symmetric \muAP solution.
        The dashed line traces this endpoint as $\gamma$ decreases from $1$ (\muP) to $0$.
    }
    \label{fig:attention-phase-diagram-symmetric-slice}
\end{figure}

To see how the five criteria restrict the Q/K exponents, fix $0\le\gamma\le1$ and the U, V and readout exponents in \cref{eqn:muap-exponent-family}.
Set $b=b_{\Qrole}=b_{\Krole}$ and $c=c_{\Qrole}=c_{\Krole}$ as in \cref{fig:attention-phase-diagram-symmetric-slice}.
For $\vxi_i\ne0$, the initial queries and keys have coordinate size $\bigTheta_{\PP}(n^{1/2-b})$.
Independence of the initial Q/K projections gives the initial attention logit scale $n^{3/2-\gamma-2b}$.
Thus \cref{thm:attention-initialization-stability} requires $b\ge\max\set{\frac{1}{2},\frac{3}{4}-\frac{\gamma}{2}}$.

Here $\exponent_{\mD}=0$ and the U/V bound in \cref{thm:attention-training-stability} holds with equality.
The bound on $\mS_t$ becomes
\[
    \min\set{-1,c-2b}\ge
    \max\set{-\exponent_{\mS_0}-\frac{1}{2},-2\exponent_{\mS_0}},
    \qquad \exponent_{\mS_0}=\gamma+2b-\frac{3}{2}.
\]
The U term $-1$ requires $\exponent_{\mS_0}\ge\frac{1}{2}$, so the right side reduces to $-\exponent_{\mS_0}-\frac{1}{2}$.
Stability is therefore equivalent to
\[
    b\ge1-\frac{\gamma}{2},\qquad c\ge1-\gamma.
\]
In particular, at $\gamma=\frac{1}{2}$ no Q/K learning rate can restore stability if $b<\frac{3}{4}$.

Nontriviality requires $\exponent_{\mS_0}\le\frac{1}{2}$ by \cref{thm:attention-nontriviality,thm:attention-training-stability}.
At equality the U term attains the minimum, so the entire vertical edge $b=1-\frac{\gamma}{2}$ is nontrivial.
Every point on this edge admits feature learning in $\vh$ and $\vv$ by \cref{thm:attention-feature-learning}.
Only its lower endpoint $c=1-\gamma$ gives maximal updates of both Q and K (\cref{thm:attention-maximal-update}).
To the right of this edge, attention logit changes vanish even though predictions can still change.

Moving along the dashed line in \cref{fig:attention-phase-diagram-symmetric-slice} rescales Q and K by the same factor.
The following result allows different factors for Q and K.

\begin{proposition}[Q/K rescaling]\label{pro:attention-qk-rescaling}
    For $\role\in\set{\Qrole,\Krole}$ and shifts $\tau_{\role}\in\RR$, set
    \begin{equation}\label{eqn:attention-qk-rescaling}
        b'_{\role}=b_{\role}+\tau_{\role},\qquad
        c'_{\role}=c_{\role}+2\tau_{\role},\qquad
        \gamma'=\gamma-\tau_{\Qrole}-\tau_{\Krole}\ge0,
    \end{equation}
    leaving all other exponents unchanged.
    Initialize Q and K by $\mW'_{\role,0}=n^{-\tau_{\role}}\mW_{\role,0}$ and use identical initial weights otherwise.
    Under the same training routine, at every finite width and step,
    \begin{equation}\label{eqn:attention-qk-rescaling-identities}
        \mW'_{\role,t}=n^{-\tau_{\role}}\mW_{\role,t}
        \quad(\role\in\set{\Qrole,\Krole}),\qquad
        \mS'_t=\mS_t,\qquad \vf'_t=\vf_t.
    \end{equation}
    The U, V and readout weights, attention weights and losses coincide.
\end{proposition}

\begin{proof}
    Suppose the weight relations hold at step $t$.
    Since $\gamma'+\tau_{\Qrole}+\tau_{\Krole}=\gamma$, we have
    \[
        n^{-\gamma'}(\vq'_{t,i})^\transpose\vk'_{t,j}
        =n^{-\gamma}\vq_{t,i}^\transpose\vk_{t,j}.
    \]
    Thus the attention weights, predictions and losses agree.
    By the chain rule,
    \[
        \nabla_{\mW'_{\role}}\fL'_t
        =n^{\tau_{\role}}\nabla_{\mW_{\role}}\fL_t
        \qquad(\role\in\set{\Qrole,\Krole}),
    \]
    while all other gradients coincide.
    Since $c'_{\role}=c_{\role}+2\tau_{\role}$, simultaneous SGD preserves the weight relations at step $t+1$.
    The claim follows by induction.
\end{proof}

\begin{proof}[Proof of \cref{thm:muap-parametrization}]
    For $\gamma\ge0$, \cref{eqn:muap-exponent-family} gives $b_{\Qrole}\in[\frac{1}{2},\frac{3}{2}-\gamma]$, an interval that is nonempty precisely when $0\le\gamma\le1$.
    Its midpoint $b_{\Qrole}=b_{\Krole}=1-\frac{\gamma}{2}$ gives the unique symmetric choice in \cref{eqn:muap-symmetric-exponents}.
    A positive rescaling of the loss compensates for any change in the base learning rate.
    Starting from \muP, the shifts $\tau_{\role}=b_{\role}-\frac{1}{2}$ for $\role\in\set{\Qrole,\Krole}$ give every member of \cref{eqn:muap-exponent-family}, so the equivalence follows from \cref{pro:attention-qk-rescaling}.
\end{proof}

With the initial weights related as in \cref{pro:attention-qk-rescaling}, \muP and \muAP have the same training loss as a function of the base learning rate at each width.
They therefore have the same set of optimal base learning rates, so any transfer of these rates across widths under \muP also holds under \muAP.

\section{Proofs for \cref{app:attention-mup-classification}}
\label{app:attention-mup-classification-proofs}

To prove the results in \cref{app:attention-mup-classification}, we specialize the analysis in \cref{app:attention-classification-proofs} to \cref{def:mup-criteria}, using the same training and evaluation conventions.
On nonzero tokens, all four prefeatures now start at order-one coordinate size, so bounding their absolute and relative changes is equivalent.
This lets us reuse the stability conditions to derive the decay bound in \cref{thm:standard-attention-feature-decay} and the unique parametrization in \cref{thm:attention-mup-recovery}.

\begin{desiderata}\label{des:attention-mup-requirements}
    For \cref{eqn:attention-model}, \cref{def:mup-criteria} requires:
    \begin{enumerate}[label=\upshape(\roman*)]
        \item \emph{Stability at initialization.} For each $i$ with $\vxi_i\ne0$ and each $\vz\in\set{\vh,\vq,\vk,\vv}$, $\normrms{\vz_{0,i}}=\bigTheta_{\PP}(1)$.
        For all $i,j$, $\norm{\vf_{0,i}}=\bigO_{\PP}(1)$ and $|\mS_{0,i,j}|=\bigO_{\PP}(1)$.
        \item \emph{Stability during training.} For every position $i$ and each $\vz\in\set{\vh,\vq,\vk,\vv}$, $\normrms{\Delta\vz_{t,i}}=\bigO_{\PP}(1)$.
        For all $i,j$, $\norm{\vf_{t,i}}=\bigO_{\PP}(1)$ and $|\mS_{t,i,j}|=\bigO_{\PP}(1)$.
        \item \emph{Nontriviality.} For some training routine, step $t\ge1$, input $\vxi$, position $i$ and output coordinate $\alpha$, $(\Delta\vf_{t,i}(\vxi))_\alpha\not\pto0$.
        For some training routine, step $t\ge1$, input $\vxi$ and positions $i,j$, $\Delta\mS_{t,i,j}(\vxi)\not\pto0$.
        \item \emph{Feature learning.} For each $\vz\in\set{\vh,\vq,\vk,\vv}$, some training routine, step $t\ge1$, input $\vxi$ and position $i$ give $\normrms{\Delta\vz_{t,i}(\vxi)}=\bigTheta_{\PP}(1)$.
        \item \emph{Maximal update.} Each of the two readout terms $(\Delta\mW_{\Rrole,t})\vo_{t,i}$ and $\mW_{\Rrole,0}\Delta\vo_{t,i}$ can attain order one in ordinary norm.
        Each of the following terms can attain order-one coordinate size:
        \[
            (\Delta\mW_{\Urole,t})\vxi_i,\qquad
            (\Delta\mW_{\role,t})\vh_{t,i}\quad(\role\in\set{\Qrole,\Krole,\Vrole}).
        \]
    \end{enumerate}
\end{desiderata}

\begin{proof}[Proof of \cref{thm:attention-mup-initialization-stability}]
    For $\vxi_i\ne0$, \cref{lem:attention-initialization-scales} gives convergence of $\normrms{\vz_{0,i}}/\scaling_{\vz_0}$ in probability to a positive constant for each prefeature $\vz$.
    Thus the four prefeatures have order-one coordinate size exactly when all four exponents $\exponent_{\vz_0}$ vanish, i.e., $b_{\Urole}=0$ and $b_{\Qrole}=b_{\Krole}=b_{\Vrole}=\frac{1}{2}$.
    The bounds on attention logits and predictions then reduce to $\gamma\ge\frac{1}{2}$ and $b_{\Rrole}\ge\frac{1}{2}$.
\end{proof}

\begin{proof}[Proof of \cref{thm:attention-mup-training-stability}]
    All four initialization exponents vanish, so $\normrms{\vz_{0,i}}=\bigTheta_{\PP}(1)$ whenever $\vxi_i\ne0$ (\cref{fac:tools-positive-limit}).
    The bounds on $\Delta\vz_{t,i}$ in \cref{def:mup-criteria}\cref{it2:def:mup-criteria} and \cref{def:maximal-feature-learning-principle}\cref{it2:def:maximal-feature-learning-principle} are therefore equivalent at these positions.
    If $\vxi_i=0$, all four prefeatures vanish identically.
    Substitute $b_{\Urole}=0$ and $b_{\Qrole}=b_{\Krole}=b_{\Vrole}=\frac{1}{2}$ in \cref{thm:attention-training-stability}.
    With $m=\min\set{b_{\Rrole},c_{\Rrole}}$ and $u=\min\set{c_{\Urole},c_{\Vrole}-1}$, the equivalence in the proof of \cref{thm:attention-training-stability} gives the value and readout conditions
    \[
        u+m\ge0,\qquad
        \exponent_{\mD}=\min\set{b_{\Rrole}-\frac{1}{2},c_{\Rrole}-1,2b_{\Rrole}+u-1}\ge0.
    \]
    For $b_{\Rrole}\le c_{\Rrole}$ these conditions give $c_{\Rrole}\ge1$ and $u+m\ge\max\set{0,1-b_{\Rrole}}$.
    For $b_{\Rrole}>c_{\Rrole}$, $c_{\Rrole}\ge1$ and $u+m\ge0$ already imply $2b_{\Rrole}+u-1\ge0$.
    Thus the value and readout conditions reduce to \cref{thm:attention-mup-training-stability}\cref{it1:thm:attention-mup-training-stability}.
    Since $\exponent_{\mS_0}=\gamma-\frac{1}{2}$, the bound on attention logits in \cref{thm:attention-training-stability} becomes
    \[
        \exponent_{\mD}+\min\set{c_{\Urole},c_{\Qrole}-1,c_{\Krole}-1}\ge\max\set{-\gamma,1-2\gamma}.
    \]
    This is \cref{thm:attention-mup-training-stability}\cref{it2:thm:attention-mup-training-stability}.
\end{proof}

\begin{proof}[Proof of \cref{thm:attention-mup-nontriviality}]
    The two definitions impose the same nontriviality conditions.
    With the initialization exponents from \cref{thm:attention-mup-initialization-stability}, \cref{thm:attention-nontriviality} gives
    \[
        \exponent_{\mD}=0,\qquad \min\set{c_{\Urole},c_{\Qrole}-1,c_{\Krole}-1}=1-2\gamma.
    \]
    By \cref{thm:attention-mup-training-stability}\cref{it2:thm:attention-mup-training-stability}, $1-2\gamma\ge-\gamma$.
    Hence $\gamma\le1$, while \cref{thm:attention-mup-initialization-stability} gives $\gamma\ge\frac{1}{2}$.
\end{proof}

\begin{proof}[Proof of \cref{thm:attention-mup-feature-learning}]
    By the proof of \cref{thm:attention-mup-training-stability}, we may apply \cref{thm:attention-feature-learning} with $b_{\Qrole}=b_{\Krole}=\frac{1}{2}$.
    The relation $b_{\Qrole}+b_{\Krole}=2-\gamma$ forces $\gamma=1$, and the remaining conditions give the stated region for learning in $\vh$ and $\vv$.

    It remains to show that $\vq$ and $\vk$ also learn on this region.
    In the construction with identical tokens in the proof of \cref{pro:attention-representation-contributions}, $\vh$ changes by order one while Q and K remain at initialization.
    The two independent initial projections preserve the limiting squared coordinate size of $\Delta\vh_t$, giving the required changes in $\vq$ and $\vk$.
\end{proof}

\begin{proof}[Proof of \cref{cor:attention-mup-prefeature-decay}]
    Write $m=\min\set{b_{\Rrole},c_{\Rrole}}$ and $u=\min\set{c_{\Urole},c_{\Vrole}-1}$.
    By \cref{thm:attention-mup-training-stability},
    \[
        \exponent_{\mD}\le m-1+(u+m)\le 2m+c_{\Urole}-1.
    \]
    Indeed, for $m=b_{\Rrole}$ use the term $2b_{\Rrole}+u-1$ in the minimum; otherwise use $\exponent_{\mD}\le c_{\Rrole}-1$ and $u+m\ge0$.
    The U constraint therefore gives
    \[
        1-2\gamma\le c_{\Urole}+\exponent_{\mD}\le2(c_{\Urole}+m)-1,
        \qquad c_{\Urole}+m\ge1-\gamma.
    \]
    The same constraint on attention logits gives $\exponent_{\mD}+\gamma+c_{\Urole}\ge1-\gamma$ and $\exponent_{\mD}+\gamma+c_{\role}-1\ge1-\gamma$ for $\role\in\set{\Qrole,\Krole}$.
    Thus both contributions to the change in $\vh$ and the direct Q/K updates decay at least as fast as $n^{-(1-\gamma)}$.
    Applying \cref{eqn:attention-finite-time-bounds} to $\vh,\vq,\vk$ gives the claimed bound.
\end{proof}

Substituting the exponents in \cref{eqn:attention-stable-nontrivial-example} gives $\exponent_{\mD}=\exponent_{\mS}=\exponent_{\mW_{\Vrole}}=0$.
Thus the attention logits and predictions are nontrivial and $\vv$ can learn, whereas \cref{cor:attention-mup-prefeature-decay} rules out learning in $\vh,\vq,\vk$.

\begin{proof}[Proof of \cref{thm:attention-mup-maximal-update,thm:attention-mup-recovery}]
    On the region in \cref{thm:attention-mup-feature-learning}, the four initial prefeatures have order-one coordinate size.
    By \cref{pro:attention-representation-contributions}, the updates of Q, K and V contribute order one to their respective vectors exactly when
    \[
        \exponent_{\mW_{\role}}=c_{\role}=0\qquad(\role\in\set{\Qrole,\Krole,\Vrole}).
    \]
    The U update already accounts for the change in $\vh$.
    By \cref{pro:attention-nontriviality-and-readout}, the readout update is maximal exactly when $\exponent_{\mW_{\Rrole}}=c_{\Rrole}-1=0$.
    In \cref{eqn:attention-initialized-readout-maximality}, the minimum defining $a$ is zero and $\exponent_{\vf_0}\ge\frac{1}{2}$, so the initial readout contributes order one exactly when $a=b_{\Rrole}-1=0$.
    Together with the feature-learning conditions, these equalities determine the stated unique point.
    Rescaling the loss as in the proof of \cref{thm:muap-parametrization} leaves the base learning rate free.
\end{proof}

To identify this point with \muP, write $(\widetilde{a}_{\role},\widetilde{b}_{\role},\widetilde{c})$ for the abc exponents of \citet[Appendix~K.1]{yang2021tensor4}.
Absorbing the forward multiplier as in \cref{sec:attention-parametrizations} gives
\[
    b_{\role}=\widetilde{a}_{\role}+\widetilde{b}_{\role},
    \qquad c_{\role}=2\widetilde{a}_{\role}+\widetilde{c}.
\]
For \muP, $\widetilde{b}_{\role}=\frac{1}{2}$ for every matrix, $\widetilde{c}=0$ and
\[
    \widetilde{a}_{\Urole}=-\frac{1}{2},\qquad
    \widetilde{a}_{\Qrole}=\widetilde{a}_{\Krole}=\widetilde{a}_{\Vrole}=0,\qquad
    \widetilde{a}_{\Rrole}=\frac{1}{2}.
\]
These choices give exactly the exponents in \cref{thm:attention-mup-maximal-update}.
Since $\gamma=1$, the attention logits are empirical inner products.
No centered inner product is amplified by $\sqrt{n}$ in the normalized recursion, so \cref{lem:attention-finite-time-bounds-and-limits} gives deterministic limits for the scalar quantities and Gram matrices.

\section{Proof of \cref{thm:mlp-mup-recovery}}
\label{app:mlp-mup-proof}

Fix $L\ge1$ and positive input and output dimensions.
Set $\vx_t^0(\vxi)\coloneqq\vxi$ and define
\begin{equation}\label{eqn:mlp-model}
    \begin{aligned}
        \vh_t^\ell(\vxi)&=\mW_t^\ell\vx_t^{\ell-1}(\vxi),
        &\vx_t^\ell(\vxi)&=\phi(\vh_t^\ell(\vxi))
        \quad(1\le\ell\le L),\\
        \vf_t(\vxi)&=\mW_t^{L+1}\vx_t^L(\vxi).
    \end{aligned}
\end{equation}
Here $\mW_t^1\in\RR^{n\times d_{\mathrm{in}}}$, $\mW_t^\ell\in\RR^{n\times n}$ for $2\le\ell\le L$, and $\mW_t^{L+1}\in\RR^{d_{\mathrm{out}}\times n}$.
The vectors $\vh^\ell$ and $\vx^\ell$ are the hidden prefeatures and features, respectively, and $\vf$ is the prediction.
We take $\phi=\tanh$ or the $\sigma$-GELU of \citet[Definition~N.1]{yang2021tensor4},
\begin{equation}\label{eqn:mlp-sigma-gelu}
    \phi(z)=\frac{z}{2}\erf(z/\sigma)
    +\frac{\sigma}{2\sqrt{\pi}}e^{-z^2/\sigma^2}+\frac{z}{2},
\end{equation}
where $\sigma>0$ is sufficiently small.

We initialize the layers independently and use simultaneous SGD as in \cref{eqn:attention-parametrization}, with layerwise exponents $(b_\ell,c_\ell)$ and a common base learning rate $\eta>0$.
We use the training and evaluation conventions of \cref{app:attention-classification-proofs}.
Since $\vx^L$ is the pre-logit feature, all hidden prefeatures $\vh^1,\dots,\vh^L$ must learn.

\begin{desiderata}\label{des:mlp-requirements}
    For the MLP in \cref{eqn:mlp-model}, \cref{def:maximal-feature-learning-principle} requires:
    \begin{enumerate}[label=\upshape(\roman*)]
        \item \emph{Stability at initialization.} $\normrms{\vh_0^\ell}=\bigO_{\PP}(1)$ for every $1\le\ell\le L$ and $\norm{\vf_0}=\bigO_{\PP}(1)$.
        \item \emph{Stability during training.} For every input $\vxi$ and each layer $1\le\ell\le L$ with $\normrms{\vh_0^\ell(\vxi)}\ne0$,
        \begin{equation}\label{eqn:mlp-relative-stability}
            \frac{\normrms*{\Delta\vh_t^\ell(\vxi)}}{\normrms*{\vh_0^\ell(\vxi)}}
            =\bigO_{\PP}(1).
        \end{equation}
        For every input $\vxi$, $\norm{\vf_t(\vxi)}=\bigO_{\PP}(1)$.
        \item \emph{Nontriviality.} For some training routine, step $t\ge1$, input $\vxi$ and output coordinate $\alpha$, $(\Delta\vf_t(\vxi))_\alpha\not\pto0$.
        \item \emph{Feature learning.} For each $1\le\ell\le L$, some training routine, step $t\ge1$ and input $\vxi$ give $\normrms{\Delta\vh_t^\ell(\vxi)}=\bigTheta_{\PP}(1)$.
        \item \emph{Maximal update.} Each of the following quantities is $\bigTheta_{\PP}(1)$ for some training routine, step and input:
        \begin{equation}\label{eqn:mlp-maximal-update-terms}
            \normrms*{(\Delta\mW_t^\ell)\vx_t^{\ell-1}}\quad(1\le\ell\le L),\qquad
            \norm*{(\Delta\mW_t^{L+1})\vx_t^L},\qquad
            \norm*{\mW_0^{L+1}\Delta\vx_t^L}.
        \end{equation}
    \end{enumerate}
\end{desiderata}
Since $(\Delta\mW_t^1)\vxi=\Delta\vh_t^1$, maximal updating of $\mW^1$ is equivalent to learning in $\vh^1$.
At initialization, \cref{des:mlp-requirements} allows the hidden prefeatures to vanish in coordinate size, whereas \citet[Definition~N.4]{yang2021tensor4} require them to have order-one coordinate size on every nonzero input.
We show that stability and feature learning in every hidden layer together force this stronger initialization condition.

\subsection{Auxiliary lemmas}

We first express the MLP results of \citet{yang2021tensor4} in the bc-parametrization of \cref{sec:attention-parametrizations}.
In their abc-parametrization, the weights in \cref{eqn:mlp-model} are
\[
    \mW^\ell=n^{-\widetilde{a}_\ell}\widetilde{\mW}^\ell,\qquad
    (\widetilde{\mW}^\ell_0)_{\alpha\beta}\iid\fN(0,n^{-2\widetilde{b}_\ell}).
\]
All trainable matrices $\widetilde{\mW}^\ell$ share the learning rate $\eta n^{-\widetilde{c}}$.
The initialization law and the chain rule give the equivalent bc-parametrization
\[
    b_\ell=\widetilde{a}_\ell+\widetilde{b}_\ell,\qquad
    c_\ell=2\widetilde{a}_\ell+\widetilde{c}.
\]
Conversely, for any bc-parametrization, the choice
\[
    \widetilde{c}=0,\qquad \widetilde{a}_\ell=\frac{c_\ell}{2},\qquad
    \widetilde{b}_\ell=b_\ell-\frac{c_\ell}{2}\qquad(1\le\ell\le L+1)
\]
preserves the initialization law and every simultaneous SGD step at the same base learning rate.
Set $\exponent_{\mW^{L+1}}\coloneqq\min\set{b_{L+1},c_{L+1}}$.
The exponents of \citet[Proposition~E.2]{yang2021tensor4} become
\[
    \begin{aligned}
        r_\ell&\coloneqq\min\set{\widetilde{a}_{L+1}+\widetilde{b}_{L+1},2\widetilde{a}_{L+1}+\widetilde{c}}
        +2\widetilde{a}_\ell+\widetilde{c}-1+\1_{\{\ell=1\}}\\
        &=\exponent_{\mW^{L+1}}+c_\ell-1+\1_{\{\ell=1\}},\qquad
        r\coloneqq\min_{1\le j\le L}r_j.
    \end{aligned}
\]

The following results concern an MLP with scalar prediction $f_t$.
We use the activations and initialization in \cref{sec:deep-mlp} and the training routines in \cref{def:training-routine}.
A loss depending on one prediction coordinate reproduces the scalar training dynamics for that coordinate and the hidden layers.
We use this observation to construct examples of instability and to prove feature learning.
For vector outputs, we prove stability by bounding each coordinate directly.

\begin{lemma}[Stability characterization {\citep[Theorem~N.6]{yang2021tensor4}}]
    \label{lem:mlp-tpiv-stability}
    An $L$-hidden-layer abc-parametrization is stable if and only if
    \[
        \begin{aligned}
            \widetilde{a}_1+\widetilde{b}_1&=0,&
            \widetilde{a}_\ell+\widetilde{b}_\ell&=\frac{1}{2}
            \quad(2\le\ell\le L),\\
            \widetilde{a}_{L+1}+\widetilde{b}_{L+1}&\ge\frac{1}{2},&
            r&\ge0,\\
            2\widetilde{a}_{L+1}+\widetilde{c}&\ge1,&
            \widetilde{a}_{L+1}+\widetilde{b}_{L+1}+r&\ge1.
        \end{aligned}
    \]
    Stability requires all hidden prefeatures and features to have order-one coordinate size at initialization on each nonzero input, with $\EE[f_0(\vxi)^2]$ bounded.
    For every training routine, step and input, the changes in these vectors must have bounded coordinate size and the predictions must remain bounded.
\end{lemma}
In bc coordinates, the hidden initialization conditions are $b_1=0$ and $b_\ell=\frac{1}{2}$ for $2\le\ell\le L$.
The remaining conditions are $b_{L+1}\ge\frac{1}{2}$, $r\ge0$, $c_{L+1}\ge1$, and $b_{L+1}+r\ge1$.

\begin{lemma}[Nontriviality characterization {\citep[Theorem~N.8]{yang2021tensor4}}]
    \label{lem:mlp-tpiv-nontriviality}
    A stable $L$-hidden-layer abc-parametrization is nontrivial if and only if $\widetilde{a}_{L+1}+\widetilde{b}_{L+1}+r=1$ or $2\widetilde{a}_{L+1}+\widetilde{c}=1$.
    Triviality means that $\Delta f_t(\vxi)\asto0$ for every training routine, step $t$ and input $\vxi$.
\end{lemma}
In bc coordinates, the condition is $b_{L+1}+r=1$ or $c_{L+1}=1$.
The two equalities correspond to the two readout terms in \cref{eqn:mlp-maximal-update-terms}.
Nontriviality requires at least one of them, whereas maximality of the readout requires both.

\begin{lemma}[Propagation of prefeature learning {\citep[Theorem~N.12]{yang2021tensor4}}]
    \label{lem:mlp-tpiv-feature-learning}
    For a stable, nontrivial $L$-hidden-layer abc-parametrization with the activations above, prefeature learning in layer $\ell$ implies prefeature learning in every layer $j$ with $\ell\le j\le L$.
\end{lemma}

Since $(\Delta\mW_t^1)\vxi=\Delta\vh_t^1$, a maximal first-layer update suffices for prefeature learning throughout a stable, nontrivial scalar network.
To test each weight separately, we use the following two characterizations.

\begin{lemma}[Hidden weights {\citep[Proposition~E.2]{yang2021tensor4}}]
    \label{lem:mlp-tpiv-hidden-maximal-update}
    For a stable $L$-hidden-layer abc-parametrization and each $\ell\in\{1,\ldots,L\}$, $(\Delta\mW_t^\ell)\vx_t^{\ell-1}(\vxi)$ has order-one coordinate size for some routine, finite time $t\ge1$ and input if and only if $r_\ell=0$.
\end{lemma}

\begin{lemma}[Readout {\citep[Proposition~E.4]{yang2021tensor4}}]
    \label{lem:mlp-tpiv-readout-maximality}
    For a stable $L$-hidden-layer abc-parametrization, the readout-update contribution $(\Delta\mW_t^{L+1})\vx_t^L(\vxi)$ is of order one for some training routine, step $t\ge1$ and input $\vxi$ if and only if $2\widetilde{a}_{L+1}+\widetilde{c}=1$.
    The initialized readout contribution $\mW_0^{L+1}\Delta\vx_t^L(\vxi)$ is of order one for some training routine, step $t\ge1$ and input $\vxi$ if and only if $\widetilde{a}_{L+1}+\widetilde{b}_{L+1}+r=1$.
\end{lemma}
In bc coordinates, the two readout conditions are $c_{L+1}=1$ and $b_{L+1}+r=1$.
Maximal updating of every hidden weight requires $r_\ell=0$ for all $\ell$, so $r=0$.
The two readout conditions then reduce to $b_{L+1}=c_{L+1}=1$.

\begin{lemma}[{\citealp[Theorem~E.5]{yang2021tensor4}}]
    \label{lem:mlp-tpiv-mup}
    Under \muP, all $L$ hidden weight matrices and the readout are maximally updated, and the readout is also maximally initialized.
    Up to the abc reparametrization symmetry, it is the unique stable parametrization with these properties.
    A representative is
    \[
        \widetilde{c}=0,\qquad
        \widetilde{b}_\ell=\frac{1}{2}\quad(1\le \ell\le L+1),\qquad
        \widetilde{a}_\ell=
        \begin{cases}
            -\frac{1}{2},&\ell=1,\\
            0,&2\le \ell\le L,\\
            \frac{1}{2},&\ell=L+1.
        \end{cases}
    \]
\end{lemma}

\subsection{Nondegenerate initialization}

\begin{lemma}\label{lem:mlp-prefeature-initialization-scales}
    Suppose the MLP in \cref{eqn:mlp-model} is stable in the sense of \cref{des:mlp-requirements} and every hidden prefeature learns.
    Then
    \[
        b_1=0,\qquad b_\ell=\frac{1}{2}\quad(2\le\ell\le L),\qquad
        b_{L+1}\ge\frac{1}{2}.
    \]
    For each $\vxi\ne0$, the initial hidden prefeatures and features have order-one coordinate size.
    For each bounded input, every initial prediction coordinate has bounded second moment.
\end{lemma}

\begin{proof}
    For any $\vxi\ne0$, $\vh_0^1$ has coordinate size $\bigTheta_{\PP}(n^{-b_1})$.
    Stability at initialization excludes $b_1<0$.
    If $b_1>0$, stability during training gives $\normrms{\Delta\vh_t^1}\pto0$ by \cref{eqn:mlp-relative-stability}.
    Since $\vh_t^1(0)=0$, learning in the first layer forces $b_1=0$.

    We proceed by induction over the remaining hidden layers.
    For each nonzero input, the law of large numbers gives $\normrms{\vx_0^1}^2\pto\EE[\phi(\norm{\vxi}_2 G)^2]>0$ for $G\sim\fN(0,1)$.
    At zero input, all hidden vectors vanish for $\tanh$, whereas $\normrms{\vx_0^1(0)}=\phi(0)>0$ for $\sigma$-GELU.

    For $2\le\ell\le L$, suppose $\normrms{\vx_0^{\ell-1}(\vxi)}\pto q(\vxi)>0$ for each nonzero input and, for $\sigma$-GELU, also at zero input.
    Conditional on $\vx_0^{\ell-1}(\vxi)$, the coordinates of $\vh_0^\ell(\vxi)$ are independent centered Gaussians with standard deviation $n^{1/2-b_\ell}\normrms{\vx_0^{\ell-1}(\vxi)}$.
    Hence stability at initialization requires $b_\ell\ge1/2$.
    If $b_\ell>1/2$, the initial coordinate size converges to zero in probability but is nonzero almost surely at each such input, since $\tanh$ vanishes only at zero and $\sigma$-GELU is strictly positive.
    By \cref{eqn:mlp-relative-stability}, $\normrms{\Delta\vh_t^\ell(\vxi)}\pto0$ for every training routine and step.
    This rules out learning in layer $\ell$, so $b_\ell=1/2$.
    The conditional law of large numbers now gives $\normrms{\vh_0^\ell(\vxi)}\pto q(\vxi)$ and $\normrms{\vx_0^\ell(\vxi)}^2\pto\EE[\phi(q(\vxi)G)^2]>0$, completing the induction.

    It remains to determine the scale of the initial readout.
    For any nonzero input, conditional on the final hidden feature, each output coordinate satisfies
    \[
        \Var\!\left((\vf_0(\vxi))_j\mid\vx_0^L(\vxi)\right)
        =n^{1-2b_{L+1}}\frac{1}{n}\norm*{\vx_0^L(\vxi)}_2^2.
    \]
    The empirical feature second moment converges to a positive limit, so prediction tightness requires $b_{L+1}\ge\frac{1}{2}$.
    Both activations have linear growth; conditional Gaussian initialization therefore gives uniformly bounded second moments successively through the hidden layers.
    Hence $\EE[(\vf_0(\vxi))_j^2]=\bigO(1)$, as required by \cref{lem:mlp-tpiv-stability} at initialization.
\end{proof}

\subsection{Putting everything together}
\label{app:mlp-mup-recovery}

\begin{proof}[Proof of \cref{thm:mlp-mup-recovery}]
    We first determine the layerwise exponents and then verify all five criteria for the resulting parametrization.
    Suppose \cref{des:mlp-requirements} holds.
    By \cref{lem:mlp-prefeature-initialization-scales}, $b_1=0$, $b_\ell=\frac{1}{2}$ for $2\le\ell\le L$, and $b_{L+1}\ge\frac{1}{2}$.
    The scalar divergence examples of \citet[Theorem~N.52]{yang2021tensor4} use a nonzero input and a loss on one prediction coordinate.
    They apply here as well: a diverging prefeature change violates \cref{eqn:mlp-relative-stability} at that input, and a diverging prediction violates tightness by \cref{fac:tools-diverging-scales}.
    Hence \cref{lem:mlp-tpiv-stability} requires
    \[
        r\ge0,\qquad c_{L+1}\ge1,\qquad b_{L+1}+r\ge1.
    \]

    To test maximality for any output dimension $d_{\mathrm{out}}$, rescale the readout by $n^{\exponent_{\mW^{L+1}}}$.
    Backpropagating through bounded activation derivatives and square matrices of bounded operator norm in probability gives gradients of coordinate size $\bigO_{\PP}(n^{-\exponent_{\mW^{L+1}}})$ at each hidden layer.
    The outer-product updates therefore satisfy
    \[
        \norm*{\Delta\mW_t^1}_n=\bigO_{\PP}(n^{-r_1}),\qquad
        \normop*{\Delta\mW_t^\ell}=\bigO_{\PP}(n^{-r_\ell})\quad(2\le\ell\le L),\qquad
        \norm*{\Delta\mW_t^{L+1}}_n=\bigO_{\PP}(n^{-c_{L+1}}).
    \]
    These estimates follow by induction.
    The initial norms in the rescaled network are tight, and predictions are stable by hypothesis.
    The inequalities $r_\ell\ge0$ and $\exponent_{\mW^{L+1}}\le c_{L+1}$ then keep every rescaled update bounded in probability throughout the routine.
    Since $\norm{\vxi}$ is bounded and the inputs to subsequent layers have bounded coordinate size, maximality in \cref{eqn:mlp-maximal-update-terms} requires $r_\ell=0$ at each hidden layer.
    By Cauchy--Schwarz, the corresponding readout contributions satisfy
    \[
        \norm*{(\Delta\mW_t^{L+1})\vx_t^L}=\bigO_{\PP}(n^{1-c_{L+1}}),\qquad
        \norm*{\mW_0^{L+1}\Delta\vx_t^L}=\bigO_{\PP}(n^{1-b_{L+1}}).
    \]
    Since $r=0$, stability gives $b_{L+1},c_{L+1}\ge1$, while maximality requires both exponents to be at most one.
    Thus $b_{L+1}=c_{L+1}=\exponent_{\mW^{L+1}}=1$, and $r_\ell=0$ gives $c_1=-1$ and $c_\ell=0$ for $2\le\ell\le L$.

    Conversely, suppose \cref{eqn:mlp-mup-exponents} holds.
    We first verify stability for any output dimension and batch size.
    Set $\widehat{\mW}^{L+1}=n\mW^{L+1}$, and write $d\vh_i^\ell=n\nabla_{\vh_i^\ell}\fL$.
    Suppressing the time index on the right, the simultaneous increments are
    \[
        \delta\mW^1=-\eta\sum_i d\vh_i^1\vxi_i^\transpose,\qquad
        \delta\mW^\ell=-\frac{\eta}{n}\sum_i d\vh_i^\ell(\vx_i^{\ell-1})^\transpose\quad(2\le\ell\le L),\qquad
        \delta\widehat{\mW}^{L+1}=-\eta\sum_i(\nabla_{\vf_i}\fL)(\vx_i^L)^\transpose,
    \]
    where $i$ indexes the batch.
    Initially the square operator norms and the normalized Frobenius norms of $\mW^1,\widehat{\mW}^{L+1}$ are tight.
    For each bounded input, these norms bound the forward coordinate sizes and predictions by Cauchy--Schwarz and the linear growth of $\phi$.
    On bounded sets of predictions the loss gradient is bounded, so backpropagation from $(\widehat{\mW}^{L+1})^\transpose\nabla_{\vf_i}\fL$ through the square matrices and bounded $\phi'$ bounds the coordinate sizes of all $d\vh_i^\ell$.
    The updates preserve tightness at each step, since $\normop{\va\vb^\transpose/n}=\normrms{\va}\normrms{\vb}$.
    With these initialization exponents, the Gaussian recursion in the proof of \cref{lem:mlp-prefeature-initialization-scales} gives positive limiting prefeature norms at every nonzero input.
    At zero input, all prefeatures vanish for $\tanh$, whereas for $\sigma$-GELU the initial norms have positive limits from the second hidden layer onward.
    Thus \cref{eqn:mlp-relative-stability} holds wherever the denominator is nonzero.

    A loss depending only on the first prediction coordinate reproduces the scalar \muP dynamics in that coordinate and the hidden layers.
    Since $c_{L+1}=1$, the scalar parametrization is nontrivial by \cref{lem:mlp-tpiv-nontriviality}.
    As $r=0$, the predictions converge almost surely to deterministic limits \citep[Theorem~N.12(4)]{yang2021tensor4}, so some prediction change has a nonzero limit.
    By \cref{lem:mlp-tpiv-hidden-maximal-update}, every hidden weight is maximally updated, and the first-layer identity gives prefeature learning in layer $1$.
    \cref{lem:mlp-tpiv-feature-learning} then propagates prefeature learning through layers $1,\ldots,L$.
    Finally, \cref{lem:mlp-tpiv-readout-maximality,lem:mlp-tpiv-mup} show that each readout term can be of order one.
    The positive limiting norms in the scalar constructions give the required $\bigTheta_{\PP}(1)$ bounds by \cref{fac:tools-positive-limit}.
\end{proof}

\section{Proof of \cref{thm:transformer-sufficiency}}
\label{app:transformer-sufficiency}

We use the network and input domain of \cref{sec:deep-transformer} and the training conventions of \cref{app:attention-classification-proofs}.
All training routines update the full network.
At each attention layer $\ell$, write $\mS^\ell_{t,i,j}=n^{-\gamma_\ell}(\vq^\ell_{t,i})^\transpose\vk^\ell_{t,j}$.

\begin{desiderata}\label{des:transformer-requirements}
    For this network, \cref{def:maximal-feature-learning-principle} requires:
    \begin{enumerate}[label=\upshape(\roman*)]
        \item\label{it1:des:transformer-requirements} \emph{Stability at initialization.} At every position $i$, $\normrms{\vz_{0,i}}=\bigO_{\PP}(1)$ for each $\vz$ among the hidden representations $\vh^0,\dots,\vh^B$, the FFN prefeatures $\vg^\ell$ and the attention prefeatures $\vq^\ell,\vk^\ell,\vv^\ell$.
        We require $\norm{\vf_{0,i}}=\bigO_{\PP}(1)$ for all $i$ and $|\mS^\ell_{0,i,j}|=\bigO_{\PP}(1)$ for all $i,j$ at each attention layer $\ell$.
        \item\label{it2:des:transformer-requirements} \emph{Stability during training.} At each position $i$, for every $\vz$ listed in \cref{it1:des:transformer-requirements} with $\normrms{\vz_{0,i}}\ne0$,
        \[
            \frac{\normrms*{\Delta\vz_{t,i}}}{\normrms*{\vz_{0,i}}}=\bigO_{\PP}(1).
        \]
        We require $\norm{\vf_{t,i}}=\bigO_{\PP}(1)$ for all $i$ and $|\mS^\ell_{t,i,j}|=\bigO_{\PP}(1)$ for all $i,j$ at each attention layer $\ell$.
        \item \emph{Nontriviality.} For some training routine, step $t\ge1$, input $\vxi$, position $i$ and output coordinate $\alpha$, $(\Delta\vf_{t,i}(\vxi))_\alpha\not\pto0$.
        For each attention layer $\ell$, some training routine, step $t\ge1$, input $\vxi$ and positions $i,j$ give $\Delta\mS^\ell_{t,i,j}(\vxi)\not\pto0$.
        \item\label{it4:des:transformer-requirements} \emph{Feature learning.} For each $\vz$ among the hidden representations $\vh^0,\dots,\vh^B$, FFN prefeatures $\vg^\ell$ and attention values $\vv^\ell$, some training routine, step $t\ge1$, input $\vxi$ and position $i$ give $\normrms{\Delta\vz_{t,i}(\vxi)}=\bigTheta_{\PP}(1)$.
        \item \emph{Maximal update.} The terms $(\Delta\mW_{\Rrole,t})\vh^B_{t,i}$ and $\mW_{\Rrole,0}\Delta\vh^B_{t,i}$ can each attain order one in ordinary norm.
        The input term $(\Delta\mW_{\Urole,t})\vxi_i$ and the following terms in their respective blocks can each attain order-one coordinate size:
        \[
            (\Delta\mW^\ell_{\UProle,t})\vh^{\ell-1}_{t,i},\qquad
            (\Delta\mW^\ell_{\DOWNrole,t})\vx^\ell_{t,i},\qquad
            (\Delta\mW^\ell_{\Vrole,t})\vh^{\ell-1}_{t,i}.
        \]
        At each attention layer $\ell$, each of the two contributions to the attention logit
        \[
            n^{-\gamma_\ell}\left((\Delta\mW^\ell_{\Qrole,t})\vh^{\ell-1}_{t,i}\right)^\transpose\vk^\ell_{t,j},\qquad
            n^{-\gamma_\ell}(\vq^\ell_{t,i})^\transpose(\Delta\mW^\ell_{\Krole,t})\vh^{\ell-1}_{t,j}
        \]
        has order-one absolute value for some training routine, step, evaluation sequence and token pair.
    \end{enumerate}
\end{desiderata}

\subsection{Stability}
\label{app:transformer-stability}

We first reduce each attention layer to $\gamma_\ell=1$ by Q/K rescaling and prove stability for the resulting network.

\begin{lemma}[Q/K reduction]\label{lem:transformer-qk-reduction}
    For the layerwise choices in \cref{eqn:muap-exponent-family}, set $\tau^\ell_{\role}=b^\ell_{\role}-\frac{1}{2}$ for $\role\in\set{\Qrole,\Krole}$.
    Consider the representative with Q/K exponents $(b,c)=(\frac{1}{2},0)$ and $\gamma_\ell=1$ at every attention layer.
    Couple its initial Q/K weights to those of the network by the relation below at $t=0$, keeping all other initial weights identical.
    Under simultaneous SGD with the same batches, loss and common $\eta$, the relation
    \[
        \mW^\ell_{\role,t}=n^{-\tau^\ell_{\role}}\widehat{\mW}^\ell_{\role,t}
        \qquad(\role\in\set{\Qrole,\Krole})
    \]
    holds at every finite width and step.
    All features except queries and keys coincide, as do attention logits, attention weights, predictions and losses.
    Relative Q/K changes and cumulative Q/K contributions to the attention logits are unchanged, while initial Q/K norms are multiplied by $n^{-\tau^\ell_{\role}}\le1$.
    Thus \cref{des:transformer-requirements} for the representative implies the same requirements for every layerwise choice in the family.
\end{lemma}

\begin{proof}
    Since $\gamma_\ell+\tau^\ell_{\Qrole}+\tau^\ell_{\Krole}=1$, each coupled attention layer satisfies
    \[
        n^{-\gamma_\ell}(\vq^\ell_i)^\transpose\vk^\ell_j
        =n^{-1}(\widehat{\vq}^\ell_i)^\transpose\widehat{\vk}^\ell_j,
    \]
    so the entire forward map and loss agree.
    The chain rule gives $\nabla_{\mW^\ell_{\role}}\fL=n^{\tau^\ell_{\role}}\nabla_{\widehat{\mW}^\ell_{\role}}\fL$, with equal gradients for the other weights.
    Since $c^\ell_{\role}=2\tau^\ell_{\role}$, simultaneous SGD preserves the coupling at the common old state, and induction gives the identity at every step.
    The scaling factors cancel in relative changes and cumulative contributions to the attention logits; $\tau^\ell_{\role}\ge0$ also transfers the initialization bounds.
\end{proof}

By \cref{lem:transformer-qk-reduction}, it suffices to work at the representative, where every square matrix has $(b,c)=(\frac{1}{2},0)$ and every $\gamma_\ell=1$.

\begin{lemma}[Stability]\label{lem:transformer-stability}
    The representative parametrization satisfies \cref{des:transformer-requirements}\cref{it1:des:transformer-requirements,it2:des:transformer-requirements}.
    Wherever relative changes are measured, each initial prefeature norm $\normrms{\vz_0}$ converges in probability to a positive constant.
    All initial attention logits and predictions converge to zero in probability.
\end{lemma}

\begin{proof}
    We first compute the limiting Gram matrices at initialization.
    For block inputs $\va_1,\dots,\va_s$, suppose $(\mC_n)_{ij}=\frac{1}{n}\va_i^\transpose\va_j$ converges in probability to $C_{ij}$.
    Conditional on the inputs, each row of an independent Gaussian matrix produces a token vector with law $\fN(0,\mC_n)$.
    The conditional law of large numbers therefore preserves the limiting Gram matrix under a linear map.
    For an FFN and an attention block, respectively, the limiting Gram matrices are
    \[
        \left(\EE[\phi(Y_i)\phi(Y_j)]\right)_{i,j},\quad Y\sim\fN(0,\mC),
        \qquad \left(\frac{1}{s}\vone\vone^\transpose\right)\mC\left(\frac{1}{s}\vone\vone^\transpose\right).
    \]
    The first map is continuous even for singular $\mC$ by Gaussian coupling and linear growth.
    For the second, the initial attention logit has conditional mean zero and variance $(\mC_n)_{ii}(\mC_n)_{jj}/n$, so the attention matrix converges to $\frac{1}{s}\vone\vone^\transpose$.
    The recursion starts at $C_{ij}=\vxi_i^\transpose\vxi_j$.

    For a network containing attention, the input domain ensures $\mC_{ii}>0$ and $\vone^\transpose\mC\vone>0$ at the input.
    At an FFN the second inequality becomes $\EE[(\sum_i\phi(Y_i))^2]>0$.
    The activation in \cref{eqn:mlp-sigma-gelu} is positive everywhere.
    For $\tanh$, the derivative of $\sum_i\tanh(Y_i)$ at the origin along the Gaussian support is the nonzero linear functional $Y\mapsto\sum_i Y_i$, so the sum is nonzero on a set of positive Gaussian probability.
    Each diagonal second moment is positive as well.
    At an attention block, every new Gram entry equals $\vone^\transpose\mC\vone/s^2>0$.
    For an all-FFN network, the same diagonal argument applies at every position with $\vxi_i\ne0$.
    If $\vxi_i=0$, then $\vh_i^0=\vg_i^1=0$.
    With $\tanh$, all subsequent representations at this position vanish as well.
    With $\sigma$-GELU, $\phi(0)>0$ gives a positive limiting squared coordinate size $\phi(0)^2$ for $\vh_{0,i}^1$, and the recursion gives positive limits for all subsequent prefeatures.
    The conditional variance of each initial prediction coordinate is $\normrms{\vh^B_{0,i}}^2/n$.
    These limits hold jointly on any finite set of inputs.

    To bound the changes during training, write $\widehat{\mW}_{\Rrole}=n\mW_{\Rrole}$.
    Its initial rows and the columns of $\mW_{\Urole}$ are standard Gaussian vectors.
    For each width vector $\vz_i$ set $d\vz_i\coloneqq n\nabla_{\vz_i}\fL$, and let $\vchi_i\coloneqq\nabla_{\vf_i}\fL$.
    For a square matrix $\mM$ with input $\va_i$ and output gradient $d\vz_i$ in this normalization, the updates are
    \[
        \delta\mM_t=-\frac{\eta}{n}\sum_i d\vz_i\va_i^\transpose,\qquad
        \delta\mW_{\Urole,t}=-\eta\sum_i d\vh^0_i\vxi_i^\transpose,\qquad
        \delta\widehat{\mW}_{\Rrole,t}=-\eta\sum_i\vchi_i(\vh_i^B)^\transpose.
    \]
    The sums include the batch weights, and we evaluate all right-hand sides at step $t-1$, suppressing this index below.
    At an attention block suppress $\ell$ and write $d\vh_i$ for the gradient at its output $\vh_i$.
    Differentiating row softmax gives
    \[
        \begin{aligned}
            \alpha_{ij}&=\frac{\mA_{i,j}}{n}(d\vh_i)^\transpose(\vv_j-\vh_i),&
            d\vv_j&=\sum_i\mA_{i,j}d\vh_i,\\
            d\vq_i&=\sum_j \alpha_{ij}\vk_j,&
            d\vk_j&=\sum_i \alpha_{ij}\vq_i .
        \end{aligned}
    \]
    The input gradient sums the three transpose actions on these vectors.
    The FFN backward pass likewise uses the transposes and the diagonal derivative $\phi'(\vg^\ell_i)$.

    At initialization the square matrices have tight operator norms by \cref{thm:centered-inner-product-limit}, and the Gaussian input and rescaled readout matrices have tight normalized Frobenius norms.
    On an event where these norms are bounded, linear growth of $\phi$ and convex averaging bound the forward coordinate sizes.
    Cauchy--Schwarz bounds the logits, so the continuous loss gradient is bounded on the resulting compact set.
    The backward equations and bounded $\phi'$ then bound all gradient coordinate sizes.
    Since
    \[
        \normop*{\frac{1}{n}\va\vb^\transpose}=\normrms*{\va}\normrms*{\vb},
    \]
    the updates give a deterministic bound for the next step.
    Iterating this argument over the steps of the routine proves tightness.
    Wherever relative changes are measured, the initial norms converge to positive constants, so the required bounds follow from \cref{fac:tools-positive-limit,fac:tools-probability-orders}.
\end{proof}

\subsection{Technical lemmas}
\label{app:transformer-technical-lemmas}

With identical tokens, each attention layer reduces to its value map.
One SGD step then suffices for feature learning and both readout conditions, but all Q/K gradients vanish.
To obtain nontrivial attention logits and maximal Q/K updates, we perturb a common input to form two groups of tokens.
In both constructions, we first take the width limit and then use the derivative at zero to choose a positive step size.

For the linear losses we use, each trained square matrix is its initial matrix plus a finite sum of rank-one updates.
By \cref{eqn:attention-rank-one-actions}, applying an update or its transpose to a vector requires only a normalized inner product and a scalar multiplication.
Thus a single \NetsorTPlus program describes the forward and backward computations at every width.
The initial vectors are jointly Gaussian and independent of the initial matrices.
The coordinate functions, including $\phi'$ and finite products, have polynomially bounded derivatives; the scalar softmax and its derivatives are smooth and bounded.
By \citet[Theorem~E.15]{yang2020tensor3}, the empirical moments used below have deterministic limits, also after adjoining finitely many independent Gaussian perturbations with the prescribed normalizations.

We compute the difference quotients in the same program.
We telescope products and use the continuous extension
\[
    \phi[v,w]\coloneqq\int_0^1\phi'(w+t(v-w))\,\dif t,\qquad
    \phi(v)-\phi(w)=(v-w)\phi[v,w].
\]
The same construction applies to the activation derivatives and to softmax along a line segment.
At zero increment these expressions give the corresponding derivatives.

Let $c$ collect the inputs and step sizes.
For any deterministic sequence $c_n\to c$, the augmented program gives the limiting moment $m(c)$.
To see that $m$ is continuous, take $c_j\to c$ and choose increasing widths $n_j$ at which the empirical moment for $c_j$ is within $1/j$ of $m(c_j)$ with probability at least $1-1/j$.
Along this sequence the same moments converge in probability to $m(c)$, so $m(c_j)\to m(c)$.
Thus a positive limiting derivative gives a nonzero limiting change for a sufficiently small positive step size.

Write $\vtheta$ for the square weights, the input matrix, and $\widehat{\mW}_{\Rrole}$.
For a scalar function $F$ of the parameters, a step of size $a$ on $-F$ takes the form
\[
    \vtheta(a)=\vtheta(0)+a\mLambda\nabla F,\qquad
    \mLambda=\diag(\lambda_{\mM}),\qquad
    \lambda_{\mM}=\begin{cases}
        n &\text{on the input matrix and }\widehat{\mW}_{\Rrole},\\
        1 &\text{on each square matrix},
    \end{cases}
\]
where $\mM$ ranges over the trainable matrices and the displayed cases specify $\lambda_{\mM}$.

\begin{lemma}[Identical tokens]\label{lem:transformer-identical-tokens}
    For the representative parametrization, a single SGD step on a sequence with $\vxi_1=\cdots=\vxi_s\ne0$ can produce order-one changes in all required prefeatures and in a prediction coordinate, with both readout contributions of order one.
    The same step updates the input, FFN and value matrices maximally.
\end{lemma}

\begin{proof}
    Let $F$ be the first prediction coordinate at one token and take the loss to be $-F$.
    With identical tokens, each attention block reduces to its value map and all Q/K gradients vanish.
    The gradients of $F$ in the resulting chain already sum all uses of each shared token map.
    For every width-$n$ input $\va$ in the chain, $\normrms{\va(0)}$ converges to a positive limit, and the external input satisfies $\norm{\vxi_i}_2>0$.
    At the last feature the gradient in the normalized inner product is an independent centered Gaussian readout row.
    Descending the initialized chain, a transpose multiplication preserves its positive limiting second moment, and a gate multiplies the backward variance by $\EE[\phi'(Y)^2]>0$ for its Gaussian preactivation $Y$.
    Indeed in the actual-transpose rule of \citet[Definition~G.3]{yang2021tensor4} the only earlier forward use is the same matrix at this layer.
    The correction differentiates the returning vector with respect to that forward Gaussian coordinate.
    Its expectation vanishes at a gate because the higher backward Gaussian is centered and independent of the forward coordinates, and at a linear layer the derivative is zero.
    This proves the variance recursion by downward induction.

    For each feature $\vz$ in \cref{des:transformer-requirements}\cref{it4:des:transformer-requirements}, set $d\vz\coloneqq n\nabla_{\vz}F$ and $\dot{\vz}\coloneqq\partial_a\vz(a)|_{a=0}$.
    All earlier parameters affect $F$ through $\vz$ in the repeated-token chain.
    The chain rule therefore gives
    \begin{equation}\label{eqn:transformer-feature-gradient-inner-product}
        \frac{1}{n}d\vz^\transpose\dot{\vz}
        =\sum_{\mM\text{ at or before }\vz}\lambda_{\mM}\normfro*{\nabla_{\mM} F}^2.
    \end{equation}
    The term for the matrix producing $\vz$ is $\normrms{d\vz}^2\normrms{\va}^2$, with $\norm{\vxi_i}_2^2$ replacing the second factor at the input.
    Both factors have positive limits.
    By the difference-quotient argument above and Cauchy--Schwarz, $\normrms{\Delta\vz_1}$ has a positive limit in probability for all sufficiently small $a>0$.
    For a square matrix the update on the current input is $a d\vz\frac{1}{n}\va(0)^\transpose\va(a)$, whose coordinate size also has a positive limit by continuity.
    The derivative of the readout-update term is $\normrms{\vh^B(0)}^2$.
    The derivative through the initial readout is the sum in \cref{eqn:transformer-feature-gradient-inner-product} with $\vz=\vh^B$.
    Adding them gives the total prediction derivative.
    Since there are finitely many layers, we can choose a single $a>0$ for which all these limits are positive.
    The claimed bounds follow from \cref{fac:tools-positive-limit}.
\end{proof}

It remains to prove nontriviality of the attention logits and maximal updating of Q and K at each attention layer.
Under simultaneous SGD, an attention logit changes both through Q and K and through the input to the layer.
For scalar functions of the current parameters write $[P,Q]\coloneqq(\nabla P)^\transpose\mLambda\nabla Q$.
Let $\mJ_{\va}$ denote the Jacobian of the block input $\va$ with respect to the upstream parameters and set
\[
    E_n(\va,\vc)\coloneqq\frac{1}{n^2}\Tr(\mJ_{\va}\mLambda\mJ_{\vc}^\transpose).
\]
Write $\mJ^*$ and $E_n^*$ when the attention weights in earlier layers are held fixed at their current values during differentiation.
Denote the limit in probability of $\frac{1}{n}\va^\transpose\vc$ by $\langle\va,\vc\rangle$ and set $|\va|^2\coloneqq\langle\va,\va\rangle$.

Let $\mW_{\Qrole},\mW_{\Krole},\mW_{\Vrole}$ be the query, key and value matrices of the current layer.
Write $I(\va,\vb)\coloneqq\frac{1}{n}(\mW_{\Qrole}\va)^\transpose\mW_{\Krole}\vb$.

\begin{lemma}[Gradients of attention logits]\label{lem:transformer-logit-gradients}
    After finitely many steps with linear losses, let $\va,\vb,\vc,\vd$ be linear combinations of the token inputs to this layer with deterministic coefficients independent of $n$.
    Suppose $\mW_{\Qrole},\mW_{\Krole}$ are independent initial Gaussian matrices, jointly independent of the upstream parameters and inputs.
    Then $E_n$ and $E_n^*$ have the same deterministic limit $E$ and
    \begin{equation}\label{eqn:transformer-logit-gradient-inner-product}
        [I(\va,\vb),I(\vc,\vd)]\pto
        2\langle\va,\vc\rangle\langle\vb,\vd\rangle
        +\langle\vb,\vd\rangle E(\va,\vc)+\langle\va,\vc\rangle E(\vb,\vd).
    \end{equation}
    If the pair $(\mW_{\Qrole},\mW_{\Krole})$ is independent of the joint collection of upstream variables, $G$ and $\nabla G$, with $[G,G]=\bigO_{\PP}(1)$, then $[I(\va,\vb),G]\pto0$.
\end{lemma}

\begin{proof}
    Condition on the upstream computation and write $\mM=\mW_{\Qrole}^\transpose\mW_{\Krole}$.
    The direct gradients in $\mW_{\Qrole}$ and $\mW_{\Krole}$ are $(\mW_{\Krole}\vb)\va^\transpose/n$ and $(\mW_{\Qrole}\va)\vb^\transpose/n$, respectively.
    Each gives one copy of the first product in \cref{eqn:transformer-logit-gradient-inner-product}.
    The upstream gradient is
    \[
        \frac{1}{n}(\mJ_{\va}^\transpose\mM\vb+
        \mJ_{\vb}^\transpose\mM^\transpose\va).
    \]
    Since $\EE[M_{ij}M_{kl}]=\delta_{ik}\delta_{jl}/n$, the two terms with matching orientations have conditional means
    \[
        \frac{1}{n}\vb^\transpose\vd\,E_n(\va,\vc),\qquad
        \frac{1}{n}\va^\transpose\vc\,E_n(\vb,\vd).
    \]
    A cross term has conditional mean $n^{-3}\vc^\transpose\mJ_{\va}\mLambda\mJ_{\vd}^\transpose\vb$.

    For every $\delta>0$, the operator norm of $\mJ_{\va}\mLambda^{1/2}$ is $\bigO_{\PP}(n^{1/2+\delta})$.
    A square-weight perturbation acts on a width input of Euclidean norm $\bigO_{\PP}(\sqrt{n})$, and at the input map $\mLambda^{1/2}$ supplies the same factor.
    Propagation through linear maps and bounded gates costs a tight factor.
    The derivative of an attention logit has norm $\bigO_{\PP}(1/\sqrt{n})$ with respect to its vector input, and broadcasting a scalar to a width-$n$ vector costs $\bigO_{\PP}(\sqrt{n})$.
    Divided or differentiated programs introduce finitely many extra diagonal matrices.
    For each vector $\vz$ supplying such a diagonal and each $p\ge1$, we have $\max_\alpha|z_\alpha|\le(\sum_\alpha|z_\alpha|^p)^{1/p}$ and $\frac{1}{n}\sum_\alpha|z_\alpha|^p=\bigO_{\PP}(1)$.
    Choosing $p$ large at each of finitely many nodes gives the bound also for these Jacobians.
    The cross mean above is thus $\bigO_{\PP}(n^{-1+2\delta})$.

    Condition on the upstream computation and on $\mW_{\Qrole}$.
    The vectors $\mM\vb$ and $\mM^\transpose\va$ are jointly Gaussian in $\mW_{\Krole}$, with covariances $\normrms{\vb}^2\mW_{\Qrole}^\transpose\mW_{\Qrole}$ and $\normrms{\mW_{\Qrole}\va}^2\mI$, respectively.
    These covariance matrices have tight operator norms.
    For $\mB=n^{-2}\mJ_{\va}\mLambda\mJ_{\vc}^\transpose$, polarization and \cref{lem:tools-isserlis} bound the conditional variance by a tight factor times
    \[
        n\normop*{\mB}^2=\bigO_{\PP}(n^{-1+4\delta})=\littleo_{\PP}(1)
        \qquad(0<\delta<1/4).
    \]
    For matching orientations, the conditional means involve traces against $\mW_{\Qrole}^\transpose\mW_{\Qrole}$ or normalized inner products of the projected inputs.
    Applying the Gaussian second-moment calculation to $\mW_{\Qrole}$ gives vanishing variance for these means as well.
    For opposite orientations the conditional cross covariance has rank at most one and tight operator norm, so its contribution is $\bigO_{\PP}(\normop{\mB})=\littleo_{\PP}(1)$.

    For $[I(\va,\vb),G]$, condition on the upstream variables, $G$ and $\nabla G$.
    The direct Q term is centered with conditional variance
    \[
        \frac{\norm*{\vb}_2^2}{n^3}\norm*{(\nabla_{\mW_{\Qrole}}G)\va}_2^2
        \le \frac{\normrms*{\va}^2\normrms*{\vb}^2}{n}[G,G].
    \]
    The K term is likewise centered and satisfies the same variance bound.
    By the entry covariance of $\mM$ and the Jacobian bound, the upstream term is centered with conditional variance at most $\bigO_{\PP}(n^{-1+2\delta})[G,G]$.
    Since $[G,G]=\bigO_{\PP}(1)$, all three terms converge to zero in probability.

    It remains to identify the trace limit.
    The difference between a full Jacobian and $\mJ^*$ factors through the finitely many entries of upstream attention arrays.
    Its rank is bounded independently of $n$.
    The operator bounds therefore make the difference in normalized trace $\bigO_{\PP}(n^{-1+2\delta})$.
    Perturb the current parameters by an independent $\vvarepsilon\sim\fN(0,\mLambda/n)$.
    Conditional on the weights,
    \[
        \EE_{\vvarepsilon}\!\left[\frac{1}{n}(\mJ_{\va}\vvarepsilon)^\transpose\mJ_{\vc}\vvarepsilon\right]
        =\frac{1}{n^2}\Tr(\mJ_{\va}\mLambda\mJ_{\vc}^\transpose)=E_n(\va,\vc).
    \]
    The quadratic form in standard Gaussian coordinates has rank at most $2n$ after symmetrization and operator norm $\bigO_{\PP}(n^{-1+2\delta})$.
    Its conditional variance therefore tends to zero in probability for $\delta<1/4$.
    The joint Tensor Program limit for the two tangents makes their normalized inner product converge to a deterministic constant.
    Applying the same argument to the divided differences shows that $E$ depends continuously on the inputs and step sizes.
\end{proof}

We will form two groups of tokens by scaling the same input $\vxi$ by slightly different factors.
To first order, their difference at the input to the first attention layer is determined by the derivative with respect to this scale.
Let $F$ be the mean of the first prediction coordinate over the tokens.
For identical tokens $\vxi=\lambda\ve$ with $\norm{\ve}_2=1$, write $\vh$ for the common input to an attention layer and $\vu=\partial_z\vh(z\vxi)|_{z=1}$ for its radial derivative with the network parameters held fixed.
We write $E^*$ for the limiting trace with the earlier attention weights held fixed.

\begin{lemma}[Radial derivatives]\label{lem:transformer-radial-derivatives}
    There exist $\lambda,a>0$ such that after one ascent step of size $a$ on $F$ with all tokens equal to $\lambda\ve$, every attention input satisfies
    \begin{equation}\label{eqn:transformer-radial-derivative-bounds}
        \begin{aligned}
            &\langle\vh,\vu\rangle>0,\qquad |\vu|^2>0,\\
            C(\vh,\vu)&\coloneqq 2\langle\vh,\vu\rangle|\vu|^2
            +|\vu|^2 E^*(\vu,\vh)
            +\langle\vh,\vu\rangle E^*(\vu,\vu)>0.
        \end{aligned}
    \end{equation}
    The radial derivative $\partial_z F(z\vxi)|_{z=1}$ then has a strictly positive width limit, and all Q/K matrices remain at initialization.
\end{lemma}

\begin{proof}
    Identical tokens give zero Q/K gradients.
    We first take the width limit at initialization with $\lambda$ held fixed.
    Dividing each feature and its radial derivative by $\lambda$ replaces $\phi$ by $\psi_\lambda(v)=\phi(\lambda v)/\lambda$.
    As $\lambda\downarrow0$ for $\tanh$ or $\lambda\uparrow\infty$ for $\sigma$-GELU, the respective limiting activations are the identity and ReLU.
    Both are positively homogeneous, so in the limiting chain the radial derivative equals the feature on repeated inputs.
    To pass this identity to the parameter derivatives, we track the joint second moments of the features, radial derivatives and Gaussian parameter perturbations through each independent matrix.
    For $\tanh$, bounded Gaussian moments and the derivatives of $\psi_\lambda$ give convergence in mean square.
    For the second activation the two relevant identities are
    \[
        \psi_\lambda(v)-v\psi_\lambda'(v)
        =\frac{\sigma e^{-\lambda^2v^2/\sigma^2}}{2\sqrt{\pi}\lambda},
        \qquad
        \psi_\lambda''(v)=\frac{\lambda}{\sigma\sqrt{\pi}}
        e^{-\lambda^2v^2/\sigma^2}.
    \]
    If $u$ is the normalized radial tangent of a preactivation $v$, induction using the first identity shows $\lambda(u-v)$ has bounded moments of every positive order.
    In a mixed radial and parameter derivative the extra term is $\psi_\lambda''(v)u\,\dot v$.
    For every $p\ge1$, the $p$th absolute moments of $v\psi_\lambda''(v)$ and $(u-v)\psi_\lambda''(v)$ tend to zero.
    The exponential localizes to a shrinking neighborhood of zero in a nondegenerate Gaussian marginal, and H\"older's inequality controls the other factors by their higher moments.
    This proves the mixed-tangent assertion through each successive block.
    In the homogeneous chain the first two margins divided by $\lambda^2$ are the positive feature second moment.
    The last margin divided by $\lambda^4$ becomes $2|\vh_*|^4+2|\vh_*|^2 E^*(\vh_*,\vh_*)>0$, where $\vh_*$ is the unit-scale feature.

    Let $\vr$ be the transposed first row of the initial $\widehat{\mW}_{\Rrole}$ and put $F_0(z)=\frac{1}{n}\vr^\transpose\vh^B(z\vxi)$ on repeated tokens.
    At the terminal feature write $\vh=\vh^B(\vxi)$ and $\vu=\partial_z\vh^B(z\vxi)|_{z=1}$.
    Let $\fH$ denote the hidden parameters.
    The derivative of the radial response along the common update is
    \[
        [F_0'(1),F_0(1)]=\frac{1}{n}\vu^\transpose\vh+
        \frac{1}{n^2}\vr^\transpose\mJ_{\vu}\mLambda_{\fH}\mJ_{\vh}^\transpose\vr,
    \]
    where $\mLambda_{\fH}$ is the restriction of $\mLambda$ to the hidden parameters.
    Conditional on the hidden chain the independent readout row turns the second term into a Gaussian quadratic form of mean $E_n(\vu,\vh)$ and vanishing variance by the Jacobian bound in the proof of \cref{lem:transformer-logit-gradients}.
    In the homogeneous limit its sum with the first term, divided by $\lambda^2$, tends to $|\vh_*|^2+E(\vh_*,\vh_*)>0$.
    Fix a finite $\lambda$ for which the unscaled sum and the margins in \cref{eqn:transformer-radial-derivative-bounds} have positive limits.
    The initial radial derivative converges to zero in probability by independence of the readout.
    After an ascent step of size $a$ on $F$, the mixed divided differences give the following expansion of its width limit as $a\downarrow0$:
    \[
        a\left(\langle\vu,\vh\rangle+E(\vu,\vh)\right)+\littleo(a).
    \]
    Since the coefficient of $a$ is positive, a sufficiently small $a>0$ gives a positive radial derivative and preserves all three inequalities in \cref{eqn:transformer-radial-derivative-bounds}.
\end{proof}

\subsection{Induction over attention layers}
\label{app:transformer-attention-layer-induction}

We use the representative parametrization in \cref{lem:transformer-qk-reduction} and index the $m\ge1$ attention layers by $j=1,\dots,m$ in order of depth.
We construct a single training routine of $m+1$ SGD steps.
For each $j$, the attention logits at layer $j$ change by order one and both Q and K are updated maximally at step $j+1$.

Take the first step on identical tokens $\vxi=\lambda\ve$ as in \cref{lem:transformer-radial-derivatives}.
For the remaining $m$ steps, split the $s$ tokens into two nonempty groups of proportions $w$ and $1-w$ and set
\[
    \vxi_+=(1+(1-w)\epsilon)\vxi,\qquad
    \vxi_-=(1-w\epsilon)\vxi,\qquad
    \kappa=w(1-w).
\]
For sufficiently small $\epsilon>0$, both inputs are nonzero and their weighted mean is $\vxi$.
Let $\alpha_{k,t}$ be the total attention mass assigned to the plus keys by a plus query minus that assigned by a minus query at attention layer $k$ after step $t$, evaluated on this sequence.

At the input to attention layer $j$, suppress the time index and write $\vh=w\vh_++(1-w)\vh_-$ and $\vd=\vh_+-\vh_-$.
Since layer $k$ maps its input difference to $\alpha_k$ times the corresponding difference of values, we have
\[
    \vd=d\vu,\qquad d=\epsilon\prod_{k<j}\alpha_k.
\]
We compute $\vu$ without dividing by $d$: start with $\mW_{\Urole}\vxi$ and replace $\vu$ by $\mW_{\Vrole}\vu$ at each preceding attention layer.
An FFN sends the divided vector to
\[
    \mW_{\DOWNrole}\diag\!\left(
    \phi[\mW_{\UProle}\vh_+,\mW_{\UProle}\vh_-]\right)
    \mW_{\UProle}\vu ,
\]
where we apply the divided difference coordinatewise.
Holding the earlier attention weights fixed makes the derivative of $d$ zero, so $\mJ^*_{\vd}=d\mJ^*_{\vu}$.
At $\epsilon=0$ with uniform attention weights, $\vu$ equals the repeated-input radial tangent.
By continuity, the inequalities in \cref{eqn:transformer-radial-derivative-bounds} persist for small $\epsilon$ and small subsequent steps, simultaneously at every attention input.
With uniform attention weights at this and all later layers, write $\beta$ for the derivative of the remaining mean prediction on the common output, in direction $\mW_{\Vrole}\vd$.
By linearity, $\beta=db$, where $b$ is the derivative in direction $\mW_{\Vrole}\vu$ and has a positive width limit throughout the same neighborhood.
Indeed, at the repeated-token state the derivative along $\mW_{\Vrole}\vu$ equals the positive radial derivative of the whole prediction at every cut, by the chain rule.
The divided differences keep this direction well defined even at $d=0$.

\paragraph{Induction hypothesis.}
Suppose we have chosen the first $j$ steps so that each layer $k<j$ has the following properties.
Just before step $k+1$, its attention weights converge to $1/s$.
At step $k+1$ the difference between attention logits at layer $k$ has a positive limit and both Q and K are updated maximally.
We also require $\alpha_{k,j}\pto\bar\alpha_{k,j}>0$ for every $k<j$, so that at the input to layer $j$,
\[
    d=\epsilon\prod_{k<j}\alpha_{k,j}\pto\epsilon\prod_{k<j}\bar\alpha_{k,j}>0.
\]
For $j=1$ there are no preceding attention layers and $d=\epsilon$.

\paragraph{Induction step.}
Compare the first $j$ steps with a second run using the same initialization, inputs and targets.
In the second run, we fix the attention weights at layers $j,\dots,m$ to $1/s$ and backpropagate only through their value maps.
In what follows, $\mW_{\Qrole}$ and $\mW_{\Krole}$ denote the matrices at layer $j$, with subscripts indicating training time.

\begin{lemma}[Attention before the update]\label{lem:transformer-attention-before-update}
    Under the induction hypothesis, after step $j$ the two runs differ by $\littleo_{\PP}(1)$ in operator norm for each square matrix and in normalized Frobenius norm for the input and rescaled readout matrices.
    In the second run, the initial Q/K pair at layer $j$ is independent of the input to that layer.
    In the original run, the attention weights at layer $j$ converge to $1/s$ and
    \[
        \normop*{\mW_{\Qrole,j}-\mW_{\Qrole,0}}+\normop*{\mW_{\Krole,j}-\mW_{\Krole,0}}\pto0.
    \]
\end{lemma}

\begin{proof}
    The first step agrees exactly since all tokens are identical.
    Consider a preceding step $k+1$ with $k<j$ and suppose the parameter differences vanish before this step.
    By the induction hypothesis, layer $k$ assigns asymptotically uniform attention to the tokens.
    Its output tokens therefore agree in the width limit, as do the inputs to each subsequent layer.
    At layers $j,\dots,m$, the Q/K matrices in the second run remain at initialization and are independent of their inputs.
    Conditional on these inputs, the attention logits computed with the initial matrices converge to zero by the variance estimate in the proof of \cref{lem:transformer-stability}.
    The parameter bounds transfer this conclusion to the original run.
    Moreover, $\normrms{\vv_q-\vh_i}\pto0$ makes the backward coefficients $\alpha_{iq}$ vanish at these layers.
    By the joint limits in \cref{app:transformer-technical-lemmas}, the forward vectors and normalized gradients in the two runs differ by $\littleo_{\PP}(1)$ in coordinate size.
    The outer-product formulas then preserve the parameter bounds at step $k+1$.

    Iterating through step $j$ proves the comparison and the bound on the cumulative Q/K updates.
    Applying the same conditional variance estimate to layer $j$ at this point gives vanishing attention logits in the original run, hence asymptotically uniform attention.
\end{proof}

At layer $j$, the difference between the attention logits of the plus and minus keys for a query in group $g\in\{+,-\}$ is $I(\vh_g,\vd)$.
The total mass assigned to the plus keys is the logistic function evaluated at $\log(w/(1-w))+I(\vh_g,\vd)$.
Thus the difference in these masses has the same sign as the difference between attention logits
\[
    I^\Delta\coloneqq I(\vh_+,\vd)-I(\vh_-,\vd)=I(\vd,\vd).
\]

\begin{lemma}[Updating the query and key matrices]\label{lem:transformer-qk-update}
    Under the induction hypothesis, take an ascent step on $F$ at $t=j+1$ with sufficiently small step size $a>0$.
    Then $I^\Delta$ has a strictly positive limit and, for each $\role\in\set{\Qrole,\Krole}$, some token pair $(i,i')$ satisfies $|\mC^{\role}_{t,i,i'}|=\bigTheta_{\PP}(1)$ at layer $j$.
    Moreover, $\alpha_{k,t}$ has a strictly positive limit for every $k\le j$.
\end{lemma}

\begin{proof}
    By \cref{lem:transformer-attention-before-update}, the attention weights at layer $j$ converge to $1/s$ before step $t$.
    We can therefore evaluate the softmax Jacobian at uniform weights, but we must retain the differential of the attention logits since the two groups can now have distinct values.
    Let $G$ be the mean first prediction coordinate with attention weights at layers $j,\dots,m$ held uniform.
    Up to an error vanishing in the norm induced by $\mLambda$,
    \[
        \dif F=\dif G+\kappa\beta\,\dif I(\vh,\vd).
    \]
    Indeed, the derivative of the plus-key mass with respect to the difference between the two logits is $w(1-w)=\kappa$.
    A change in this mass acts on the remaining network in direction $\mW_{\Vrole}\vd$, giving the factor $\beta$.
    By permutation symmetry at equal tokens, the derivative of the mean prediction depends only on the mean perturbation.
    Averaging the two query groups with weights $w$ and $1-w$ gives $\vh$, and both arguments of $I(\vh,\vd)$ vary in the differential.
    In later layers the value tokens agree in the limit, so $\normrms{\vv_q-\vh_i}\pto0$ and the backward coefficients $\alpha_{iq}$ in the proof of \cref{lem:transformer-stability} vanish.
    These substitutions change each normalized gradient vector by $\littleo_{\PP}(1)$ in $\normrms{\cdot}$.
    The outer-product formulas in the proof of \cref{lem:transformer-stability} thus give the claimed error bound for the differential.

    Write $\overline{I^\Delta}(a)$ for the width limit of $I^\Delta$ after the step, so $\overline{I^\Delta}(0)=0$.
    We first evaluate the gradient inner products in the second run, where the initial Q/K pair at layer $j$ is independent of $G$, its gradient and the upstream computation.
    Since $[G,G]=\bigO_{\PP}(1)$ by the gradient bounds in the proof of \cref{lem:transformer-stability}, \cref{lem:transformer-logit-gradients} gives $[I^\Delta,G]\pto0$ and the limit of $[I^\Delta,I(\vh,\vd)]$.

    Compare the gradients of $G$, $I^\Delta$ and $I(\vh,\vd)$ at the two parameter states in \cref{lem:transformer-attention-before-update}.
    As in that proof, the forward and backward vectors differ by $\littleo_{\PP}(1)$ in coordinate size.
    At each FFN gate, boundedness and Lipschitz continuity of $\phi'$ imply that the empirical fourth moment of the gate difference vanishes.
    Cauchy--Schwarz controls its product with the backward vector, whose empirical fourth moment is tight.
    By the outer-product formulas, the parameter gradients are bounded in probability and their differences vanish in the norm induced by $\mLambda$.
    Thus both gradient inner products have the same limits in the original run.
    Using $\vd=d\vu$, $\beta=db$ and $\mJ^*_{\vd}=d\mJ^*_{\vu}$ in \cref{eqn:transformer-logit-gradient-inner-product}, we obtain
    \[
        \overline{I^\Delta}'(0)=\kappa\beta\lim_{n\to\infty}[I^\Delta,I(\vh,\vd)]
        =\kappa d^4 b\,C(\vh,\vu)>0,
    \]
    where we use the limiting values of $d,\beta,b$ and the inequalities in \cref{eqn:transformer-radial-derivative-bounds}.
    Hence $\overline{I^\Delta}(a)>0$ for all sufficiently small $a>0$.

    Evaluating all factors on the right at step $t-1$, we obtain the Q/K updates up to errors that vanish in probability in operator norm:
    \[
        \delta\mW_{\Qrole,t}=\frac{a\kappa\beta}{n}(\mW_{\Krole}\vd)\vh^\transpose,\qquad
        \delta\mW_{\Krole,t}=\frac{a\kappa\beta}{n}(\mW_{\Qrole}\vh)\vd^\transpose.
    \]
    Earlier Q/K updates vanish in probability in operator norm, so these formulas also hold for the cumulative updates up to the same error.
    We evaluate their contributions at step $t$ as in \cref{eqn:attention-qk-contributions}.
    At $a=0$ the limiting cumulative update vanishes, so the derivative of each contribution depends only on the derivative of the corresponding update.
    For each $\role\in\set{\Qrole,\Krole}$, the Gaussian Gram limits give
    \[
        \lim_{n\to\infty}\frac{1}{s^2}\sum_{i,i'}\mC^{\role}_{t,i,i'}
        =a\kappa\beta|\vh|^2\langle\vd,\vh\rangle+\littleo(a).
    \]
    Here the width limit is taken before $a\downarrow0$, as justified by the difference quotients in \cref{app:transformer-technical-lemmas}.
    Since $\vd=d\vu$, $\beta=db$ and $d,b,\langle\vu,\vh\rangle>0$, the coefficient is positive.
    Thus for sufficiently small $a>0$, each of Q and K has a nonzero limiting contribution for some token pair.

    Strict monotonicity of the logistic function now gives a positive limit for $\alpha_{j,t}$.
    By continuity, a sufficiently small step also preserves the positive limits of all earlier $\alpha_{k,t}$.
\end{proof}

\begin{proof}[Proof of \cref{thm:transformer-sufficiency}]
    By \cref{lem:transformer-qk-reduction}, it suffices to consider the representative parametrization.
    \cref{lem:transformer-stability,lem:transformer-identical-tokens} establish stability, feature learning, prediction nontriviality and all maximal-update conditions except those for Q and K.
    This completes the proof if there are no attention layers.

    Otherwise, take the first step from \cref{lem:transformer-radial-derivatives}.
    Applying \cref{lem:transformer-attention-before-update,lem:transformer-qk-update} successively for $j=1,\dots,m$ gives a positive limiting logit difference and maximal updates of Q and K at layer $j$ at step $j+1$.
    Since all initial attention logits converge to zero, at least one attention logit at each layer changes by order one.
    To realize all steps with one training routine, take $\eta=1$ and $\fL(\vf,y)=-\frac{y}{s}\sum_{i=1}^s(\vf_i)_1$.
    For each ascent step of size $a$, set $y=a$.
    These targets depend only on deterministic limits, so we can choose them before training independently of width and initialization.
\end{proof}